%% file: main.tex
\documentclass[10pt,twocolumn,letterpaper]{article}
\usepackage{cvpr}
\input{preamble}

\input{tables/numbers_supp}

\input{tables/numbers_supp_examples}
\input{tables/numbers_supp_more}
\input{tables/numbers_supp_augw}

\input{tables/numbers_supp_bundles}
\definecolor{cvprblue}{rgb}{0.21,0.49,0.74}
\usepackage[breaklinks,colorlinks,allcolors=cvprblue]{hyperref}
\hypersetup{pdftitle={SAFE-TTA: Selective Agreement-Aware Fusion for Enhanced Test-Time Augmentation},pdfauthor={Parsa Razmara, Seyedarmin Azizi, Erfan Baghaei Potraghloo, Tawsifur Rahman, Aliasghar Tarkhan}}
\title{SAFE-TTA: Selective Agreement-Aware Fusion\\for Enhanced Test-Time Augmentation}
\author{Parsa Razmara\textsuperscript{1,*}\qquad
Seyedarmin Azizi\textsuperscript{1,*}\qquad
Erfan Baghaei Potraghloo\textsuperscript{1}\\[2pt]
Tawsifur Rahman\textsuperscript{2}\qquad
Aliasghar Tarkhan\textsuperscript{3}\\[5pt]
{\normalsize\textsuperscript{1}University of Southern California\qquad
\textsuperscript{2}Johns Hopkins University}\\
{\normalsize\textsuperscript{3}Independent Researcher}\\[2pt]
{\small\textsuperscript{*}Equal contribution.}}
\date{}
\begin{document}
\twocolumn[{%
\renewcommand\twocolumn[1][]{#1}%
\maketitle
\vspace{-6mm}
\begin{center}
\expandafter\def\csname @captype\endcsname{figure}%
\resizebox{\textwidth}{!}{\input{figures/fig_overview}}
\vspace{-1mm}
\caption{\textbf{\safe at a glance.} (a) The $K$ views pass through the frozen backbone as one batch, with a small trained mixer after every stage, and $\hat p$ is a weighted mean of the per-view predictions. (b) Each mixer corrects every view from its own statistics and its distance to the consensus (1) and sends it a consensus message (2), the consensus value minus the view's own value, zero when the views agree. The last mixer also weights the views (3). The bars are the readout weights of the trained ResNet-50 for these views (whole test sets: \cref{sec:analysis}). The \nOvNHarm{} harmful views get weight \nOvRhoHarmMax{} at two decimals, and the probability of the true class rises from \nOvStdPTrue{} (standard TTA) to \nOvSafePTrue.}
\label{fig:overview}
\end{center}
\vspace{1mm}
}]
\input{sec/0_abstract}
\input{sec/1_intro}
\input{sec/2_related}

\input{sec/3_method}
\input{sec/4_theory}

\input{sec/5_experiments}
\input{sec/6_analysis}
\input{sec/7_conclusion}
\input{sec/8_llm}
{
    \small
    \bibliographystyle{ieeenat_fullname}
    \bibliography{main}
}

\input{sec/X_suppl}
\end{document}

%% file: preamble.tex
\usepackage{multirow}
\usepackage{makecell}
\usepackage{bm}
\usepackage{amsthm}
\usepackage{mathtools}
\usepackage{algorithm}
\usepackage{algpseudocode}
\usepackage{tikz}
\usetikzlibrary{arrows.meta,positioning,fit,calc,backgrounds,shapes.geometric}

\newcommand{\safe}{SAFE-TTA\xspace}

\newcommand{\stdtta}{Std-TTA\xspace}
\newcommand{\notta}{No-TTA\xspace}
\newcommand{\R}{\mathbb{R}}
\newcommand{\C}{\mathcal{C}}
\newcommand{\Ocal}{\mathcal{O}}
\newcommand{\Dbar}{\bar{D}}
\newcommand{\sm}{\operatorname{softmax}}

\newtheorem{proposition}{Proposition}

\theoremstyle{remark}
\newtheorem{remark}{Remark}

\newcommand{\para}[1]{\vspace{2pt}\noindent\textbf{#1}\hspace{0.4em}}

\newcommand{\fittab}[1]{\resizebox{\ifdim\width>\linewidth\linewidth\else\width\fi}{!}{#1}}

\input{tables/numbers}
\input{tables/numbers_extra}
\input{tables/numbers_in1k_all}
\input{tables/numbers_overview}

\input{tables/numbers_1104}

%% file: tables/numbers.tex
\newcommand{\nWthreeStd}{82.7}               
\newcommand{\nWthreeCorr}{84.8}              
\newcommand{\nWthreeSafe}{93.4}              
\newcommand{\nWthreeCorrL}{84.9}             
\newcommand{\nDsixSafe}{92.2}                
\newcommand{\nWthreeGain}{10.6}              
\newcommand{\nDsixGain}{4.7}                 
\newcommand{\nEvalImages}{5{,}000}           
\newcommand{\nMainBold}{seven}               
\newcommand{\nMainSigBest}{six}              
\newcommand{\nMainSigStd}{seven}             
\newcommand{\nMainCols}{nine}                
\newcommand{\nCleanNoTTA}{93.5}              
\newcommand{\nCleanStd}{92.9}                
\newcommand{\nCleanSafe}{94.1}               
\newcommand{\nAStd}{33.2}                    
\newcommand{\nASafe}{40.6}                   
\newcommand{\nBaselines}{26 baselines}       
\newcommand{\nVMainBold}{six}                
\newcommand{\nVMainSigStd}{six}              
\newcommand{\nCGainSevThree}{1.6}            
\newcommand{\nCGainSevFive}{2.3}             
\newcommand{\nParamsRfifty}{2.22}            
\newcommand{\nParamsRfiftyPct}{8.7}          
\newcommand{\nParamsVitb}{2.08}              
\newcommand{\nParamsVitbPct}{2.4}            
\newcommand{\nEffLatRfifty}{19.6}            
\newcommand{\nEffLatVitb}{7.7}               
\newcommand{\nMcStd}{89.0}                   
\newcommand{\nMcSafe}{93.0}                  
\newcommand{\noteViewsRegimes}{}             
\newcommand{\noteViewsRegimesVitb}{}         
\newcommand{\noteSizeMatched}{ Size-matched: a correction-only mixer with at least as many parameters as \safe.} 
\newcommand{\noteCthirty}{}                  
\newcommand{\noteStar}{ $^{*}$Differs from \stdtta with $p<0.05$ (exact McNemar test).} 

%% file: tables/numbers_extra.tex
\newcommand{\nCalEceStdClean}{18.9}   
\newcommand{\nCalEceSafeClean}{6.8}   
\newcommand{\nCalEceStdCk}{24.7}   
\newcommand{\nCalEceSafeCk}{9.9}   
\newcommand{\nDetRhoWrongThree}{0.93}   
\newcommand{\nDetConfWrongThree}{0.50}   
\newcommand{\nDetRhoDmgSix}{0.99}   

%% file: tables/numbers_in1k_all.tex
\newcommand{\nKallBackbones}{8}   

%% file: tables/numbers_overview.tex
\providecommand{\nOvStdPTrue}{}\renewcommand{\nOvStdPTrue}{0.53}
\providecommand{\nOvSafePTrue}{}\renewcommand{\nOvSafePTrue}{0.96}
\providecommand{\nOvRhoHarmMax}{}\renewcommand{\nOvRhoHarmMax}{0.00}
\providecommand{\nOvNHarm}{}\renewcommand{\nOvNHarm}{three}

%% file: tables/numbers_1104.tex
\newcommand{\nBoxKRFStd}{67.8}
\newcommand{\nBoxKRFSafe}{77.6}

\newcommand{\nBoxKRN}{4,017}

\newcommand{\nBoxKVFStd}{74.7}
\newcommand{\nBoxKVFSafe}{84.1}

\newcommand{\nTrRStdStd}{81.1}
\newcommand{\nTrRStdSafe}{80.8}

\newcommand{\nTrRMCStd}{76.1}
\newcommand{\nTrRMCSafe}{79.4}

\newcommand{\nTrRThreeEightwrSafe}{73.5}

\newcommand{\nTrRThreeEightwrMta}{80.8}
\newcommand{\nTrRSixEightdamStd}{76.8}
\newcommand{\nTrRSixEightdamSafe}{79.9}

\newcommand{\nTrVMCStd}{83.3}
\newcommand{\nTrVMCSafe}{85.2}

\newcommand{\nTrVThreeEightwrStd}{80.7}
\newcommand{\nTrVThreeEightwrSafe}{76.1}
\newcommand{\nTrVThreeEightwrSafeMean}{81.6}

\newcommand{\nTrVSixEightdamStd}{82.7}
\newcommand{\nTrVSixEightdamSafe}{82.0}

\newcommand{\nAncRWFiveCleanAnchor}{93.0}
\newcommand{\nAncRWFiveCleanSafe}{0.4}

\newcommand{\nAncRDSixCleanAnchor}{92.7}
\newcommand{\nAncRDSixCleanSafe}{92.2}

\newcommand{\nThRWThreeShare}{$3.1{\cdot}10^{-4}$}

\newcommand{\nThVWThreeShare}{$2.4{\cdot}10^{-10}$}

\newcommand{\nThBzWAll}{24}

\newcommand{\nKvalVDsixSafe}{70.4}
\newcommand{\nKvalVDsixStd}{81.0}

\newcommand{\nMemoRSafeMs}{3.8}

\newcommand{\nMemoRMemoBTwoMs}{26.1}

\newcommand{\nMemoVSafeMs}{5.2}

\newcommand{\nMemoVMemoBTwoMs}{23.0}

\newcommand{\nMemoCols}{six}

\newcommand{\nWkKVWthreeNotta}{75.4}
\newcommand{\nWkKVWthreeSafe}{71.7}

\newcommand{\nWkKBelowNotta}{six}
\newcommand{\nWkKGroups}{eight}

\newcommand{\nCtlRSafeAboveSetTf}{eight}
\newcommand{\nCtlRSetTfCols}{eight}

\newcommand{\nCtlRKoneBelowNotta}{six}
\newcommand{\nCtlRKoneCols}{six}

\newcommand{\nCtlVSafeAboveSetTf}{seven}
\newcommand{\nCtlVSetTfCols}{eight}

\newcommand{\nCtlVKoneBelowNotta}{four}
\newcommand{\nCtlVKoneCols}{six}

\newcommand{\nLrnRWThreeBest}{90.0}

\newcommand{\nCxRUp}{six}

\newcommand{\nCxVUp}{seven}

\newcommand{\nCxCells}{eight}

\newcommand{\nAncMainWins}{20}
\newcommand{\nAncMainCols}{28}
\newcommand{\nSmTWThree}{92.8}
\newcommand{\nSmTDSix}{77.2}

\newcommand{\nClipN}{5,000}

\newcommand{\nClipKRStd}{72.6}

\newcommand{\nClipKRSafe}{75.7}

\newcommand{\nClipKDSixStd}{56.7}

\newcommand{\nClipKDSixSafe}{62.0}

\newcommand{\nClipKWThreeFtStd}{56.7}
\newcommand{\nClipKWThreeSafe}{59.9}

\newcommand{\nRsTVCVal}{85.3}
\newcommand{\nRsTVCFinal}{84.6}

\newcommand{\nRsTVDeightVal}{83.8}
\newcommand{\nRsTVDeightFinal}{78.7}

\newcommand{\nVidResNetFiveZeroSafe}{71.0}
\newcommand{\nVidResNetFiveZeroStd}{64.1}

\newcommand{\nVidViTBOneSixStd}{78.5}

\newcommand{\nVidWins}{eight}
\newcommand{\nVidBackbones}{nine}

\newcommand{\nVidDraws}{ten}
\newcommand{\nVidSigFree}{seven}
\newcommand{\nVidResNetFiveZeroSeedMin}{70.8}
\newcommand{\nVidResNetFiveZeroSeedMax}{71.2}
\newcommand{\nVidResNetFiveZeroSeedN}{three}
\newcommand{\nVidViTBOneSixSeedMin}{80.9}
\newcommand{\nVidViTBOneSixSeedMax}{81.1}

\newcommand{\nVidResNetFiveZeroCorr}{68.2}
\newcommand{\nVidViTBOneSixCorr}{80.4}

\newcommand{\nVidGainMin}{1.4}
\newcommand{\nVidGainMax}{6.9}
\newcommand{\nVidKResNetFiveZeroSafeFour}{69.9}
\newcommand{\nVidKResNetFiveZeroStdFour}{63.3}

\newcommand{\nVidKResNetFiveZeroSafeOneSix}{71.4}
\newcommand{\nVidKResNetFiveZeroStdOneSix}{64.3}

\newcommand{\nOnftWins}{39}
\newcommand{\nOnftCols}{48}

\newcommand{\nOnftFrozenWinsRV}{14}
\newcommand{\nOnftFrozenColsRV}{16}
\newcommand{\nCalTsEceWins}{27}
\newcommand{\nCalTsNllWins}{28}
\newcommand{\nCalTsCells}{32}
\newcommand{\nCalTsHarmWins}{10}
\newcommand{\nCalTsHarmCells}{10}

\newcommand{\nCalTsRDsixStdTs}{42.9}
\newcommand{\nCalTsRDsixSafe}{8.8}
\newcommand{\nEqRK}{10}
\newcommand{\nEqRSafeWins}{six}
\newcommand{\nEqRCols}{six}

\newcommand{\nEqVK}{9}
\newcommand{\nEqVSafeWins}{six}
\newcommand{\nEqVCols}{six}

\newcommand{\nValKWins}{12}
\newcommand{\nValKCols}{12}
\newcommand{\nCprMinWins}{25}
\newcommand{\nCprCols}{40}
\newcommand{\nCprSmWins}{30}

\newcommand{\nCprRules}{16}
\newcommand{\nPathRFiveZeroSafeAboveCorr}{six}
\newcommand{\nPathRFiveZeroCorrCols}{nine}

\newcommand{\nPathRFiveZeroSafeAboveCons}{nine}
\newcommand{\nPathRFiveZeroConsCols}{nine}

\newcommand{\nPathVitbSafeAboveCorr}{six}
\newcommand{\nPathVitbCorrCols}{nine}

\newcommand{\nPathVitbSafeAboveCons}{nine}
\newcommand{\nPathVitbConsCols}{nine}

%% file: tables/numbers_supp.tex
\newcommand{\nSuppAblRDeight}{1.5}
\newcommand{\nSuppAblRWthree}{0.5}
\newcommand{\nSuppAblVDeight}{5.2}
\newcommand{\nSuppAblVWthree}{0.9}
\newcommand{\nSuppBetaLastMax}{1.50}
\newcommand{\nSuppBetaLastMin}{1.17}
\newcommand{\nSuppBetaMax}{1.50}
\newcommand{\nSuppBetaMin}{0.96}
\newcommand{\nSuppBetaRuns}{24}
\newcommand{\nSuppBoxAllCells}{54}
\newcommand{\nSuppBoxAllCellsAbove}{53}
\newcommand{\nSuppBoxAllN}{nine}

\newcommand{\nSuppBoxRSafeTop}{77.6}
\newcommand{\nSuppBoxRSafeZero}{79.6}
\newcommand{\nSuppBoxRStdTop}{67.8}
\newcommand{\nSuppBoxRStdZero}{76.7}
\newcommand{\nSuppBoxShareRFive}{2.3}
\newcommand{\nSuppBoxShareRThree}{0.4}
\newcommand{\nSuppBoxShareVFive}{6.9}
\newcommand{\nSuppBoxShareVThree}{1.9}
\newcommand{\nSuppBoxTop}{five}
\newcommand{\nSuppBoxVSafeTop}{84.1}
\newcommand{\nSuppBoxVSafeZero}{85.2}
\newcommand{\nSuppBoxVStdTop}{74.7}
\newcommand{\nSuppBoxVStdZero}{84.3}
\newcommand{\nSuppCalCells}{32}
\newcommand{\nSuppCalEceBetter}{26}
\newcommand{\nSuppCalNllBetter}{29}
\newcommand{\nSuppCiCols}{nine}
\newcommand{\nSuppCiRBestAbove}{six}

\newcommand{\nSuppCiRStdAbove}{seven}

\newcommand{\nSuppCiVStdAbove}{six}

\newcommand{\nSuppKAbove}{17}
\newcommand{\nSuppKCells}{18}

\newcommand{\nSuppKFourWtwoSafe}{94.1}
\newcommand{\nSuppKFourWtwoStd}{89.3}

\newcommand{\nSuppKOneSixWtwoSafe}{94.0}
\newcommand{\nSuppKOneSixWtwoStd}{89.0}

\newcommand{\nSuppKVFourDsixSafe}{88.4}
\newcommand{\nSuppKVFourDsixStd}{91.5}

\newcommand{\nSuppKVOneSixDsixSafe}{94.9}
\newcommand{\nSuppKVOneSixDsixStd}{93.2}

\newcommand{\nSuppSeedSdR}{0.7}
\newcommand{\nSuppSeedSdV}{0.6}

\newcommand{\nSuppShareN}{24}
\newcommand{\nSuppVidAboveStd}{27}
\newcommand{\nSuppVidCells}{27}
\newcommand{\nSuppVidN}{nine}
\newcommand{\nSuppVidWins}{26}

%% file: tables/numbers_supp_examples.tex
\newcommand{\nExM}{three}
\newcommand{\nExN}{4,017}
\newcommand{\nExRun}{ResNet-50}
\newcommand{\nExSafeBoth}{76}
\newcommand{\nExSafeOnly}{362}
\newcommand{\nExStdOnly}{183}

%% file: tables/numbers_supp_more.tex
\newcommand{\nBbInCells}{72}
\newcommand{\nBbInPos}{60}
\newcommand{\nBbKCells}{64}

\newcommand{\nBbKPos}{63}
\newcommand{\nCalFigCells}{32}

\newcommand{\nCalFigWinsTs}{27}
\newcommand{\nCtlFigCells}{86}
\newcommand{\nCtlFigNeg}{9}
\newcommand{\nCtlFigNegC}{5}
\newcommand{\nCtlFigPos}{74}

\newcommand{\nShareFigN}{22}

%% file: tables/numbers_supp_augw.tex
\newcommand{\nAugWROne}{0.47}

\newcommand{\nAugWRZero}{0.53}

\newcommand{\nGpsPickR}{18}

\newcommand{\nGpsStepsR}{20}

%% file: tables/numbers_supp_bundles.tex
\newcommand{\nBunN}{5,000}
\newcommand{\nBunRev}{3}
\newcommand{\nBunRule}{142}

%% file: figures/fig_overview.tex
\includegraphics{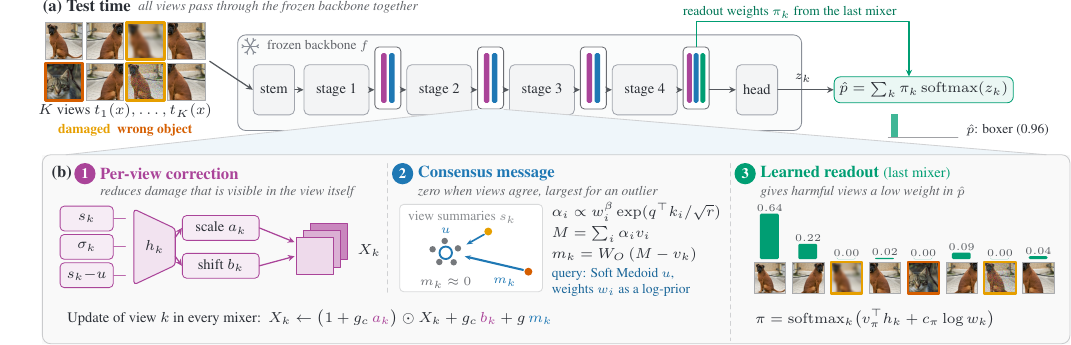}%

%% file: sec/0_abstract.tex
\begin{abstract}
Test-time augmentation (TTA) runs a classifier on several views of a test image, such as flips and crops, and averages the predictions.
This average assumes that every view still shows the labeled object, but some views do not.
A view can be \emph{damaged} by blur, noise or compression, and the damage shows in the view itself.
A view can also show the \emph{wrong object}: a crop that misses the object can look undistorted, and only the other views can reveal the mistake.
We present \safe, which lets the views of an image check one another inside a frozen backbone.
Small mixers after the backbone stages, trained once on labeled images, first find a robust consensus of the views, built to give a minority of harmful views little weight.
A per-view correction then reduces the effect of damage, and a consensus message tells each view how far it is from the others, so a wrong-object view stands out.
A learned readout weights the views.
\safe beats standard TTA with damaged views, with a minority of wrong-object views (ResNet-50, three of eight: \nWthreeStd\% to \nWthreeSafe\%) and on ImageNet-scale shifts.
On most test sets it also beats standard TTA with a classifier head fine-tuned on the same labeled images.
\safe is meant for views without a trusted clean image, such as video frames: on real video it beats standard TTA and every training-free rule on every backbone (ResNet-50: \nVidResNetFiveZeroStd\% to \nVidResNetFiveZeroSafe\%).
\end{abstract}

%% file: sec/1_intro.tex
\begin{figure*}[t]
\centering
\includegraphics[width=0.58\textwidth]{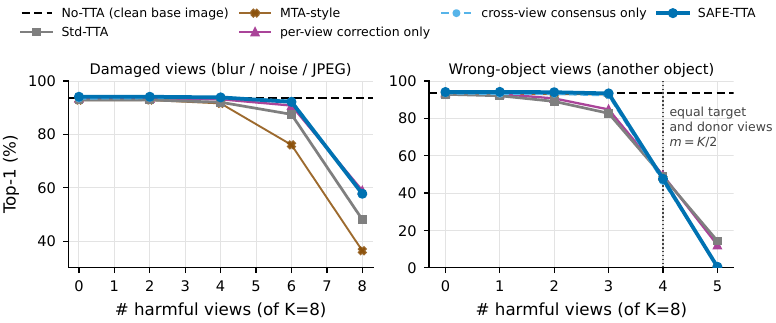}
\vspace{-2mm}
\caption{\textbf{Two kinds of harmful views. \safe beats standard TTA on both, as long as fewer than half of the views show the wrong object.} Top-1 accuracy against the number $m$ of harmful views out of $K{=}8$ (ResNet-50, ImageNet-100 val). Left: \emph{damaged views} (axis from 30\%). Right: \emph{wrong-object views} (\cref{tab:regimes}). At the dotted line, half of the views come from one other image (the donor), and without an anchor no rule that sees only the views can tell which object is labeled; beyond it, \safe follows the donor (\cref{rem:foreign}).}
\label{fig:regimes}
\vspace{-2mm}
\end{figure*}

\section{Introduction}
\label{sec:intro}

Test-time augmentation (TTA) is one of the simplest ways to make a trained classifier more reliable on new images.
It runs the classifier on several transformed views of a test image, such as flips and crops, and averages the predictions~\cite{10.1145/3065386,Simonyan2014VeryDC,He2015DeepRL,shanmugam2021better}.
Because it needs no retraining and no gradients, it has become a standard part of many pipelines~\cite{wang2019aleatoric,moshkov2020test,shanmugam2025}.
The average, however, assumes that every view still shows the labeled object.
A view that fails to show it pulls the average toward another class and can flip a correct prediction.

Such harmful views are common.
With a standard flip, crop and scale policy, a little over a third of the ImageNet predictions that TTA changes become wrong~\cite{shanmugam2021better}, and RandAugment views at test time do worse than crops and flips~\cite{lyzhov2020greedy}.
Even small shifts and crops can change a prediction~\cite{azulay2019deep,engstrom2019exploring}.
The same problem appears whenever several images of one scene are combined: the frames of a video or the readings of several sensors often include some that are blurred, occluded or missing~\cite{shankar2021image,yang2017neural,liu2017quality,xie2025robobev,ge2023metabev}.

We separate two kinds of harmful views (\cref{fig:overview}a and \cref{fig:regimes}).
A \emph{damaged view} is hurt by blur, noise, compression and the like~\cite{dodge2016understanding,hendrycks2019benchmarking}, and the damage is visible in the view itself. Fog in outdoor object detection and segmentation is one such example~\cite{Aryashad_2026_WACV}.
A \emph{wrong-object view} looks undistorted but shows something else.
In a photo of a dog, for example, a corner crop may show only the background or the object next to the dog.
Such crops are frequent, because random crops often miss the labeled object~\cite{yun2021relabeling} and many ImageNet images contain several objects~\cite{beyer2020done,tsipras2020imagenet}.

The two kinds need different treatment.
Nothing in a wrong-object crop reveals the mistake; it stands out only when compared with the other views.
So methods that judge each view by its own confidence~\cite{shu2022test,farina2024frustratingly} miss it: with three wrong-object views on ResNet-50, this confidence ranks them at chance (\cref{sec:analysis}).
Damage that hits every view in the same way, as in ImageNet-C, is the opposite case: comparing the views reveals little, and each view needs its own correction (\cref{tab:regimes}).

We propose \safe, which lets the views of an image correct and check one another while they pass through a frozen backbone (\cref{fig:overview}).
A small mixer after each stage of the backbone first finds a \emph{robust consensus} of the views around a Soft Medoid~\cite{geisler2020reliable}, a smooth version of the view closest to all others.
To reduce the effect of damage, the mixer then applies a \emph{per-view correction}, which rescales and shifts the features of each view using its own statistics and its distance to the consensus.
It also sends each view a \emph{consensus message} about how far the view is from the others.
The message is zero when all views agree, so a wrong-object view that disagrees with the rest stands out.
Finally, a \emph{learned readout} in the last mixer replaces the plain mean of standard TTA (\stdtta) with a weighted mean of the per-view predictions.
The mixers are trained once on labeled images (\cref{sec:protocol}) and start as an exact identity.
With three wrong-object views of eight, \safe keeps \nWthreeSafe\% on ResNet-50 while \stdtta falls to \nWthreeStd\% (\cref{fig:regimes}).
Since \safe needs no known-clean view, it also applies to the frames of a video (\cref{sec:vid}).

\noindent Our contributions are as follows:
\begin{itemize}[leftmargin=*,itemsep=1pt,topsep=2pt]
\item We show that damaged and wrong-object views need different treatment: comparing the views exposes wrong-object views, and shared damage needs a per-view correction (\cref{sec:regimes}).
\item We propose \safe, which gives each kind its own path inside a frozen backbone and adds \nParamsRfiftyPct\% more parameters to ResNet-50 and \nParamsVitbPct\% to ViT-B/16 (\cref{sec:analysis}). An idealized analysis shows how the medoid weights keep a harmful minority out of the consensus (\cref{sec:theory}).
\item We compare \safe with \nBaselines{} on identical views and with paired tests. It beats standard TTA with damaged views, with a minority of wrong-object views, on 1000-class ImageNet shifts and on real video, and on most test sets it beats standard TTA with a head fine-tuned on the same labeled images (\cref{sec:experiments,sec:analysis}).
\end{itemize}

%% file: sec/2_related.tex
\section{Related Work}
\label{sec:related}

\para{Test-time augmentation.}
Averaging predictions over flips, crops and scales has long been used to improve image classifiers~\cite{10.1145/3065386,Simonyan2014VeryDC,Szegedy2014GoingDW,kimura2021understanding}.
Several methods learn how to combine the views. AugTTA and ClassTTA~\cite{shanmugam2021better} learn non-negative logit weights per augmentation and per class, GPS~\cite{lyzhov2020greedy} greedily selects a policy, L2T~\cite{kim2020learning} predicts the loss of each transformation and keeps the best ones, and other methods learn global weights, blend augmented images or choose views per input~\cite{kimura2024tta,tursun2022learning,enomoto2024dynamic,ozturk2024intelligent}.
For vision-language models, TPT~\cite{shu2022test} and ZERO~\cite{farina2024frustratingly} keep the most confident views, MTA~\cite{zanella2024testtime} runs a robust mean-shift over the final embeddings, and PatAug~\cite{li2025pataug} adds class-specific patches learned against the text encoder.
Closest to our work are methods that combine the views inside the network. Sypetkowski \etal~\cite{sypetkowski2020augmentation} apply augmentations to intermediate features, SRT~\cite{lao2024subtoken} fuses view features at an intermediate ViT layer with a training-free mean or median, and others average or attend over intermediate representations~\cite{kim2022exploring,yang2024deep}.
These methods do not treat damaged and wrong-object views differently, whereas \safe gives each kind its own path inside the backbone.

\para{Test-time adaptation.}
Test-time training~\cite{10.5555/3524938.3525794} and normalization-statistics adaptation~\cite{10.5555/3495724.3496692,khurana2021sita,you2021test} update the model on the test data, and LAME~\cite{boudiaf2022parameter} and T3A~\cite{iwasawa2021test} adjust its outputs. TENT~\cite{wang2021tent}, EATA~\cite{niu2022efficient}, SAR~\cite{niu2023towards}, CoTTA~\cite{wang2022continual}, RoTTA~\cite{yuan2023robust}, DeYO~\cite{lee2024entropy}, TeSLA~\cite{Tomar2023TeSLATS} (with adversarial augmentations) and MEMO~\cite{zhang2022memo} minimize entropy-type objectives with gradients, and cache-based methods adapt vision-language models~\cite{karmanov2024efficient,zhang2024boostadapter}. All of them depend on the test stream~\cite{Liang_2024}.
A few malicious samples in a test batch can change the predictions of adapted models for the other samples~\cite{wu2023uncovering}, and MedBN~\cite{park2024medbn} replaces batch means by medians to resist them.
These works protect a batch of images. \safe protects the views of a single image, whose harmful members come from the TTA policy itself. It stays fixed after training and treats each test image alone.

\para{Robust aggregation and robust attention.}
The mean has breakdown point $0$, while the spatial median attains the optimal $1/2$~\cite{huber1964robust,hampel1974influence,hampel1986robust,donoho1983notion,lopuhaa1991breakdown,minsker2015geometric}, and robust aggregation protects distributed learning from faulty workers~\cite{blanchard2017machine,yin2018byzantine,pillutla2022robust}.
We build on the Soft Medoid~\cite{geisler2020reliable}, a differentiable medoid with breakdown point $\lfloor (n{+}1)/2 \rfloor / n$ for any fixed temperature.
Attention can itself be read as a kernel estimator~\cite{tsai2019transformer}, and several works make it robust to corrupted tokens~\cite{han2023designing,guo2023robustifying,nielsen2024elliptical}.
Set operators~\cite{zaheer2017deep,lee2019set,ilse2018attention,locatello2020object}, multi-view networks~\cite{su2015multiview,chen2021mvt,han2021trusted} and quality-aware set recognition~\cite{yang2017neural,liu2017quality,yang2019robust,zhu2017flowguided} fuse the members of a set with learned queries trained end-to-end.
We bring the robust estimator into such a learned fusion over the views of one image and analyze what it protects.
Multi-view self-supervised learning~\cite{chen2020simple,grill2020bootstrap,caron2020unsupervised} pulls the views of an image together in training; our consensus message measures at test time how far each view is from the others.

%% file: sec/3_method.tex
\section{Method}
\label{sec:method}

\safe adds a small mixer after each stage of a frozen classifier. Each mixer (A) finds a robust consensus of the views, (B) applies a per-view correction, and (C) sends every view a consensus message about how far it is from the others. The last mixer also has (D) a learned readout that weights the views (\cref{fig:overview}); \cref{alg:safe} lists one forward pass. Steps A and C form the \emph{consensus path}, and Step B the \emph{correction path}.

\para{Setting.}
A classifier $f$ is pretrained and frozen.
A TTA policy makes views $x_k=t_k(x)$, $k=1,\dots,K$, of a test image $x$ with label $y$, and \stdtta predicts $\hat p=\frac1K\sum_k\sm(f(x_k))$, while \notta uses the whole image alone, $\sm(f(x))$.
In the controlled tests (\cref{sec:protocol}), a harmful view replaces $x_k$ by $\tilde x_k$, made with a corruption $\phi$ (blur, noise or compression) or with another image $x'$ of label $y'\neq y$:
\begin{equation}
\tilde x_k=\begin{cases}\phi\big(t_k(x)\big)&\text{(damaged view)},\\[2pt] t_k(x')&\text{(wrong-object view)}.\end{cases}
\label{eq:harm}
\end{equation}
A damaged view carries a trace of $\phi$, whereas a wrong-object view is an ordinary view of $x'$, and only the other views of $x$ reveal it.
Off-box crops of real images (\cref{sec:natural}), which overlap no box of the labeled object, are the closest case that comes from $x$ itself.
We split $f$ into a stem, four stages and a head, insert a mixer after each stage, and pass the $K$ views of an image, its \emph{bundle}, through as one batch.
At a mixer, view $k$ has features $X_k$ and a summary $s_k\in\R^d$: the spatial mean for CNN and Swin maps, the CLS token for ViT.
Reordering the views reorders the outputs, and the readout ignores the order. Throughout, $m$ is the number of harmful views.

\para{A. Robust consensus.}
We use a scale-normalized form of the Soft Medoid of Geisler \etal~\cite{geisler2020reliable}.
With $D_i=\sum_j\|s_i-s_j\|_2$ and $\Dbar=\frac1K\sum_iD_i$,
\begin{equation}
w_i=\frac{\exp\!\big(-D_i/(\tau\Dbar)\big)}{\sum_j\exp\!\big(-D_j/(\tau\Dbar)\big)},\qquad u=\sum_{i=1}^K w_i s_i ,
\label{eq:medoid}
\end{equation}
with $\tau=0.1$.
Dividing by $\Dbar$ makes $w$ invariant to $s\mapsto\lambda Qs+b$, so one $\tau$ serves feature spaces whose scales differ by orders of magnitude; the price is the $1/2$ breakdown point of the fixed-temperature version (Suppl.~\cref{rem:scale}).
Step A also returns the relative dispersion of the bundle, the mean pairwise distance over the mean norm,
\begin{equation}
\delta=\frac{\Dbar/(K-1)}{\frac1K\sum_{i=1}^K\|s_i\|_2},
\label{eq:disp}
\end{equation}
which gates the message in \cref{eq:inject}.

\begin{algorithm}[t]
\caption{\safe at test time, for one bundle of $K$ views.}
\label{alg:safe}
\small
\begin{algorithmic}[1]
\Require frozen $f$ (stem, stages $F_{1:4}$, head), mixers, views $x_{1:K}$
\State $X_k\gets\mathrm{stem}(x_k)$ for all $k$ \Comment{one batch}
\For{$\ell=1,\dots,4$}
  \State $X_k\gets F_\ell(X_k)$;\ \ $s_k,\sigma_k\gets$ summary, spread of $X_k$
  \State $w,u,\delta\gets$ consensus of $s_{1:K}$ \Comment{A: \cref{eq:medoid,eq:disp}}
  \State $a_k,b_k\gets$ from $[s_k,\sigma_k,s_k-u]$ \Comment{B: \cref{eq:corr}}
  \State $m_k\gets W_O(M-v_k)$ \Comment{C: \cref{eq:attn,eq:msg}}
  \State $X_k\gets(1+g_c a_k)\odot X_k+g_c b_k+g\,m_k$ \Comment{\cref{eq:inject}}
\EndFor
\State $z_k\gets\mathrm{head}(X_k)$;\ \ $\pi\gets$ readout weights \Comment{D: \cref{eq:readout}}
\State \Return $\hat p=\sum_k\pi_k\,\sm(z_k)$
\end{algorithmic}
\end{algorithm}

\begin{table}[t]
\centering
\footnotesize
\setlength{\tabcolsep}{2.2pt}
\caption{\textbf{Each kind of harmful view needs its own path. \safe, which has both, is the best with a minority of wrong-object views and close to the best single path with damaged views.} ResNet-50, IN-100, standard policy, top-1 \%, \nEvalImages{} images, identical views. The wrong-object and the damaged columns are two separate experiments, each with $m$ harmful views of 8 and the rest clean. C: IN-100-C at severities 3 and 5.\noteSizeMatched{} $\Delta$: \safe minus the row named in the subscript, in points, with its paired $p$ (intervals: Suppl.~\cref{fig:supp_paths}). Bold: best of the column. $\Delta$ is computed from unrounded accuracies.\noteViewsRegimes}
\label{tab:regimes}
\fittab{\input{tables/tab_regimes}}
\vspace{-2mm}
\end{table}

\para{B. Per-view correction.}
This step reduces the effect of damage on each view, using the view's own statistics and its distance to the consensus (\textcircled{\scriptsize 1} in \cref{fig:overview}).
Besides the summary $s_k$, the mixer measures the spread of the view's features, $\sigma_k$: the standard deviation over spatial positions (CNN, Swin) or the mean and standard deviation over patch tokens (ViT).
A rank-$r$ bottleneck ($r=64$) reads these statistics and $s_k-u$, and returns a channel-wise scale $a_k$ and shift $b_k$~\cite{Perez_2018},
\begin{equation}
\begin{aligned}
h_k&=\mathrm{GELU}\big(W_C\,[\,s_k,\ \sigma_k,\ s_k-u\,]\big),\\
a_k&=\tanh(W_ah_k),\qquad b_k=W_bh_k .
\end{aligned}
\label{eq:corr}
\end{equation}

\begin{table*}[t]
\centering
\scriptsize
\setlength{\tabcolsep}{3pt}
\caption{\textbf{For ResNet-50, \safe beats every gradient-free baseline in \nMainBold{} of \nMainCols{} columns.} Top-1 \%, ImageNet-100 track, $K{=}8$. Std, Exp: clean images under the standard and the expanded policy. C: IN-100-C, all 75 cells. C$_{13}$: without brightness and contrast, which resemble view operations. Sk, R, A, V2: standard policy. 6/8: six of eight views damaged (\notta sees the clean image only, in brackets). A method with several settings shows its best setting per column, chosen on the test column, which favors the baselines (all settings: results archive). Tr.: \checkmark~trained or fit on the training split, $\circ$~temperature calibrated on it in some settings. Bold: best gradient-free value. Only strong baselines are shown, but $\Delta$ to best baseline uses the best of all \nBaselines{} and \notta in each column, bracketed values excluded (Suppl.~\ref{sec:supp_baselines}). Underlined: gradient-based reference above it on the same images. $\Delta$, $p$: paired difference of \safe. $^\ddagger$On subsets, with \notta on the same images.}
\label{tab:main}
\fittab{\input{tables/tab_main}}
\vspace{-2mm}
\end{table*}

\para{C. Consensus message.}
This step tells each view what the other views agree on (\textcircled{\scriptsize 2} in \cref{fig:overview}).
A medoid query alone does not keep outliers out of this message (\cref{prop:message}), so the medoid weights also enter the attention scores as a log-prior.
With rank-$r$ projections $q=W_Qu$, $k_i=W_Ks_i$, $v_i=W_Vs_i$ and
\begin{equation}
\alpha_i=\sm_i\!\Big(\frac{q^{\top}k_i}{\sqrt r}+\beta\log w_i\Big),\qquad M=\sum_{i=1}^K\alpha_i v_i ,
\label{eq:attn}
\end{equation}
with a learned $\beta$.
Since $\alpha_i\propto w_i^{\beta}\exp(q^{\top}k_i/\sqrt r)$, the log-prior multiplies each attention weight by $w_i^{\beta}$, and $\beta=0$ gives plain cross-attention with a medoid query.
View $k$ then receives the difference between the consensus value and its own value,
\begin{equation}
m_k=W_O\,(M-v_k)=W_O\sum_{i=1}^K\alpha_i\,(v_i-v_k) .
\label{eq:msg}
\end{equation}
The message is zero when the views agree.
A view that disagrees with the others receives a large message, which exposes a wrong-object view (\cref{sec:regimes}), while in the setting of \cref{prop:safety} the views that form the consensus are moved little.

\para{Gated update.}
The correction and the message then update the view,
\begin{equation}
X_k\leftarrow(1+g_c\,a_k)\odot X_k+g_c\,b_k+g\,m_k ,
\label{eq:inject}
\end{equation}
broadcast over spatial positions, with two gates: $g_c=\tanh(\gamma_c)$ for the correction and $g=\tanh(\gamma)\,\sigma(\theta_1\log\delta+\theta_0)$ for the message.
For ViT the message and the shift are added to the CLS token. The patch tokens get their own scale and shift from $h_k$, except in the last mixer (the head reads only the CLS token).
Since $W_O$, $W_a$ and $W_b$ start at zero, each mixer starts as an exact identity (initialization and numerical details: Suppl.~\ref{sec:supp_protocol}).

\para{D. Learned readout.}
\stdtta gives every view the same weight.
In \safe the last mixer scores each view by its own statistics and its agreement with the others (\textcircled{\scriptsize 3} in \cref{fig:overview}),
\begin{equation}
\begin{aligned}
\pi&=\sm_k\big(v_\pi^{\top}h_k+c_\pi\log w_k\big),\\
\hat p&=\textstyle\sum_{k=1}^K\pi_k\,\sm(z_k),
\end{aligned}
\label{eq:readout}
\end{equation}
where $z_k$ are the per-view logits. At initialization, $v_\pi=c_\pi=0$ and the readout is the plain mean.
After training, a damaged or disagreeing view gets a lower weight (\cref{sec:analysis}).

\para{Cost and insertion points.}
The mixers act on pooled statistics of the $K$ views and apply one channel-wise scale and shift per view, so the extra compute over \stdtta is small (\cref{sec:analysis}; insertion points and widths: Suppl.~\cref{tab:insertion}).

\para{Training.}
The backbone stays frozen in evaluation mode and only the mixers are trained.
Each training image gives $K=8$ views: the image itself and random crops, flips or RandAugment-style operations. With probability $0.25$ an image-level shift is applied first, and with probability $0.75$ a random number $m\in\{1..K\}$ of views is replaced by outliers, among them crops of \emph{another} image (all operations: Suppl.~\cref{tab:protocol}).
None of these operations is an ImageNet-C corruption type~\cite{mintun2021interaction}.
With $p^{\mathrm{clean}}$ denoting the frozen backbone's prediction on the original image, the loss is
\begin{equation}
\begin{aligned}
\mathcal{L}=\frac1K\sum_{k}\Big[&\mathrm{CE}\big(z_k,y\big)+\mathrm{KL}\big(p^{\mathrm{clean}}\,\|\,\sm(z_k)\big)\Big]\\
&+\mathrm{CE}(\hat p,y)+\lambda\,\Omega ,
\end{aligned}
\label{eq:loss}
\end{equation}
so the test-time readout is trained directly.
The penalty $\Omega=\sum_{\ell}\big(|\tanh\gamma_\ell|\,\|W_O^{\ell}\|_F+|\tanh\gamma_{c,\ell}|\,(\|W_a^{\ell}\|_F+\|W_b^{\ell}\|_F)\big)$, weighted by $\lambda=0.05$, keeps the mixers close to the identity where they are not needed.
The KL term stops the mixers from favoring the training classes when the training set covers only some of the classes. On the 1000-class track the per-view terms of a mini-batch are averaged only over the set $\mathcal{V}$ of its views that do not show another image (they vanish if $\mathcal{V}=\emptyset$), a choice made on validation (Suppl.~\ref{sec:supp_protocol}).
All parts are trained together, so the correction can use the consensus through its input $s_k-u$.
We train with Adam for 2 epochs on ImageNet-100 and 5 on the 1000-class data (all settings: Suppl.~\cref{tab:protocol}).
The correction, message and readout designs were selected on the validation split (Suppl.~\ref{sec:supp_protocol}).

%% file: tables/tab_regimes.tex
\begin{tabular}{@{}lccccc|cc|cc@{}}
\toprule
 & \multicolumn{5}{c}{Wrong-object views, $m$ of 8} & \multicolumn{2}{c}{Damaged, $m$ of 8} &  &  \\
\cmidrule(lr){2-6}\cmidrule(lr){7-8}
Method & 1 & 2 & 3 & 4 & 5 & 6 & 8 & Clean & C \\
\midrule
\stdtta & 92.1 & 89.1 & 82.7 & 48.8 & 14.4 & 87.5 & 48.1 & 92.9 & 60.3 \\
Median logit & 92.8 & 92.5 & 92.3 & 8.5 & 0.1 & 44.9 & 22.3 & 92.7 & 59.5 \\
TPT-style sel. & 60.8 & 54.6 & 51.1 & 48.3 & \textbf{46.0} & 87.1 & 52.8 & 92.6 & 60.3 \\
MTA-style mode & 93.0 & 92.9 & 92.8 & 47.9 & 0.1 & 76.1 & 36.4 & 92.8 & 59.7 \\
Correction-only & 93.0 & 90.7 & 84.8 & \textbf{49.6} & 12.2 & 90.8 & 58.9 & 93.6 & \textbf{62.5} \\
\quad size-matched & 93.1 & 90.9 & 84.9 & 49.1 & 12.4 & 90.9 & \textbf{59.2} & 93.6 & 62.1 \\
Consensus-only & 93.2 & 93.2 & 92.4 & 46.5 & 1.0 & \textbf{92.6} & 57.6 & 93.5 & 60.7 \\
\safe & \textbf{94.2} & \textbf{94.0} & \textbf{93.4} & 47.6 & 0.5 & 92.2 & 57.8 & \textbf{94.1} & 62.2 \\
\midrule
$\Delta_{\mathrm{corr}}$ & $+$1.2 & $+$3.3 & $+$8.6 & $-$1.9 & $-$11.7 & $+$1.4 & $-$1.2 & $+$0.5 & $-$0.3 \\
{\scriptsize\quad$p$} & {\scriptsize $<$.001} & {\scriptsize $<$.001} & {\scriptsize $<$.001} & {\scriptsize 0.02} & {\scriptsize $<$.001} & {\scriptsize $<$.001} & {\scriptsize 0.04} & {\scriptsize 0.004} & {\scriptsize 0.06} \\
$\Delta_{\mathrm{size}}$ & $+$1.1 & $+$3.1 & $+$8.4 & $-$1.5 & $-$11.8 & $+$1.2 & $-$1.5 & $+$0.5 & $+$0.1 \\
{\scriptsize\quad$p$} & {\scriptsize $<$.001} & {\scriptsize $<$.001} & {\scriptsize $<$.001} & {\scriptsize 0.08} & {\scriptsize $<$.001} & {\scriptsize $<$.001} & {\scriptsize 0.01} & {\scriptsize 0.006} & {\scriptsize 0.40} \\
$\Delta_{\mathrm{cons}}$ & $+$1.0 & $+$0.8 & $+$1.0 & $+$1.1 & $-$0.5 & $-$0.4 & $+$0.2 & $+$0.6 & $+$1.5 \\
{\scriptsize\quad$p$} & {\scriptsize $<$.001} & {\scriptsize $<$.001} & {\scriptsize $<$.001} & {\scriptsize 0.10} & {\scriptsize $<$.001} & {\scriptsize 0.19} & {\scriptsize 0.71} & {\scriptsize 0.006} & {\scriptsize $<$.001} \\
$\Delta_{\mathrm{Std}}$ & $+$2.1 & $+$4.9 & $+$10.6 & $-$1.2 & $-$13.9 & $+$4.7 & $+$9.7 & $+$1.2 & $+$1.9 \\
{\scriptsize\quad$p$} & {\scriptsize $<$.001} & {\scriptsize $<$.001} & {\scriptsize $<$.001} & {\scriptsize 0.16} & {\scriptsize $<$.001} & {\scriptsize $<$.001} & {\scriptsize $<$.001} & {\scriptsize $<$.001} & {\scriptsize $<$.001} \\
\bottomrule
\end{tabular}

%% file: tables/tab_main.tex
\begin{tabular}{@{}lc@{\hspace{7pt}}ccccccccc@{\hspace{7pt}}ccccccccc@{}}
\toprule
 &  & \multicolumn{9}{c}{ResNet-50} & \multicolumn{9}{c}{ViT-B/16} \\
\cmidrule(lr){3-11}\cmidrule(lr){12-20}
Method & Tr. & Std & Exp & C & C$_{13}$ & Sk & R & A & V2 & 6/8 & Std & Exp & C & C$_{13}$ & Sk & R & A & V2 & 6/8 \\
\midrule
\notta &  & 93.5 & 93.5 & 69.2 & 66.6 & 49.5 & 55.3 & 31.8 & 86.4 & (93.5) & 95.7 & 95.7 & 87.4 & 86.8 & 71.1 & 70.8 & 63.4 & 90.5 & (95.7) \\
\stdtta (softmax mean) &  & 92.9 & 93.4 & 70.2 & 67.7 & 50.1 & 55.4 & 33.2 & 87.4 & 87.5 & 95.6 & 95.9 & 88.1 & 87.5 & 70.3 & 71.7 & 64.4 & 90.5 & 92.7 \\
Median logit &  & 92.7 & 93.1 & 69.4 & 67.0 & 49.8 & 55.0 & 32.2 & 87.0 & 44.9 & 95.5 & 95.7 & 87.7 & 87.0 & 69.5 & 71.4 & 62.4 & 90.4 & 78.8 \\
TPT-style selection~\cite{shu2022test} & $\circ$ & 92.9 & 93.2 & 70.3 & 67.9 & 50.5 & \textbf{56.3} & 36.2 & \textbf{88.0} & 87.9 & 95.6 & 96.0 & 88.2 & 87.5 & 70.7 & \textbf{72.2} & 66.0 & \textbf{90.6} & 93.3 \\
MTA-style mode~\cite{zanella2024testtime} &  & 92.8 & 93.2 & 69.7 & 67.2 & 50.0 & 55.0 & 31.6 & 87.1 & 76.1 & 95.6 & 95.8 & 87.9 & 87.3 & 69.8 & 71.5 & 63.1 & 90.2 & 89.3 \\
Anchored weights (whole image) &  & 93.0 & 93.4 & 70.3 & 67.9 & 50.3 & 55.3 & 33.1 & 87.8 & 59.2 & 95.7 & 95.8 & 88.2 & 87.6 & 71.0 & 71.9 & 64.9 & \textbf{90.6} & 71.2 \\
SRT-style mid fusion~\cite{lao2024subtoken} &  & 92.9 & 93.3 & 70.1 & 67.6 & 50.1 & 55.3 & 33.2 & 87.5 & 86.5 & 95.6 & 95.9 & 88.1 & 87.5 & 70.2 & 71.7 & 65.0 & 90.4 & 92.7 \\
\midrule
AugTTA~\cite{shanmugam2021better} & \checkmark & 93.2 & 93.2 & 69.7 & 67.1 & 49.7 & 55.8 & 31.3 & 86.9 & 78.3 & 95.7 & 96.0 & 88.2 & 87.6 & 71.1 & 71.8 & 63.8 & 90.4 & 89.5 \\
GPS~\cite{lyzhov2020greedy} & \checkmark & 93.4 & 93.5 & 70.0 & 67.5 & 49.9 & 56.3 & 32.1 & 87.0 & 86.7 & 95.7 & 96.0 & 88.2 & 87.6 & \textbf{71.2} & 71.9 & 65.7 & 90.2 & 92.3 \\
SetAgg (late fusion) & \checkmark & 92.9 & 93.3 & 69.7 & 67.2 & 50.1 & 54.9 & 32.6 & 87.4 & 82.4 & 95.6 & 95.9 & 88.0 & 87.3 & 69.8 & 71.7 & 63.8 & 90.1 & 92.7 \\
L2T~\cite{kim2020learning} & \checkmark & 92.9 & 93.4 & 70.0 & 67.6 & 49.7 & 54.7 & 32.8 & 87.8 & 77.1 & 95.7 & 95.9 & 87.9 & 87.3 & 70.1 & 71.2 & 63.4 & 90.0 & 87.7 \\
\midrule
\textbf{\safe} (ours) & \checkmark & \textbf{94.1} & \textbf{94.3} & \textbf{71.8} & \textbf{69.5} & \textbf{50.8} & 55.4 & \textbf{40.6} & 87.8 & \textbf{92.2} & \textbf{96.3} & \textbf{96.2} & \textbf{88.5} & \textbf{87.9} & 70.0 & 71.7 & \textbf{66.5} & 90.2 & \textbf{93.9} \\
\midrule
$\Delta$ to best baseline &  & $+$0.6 & $+$0.8 & $+$1.5 & $+$1.7 & $+$0.3 & $-$1.0 & $+$3.8 & $-$0.2 & $+$4.0 & $+$0.6 & $+$0.2 & $+$0.2 & $+$0.2 & $-$1.2 & $-$0.4 & $+$0.4 & $-$0.4 & $+$0.6 \\
{\scriptsize\quad$p$ (paired)} &  & {\scriptsize 0.01} & {\scriptsize 0.001} & {\scriptsize $7{\cdot}10^{-25}$} & {\scriptsize $4{\cdot}10^{-27}$} & {\scriptsize 0.45} & {\scriptsize 0.07} & {\scriptsize 0.009} & {\scriptsize 0.88} & {\scriptsize $4{\cdot}10^{-24}$} & {\scriptsize $5{\cdot}10^{-4}$} & {\scriptsize 0.20} & {\scriptsize 0.04} & {\scriptsize 0.05} & {\scriptsize $8{\cdot}10^{-4}$} & {\scriptsize 0.39} & {\scriptsize 0.81} & {\scriptsize 0.57} & {\scriptsize 0.09} \\
$\Delta$ to \stdtta &  & $+$1.2 & $+$0.9 & $+$1.7 & $+$1.8 & $+$0.7 & 0.0 & $+$7.4 & $+$0.4 & $+$4.7 & $+$0.7 & $+$0.4 & $+$0.3 & $+$0.3 & $-$0.3 & 0.0 & $+$2.1 & $-$0.3 & $+$1.3 \\
{\scriptsize\quad$p$ (paired)} &  & {\scriptsize $5{\cdot}10^{-7}$} & {\scriptsize $7{\cdot}10^{-4}$} & {\scriptsize $3{\cdot}10^{-30}$} & {\scriptsize $7{\cdot}10^{-33}$} & {\scriptsize 0.04} & {\scriptsize 1.00} & {\scriptsize $3{\cdot}10^{-8}$} & {\scriptsize 0.61} & {\scriptsize $4{\cdot}10^{-31}$} & {\scriptsize $1{\cdot}10^{-4}$} & {\scriptsize 0.03} & {\scriptsize 0.002} & {\scriptsize 0.002} & {\scriptsize 0.35} & {\scriptsize 1.00} & {\scriptsize 0.04} & {\scriptsize 0.71} & {\scriptsize $7{\cdot}10^{-5}$} \\
\midrule
\multicolumn{20}{@{}l}{\emph{Gradient-based references (adapt the backbone at test time)}} \\
TENT~\cite{wang2021tent} &  & 92.6 & 92.6 & \underline{74.4} & \underline{72.9} & \underline{51.3} & 52.6 & 23.1 & 86.5 & -- & 95.7 & 95.7 & 87.6 & 87.0 & 71.1 & 70.9 & 63.2 & 90.6 & -- \\
MEMO$^{\ddagger}$~\cite{zhang2022memo} &  & 95.0 & 95.0 & 69.2 & 66.8 & 53.7 & 61.5 & 39.0 & 87.0 & -- & 95.3 & 95.3 & 86.7 & 85.8 & 67.3 & 72.8 & 65.9 & 90.2 & -- \\
\notta on the MEMO subset$^{\ddagger}$ &  & 94.7 & 94.7 & 65.1 & 62.4 & 50.0 & 58.2 & 32.1 & 86.6 & -- & 96.0 & 96.0 & 86.2 & 85.4 & 69.7 & 71.9 & 63.4 & \underline{90.7} & -- \\
\bottomrule
\end{tabular}

%% file: sec/4_theory.tex
\section{Why a Medoid Prior: A Motivating Analysis}
\label{sec:theory}
Each design choice of the consensus path is motivated by a property of an idealized mixer.
The medoid query gives outlier views a small weight (\cref{prop:medoid}), the log-prior carries this small weight into the message (\cref{prop:message}), and the consensus-minus-self message leaves agreeing views alone (\cref{prop:safety}).
The propositions concern an idealized mixer and do not certify the trained network, so we end by measuring the trained mixers. Proofs are in Suppl.~\ref{sec:proofs}.

\para{Setting.}
Of the $K$ views, a set $\C$ of $K-m$ views is clean, and the other $m<K/2$ views form a set $\Ocal$ of outliers.
The clean summaries lie close to a center $c$, and the outliers lie far from it:
\begin{equation}
\begin{aligned}
&\|s_i-c\|\le r_c &&(i\in\C),\\
&\rho\le\rho_o:=\|s_o-c\|\le\eta\rho &&(o\in\Ocal),
\end{aligned}
\label{eq:setting}
\end{equation}
with $\eta\ge1$.
The results cover the consensus path (Steps A and C) only.

\begin{proposition}[Scale-free outlier suppression]
\label{prop:medoid}
Let $w$ be the medoid weights of \cref{eq:medoid}, and let the clean views be tight, $r_c\le m(K-m)\rho/(2K^2)$.
Then for every outlier $o$ and every clean view $i$,
\begin{equation}
\begin{aligned}
\frac{w_o}{w_i}&=\exp\!\Big(-\frac{D_o-D_i}{\tau\Dbar}\Big)\\
&\le\exp\!\Big(-\frac{\kappa_\eta(K,m)-c_{K,m}\,r_c/\rho}{\tau}\Big),
\end{aligned}
\label{eq:prop1}
\end{equation}
where $c_{K,m}$ depends only on $K$ and $m$, and the margin is
\begin{align}
\kappa_\eta(K,m)&=\frac{K(K-2m)}{2\,[K(1+(m-1)\eta)-m^2]},\label{eq:kappa}\\
\kappa(K,m)&:=\kappa_1(K,m)=\frac{K(K-2m)}{2m(K-m)} .\nonumber
\end{align}
For coincident (colluding) outliers with $\eta=1$, the bound is tight as $r_c\to0$.
\end{proposition}

\noindent\emph{In words:} for tight clean views, a minority of outliers gets an exponentially small medoid weight at any feature scale.
For $K=8$ and $\tau=0.1$ the factor $e^{-\kappa/\tau}$ is $e^{-34.3}$ for $m=1$, $e^{-13.3}$ for $m=2$ and $e^{-5.3}$ for $m=3$.

\begin{proposition}[The message is protected only through the log-prior]
\label{prop:message}
Let $\zeta_i=q^{\top}k_i/\sqrt r$ be the attention scores, with $|\zeta_i|\le A$ for all views.
\begin{enumerate}[label=(\roman*),leftmargin=*,itemsep=1pt,topsep=2pt]
\item With the log-prior ($\beta>0$), $\alpha_o/\alpha_i\le e^{2A}\,(w_o/w_i)^{\beta}$ for every outlier $o$ and clean view $i$, and the outliers' share of the message is
\begin{equation}
\textstyle\sum_{o\in\Ocal}\alpha_o\le m\,e^{2A-\beta(\kappa_\eta-c_{K,m}r_c/\rho)/\tau}.
\label{eq:prop2}
\end{equation}
\item Without it ($\beta=0$), there are configurations in which $q$ equals its value on the clean views alone and one outlier receives $\alpha_o=e^{2A}/(e^{2A}+K-1)$ at any distance. The message then has breakdown point $1/K$.
\end{enumerate}
\end{proposition}

\noindent\emph{In words:} a robust query alone does not protect $M$, because an outlier can still get a high score. The log-prior carries the suppression of \cref{prop:medoid} from $u$ over to the attention weights of $M$. Part (i) assumes bounded scores, which our unnormalized keys do not guarantee.

\begin{remark}[Wrong-object views and the breakdown point]
\label{rem:foreign}
Wrong-object views taken from the same other image are coincident (colluding) outliers, the worst case of \cref{prop:medoid}.
For $m<K/2$ they are suppressed by $e^{-\kappa/\tau}$. At $m=K/2$ the two clusters tie ($\kappa=0$), and without an anchor or other asymmetry, no permutation-invariant rule that sees only the views can tell them apart. At $m>K/2$ the consensus follows the majority, as in \cref{tab:regimes}.
\end{remark}

\begin{proposition}[The message is selective]
\label{prop:safety}
Let $m_k=W_O(M-v_k)$ be the message of \cref{eq:msg} and $\epsilon_\alpha=\sum_{o\in\Ocal}\alpha_o$ the outlier share bounded in \cref{prop:message}.
\begin{enumerate}[label=(\roman*),leftmargin=*,itemsep=1pt,topsep=2pt]
\item If all views have the same summary, then $m_k=0$ for every view and any parameters.
\item If $W_O=W_a=W_b=0$, $v_\pi=0$ and $c_\pi=0$, \safe equals \stdtta exactly. A view inside the consensus is moved little (Suppl.~\cref{eq:prop3a,eq:prop3b}).
\end{enumerate}
\end{proposition}

\para{What the trained mixers do.}
On real bundles, wrong-object views get almost no share of the message at the last mixer (Suppl.~\cref{tab:theory,tab:theory_beta0}).
With three of eight, the median share is \nThRWThreeShare{} on ResNet-50 and \nThVWThreeShare{} on ViT-B/16, against $3/8$ for an equal share.
Compared with a model trained without the prior ($\beta{=}0$), the prior lowers the share of wrong-object views in all \nThBzWAll{} cases (every mixer, both backbones, $m\le3$), as \cref{prop:message} suggests.

%% file: sec/5_experiments.tex
\section{Experiments}
\label{sec:experiments}

\subsection{Protocol}
\label{sec:protocol}

\para{Data.}
The \emph{ImageNet-100 track}~\cite{tian2020contrastive} (IN-100) has 100 classes. We test on its validation images (5,000); on \emph{IN-100-C}, the ImageNet-C~\cite{hendrycks2019benchmarking} images of these classes (15 corruption types at 5 severities, 2,000 images per cell); and on the IN-100 classes of ImageNet-V2, -Sketch, -R and -A~\cite{recht2019imagenet,wang2019learning,hendrycks2021many,hendrycks2021natural} (1,000, 5,000, 2,286 and 680 images).
Mixers and learned baselines are trained on one half of the IN-100 training images (63,344); the other half is the validation split (Suppl.~\ref{sec:supp_protocol}). Both halves are part of the backbones' ImageNet-1k training data.
On the \emph{1000-class track}, as in learned TTA aggregation~\cite{shanmugam2021better}, the mixers are trained on held-out labeled images: one half of the ImageNet-1k validation set (25 per class).
We test 1000-way on the other half (Val, 25,000 images) and on ImageNet-C (75 cells, each a fixed subset of 3,000 images from Val), ImageNet-R and -A (their 200 classes), ImageNet-Sketch and ImageNet-V2, the last also with damaged and wrong-object views.
On this track, model selection uses the 10,683 images of ImageNet-V2~\cite{recht2019imagenet} outside its matched-frequency test set. Early pilots that set the loss weights, the image-level shifts of the curriculum and the use of both paths saw test images: IN-100 val (part of the 1000-class test half), IN-100-C, ImageNet-V2 and ImageNet-C noise. The recipe re-selected on the validation split alone keeps every gain with harmful views on IN-100, loses some gains on its shifted sets with ResNet-50, and at 1000 classes still beats \stdtta and the whole image on \nValKWins{} of \nValKCols{} natural test columns (Suppl.~\ref{sec:supp_reselect}). No other design choice saw the test half, the box crops of \cref{sec:natural} or the 900 classes outside IN-100.

\begin{table}[t]
\centering
\footnotesize
\setlength{\tabcolsep}{3pt}
\caption{\textbf{The gains over standard TTA hold at ImageNet scale with 1000 classes.} Top-1 \%, 1000-way (R, A: their 200 classes), mixers trained on half of ImageNet-1k val. Val: the other half. C: 75 ImageNet-C cells of 3,000 images. V2: ImageNet-V2, also with six damaged (dam.) or three wrong-object (wr.) views. Best baseline: best gradient-free one per column. Next three rows: ablations. Marks as in \cref{tab:main}. All backbones: Suppl.~\cref{fig:supp_backbones}.\noteStar\noteCthirty}
\label{tab:in1k}
\fittab{\input{tables/tab_in1k}}
\end{table}

\para{Backbones and views.}
All backbones are frozen ImageNet-1k classifiers from timm~\cite{rw2019timm}: ResNet-18 and -50~\cite{He2015DeepRL}, EfficientNet-B0~\cite{tan2019efficientnet}, ConvNeXt-T and -S~\cite{liu2022convnet}, ViT-S/16 and ViT-B/16~\cite{dosovitskiy2021image} (both pretrained on ImageNet-21k) and Swin-T~\cite{liu2021swin}.
Every method uses $K=8$ views. The \emph{standard} policy is identity, flip, a $0.875$ center crop with and without flip, and four corner crops.
The \emph{expanded} policy is identity, flip, rotation by $20^\circ$, shear $0.3$, solarize, posterize to 3 bits, contrast $0.3$ and zoom $0.5$~\cite{cubuk2020randaugment,shanmugam2021better}.
The \emph{multi-crop} policy is the whole image and seven random crops that each cover 8 to 40\% of it, with random flips.
For \emph{damaged views} we apply severe Gaussian blur, Gaussian noise or JPEG compression to $m$ of the $K$ views; none of these is used in training.
For \emph{wrong-object views} we replace $m$ views by the corresponding views of one image of another class (the donor).
Crops of other images are among the training outliers, but there each replaced view comes from a different image; here all $m$ views share one donor.
All methods see identical views.
We report top-1 accuracy, with the logits restricted to the evaluation classes, and paired differences with 95\% bootstrap intervals and exact McNemar tests. Over corruption cells the unit is the image (bootstrap over images, paired $t$-test on per-image means).

\para{Baselines.}
We compare with \nBaselines{} (\cref{tab:main}, Suppl.~\ref{sec:supp_baselines}).
The gradient-free ones use the same cached views. They are training-free rules (\eg TPT-style selection~\cite{shu2022test} and ZERO voting~\cite{farina2024frustratingly}), feature-level rules, and methods learned on the same images and outliers as \safe: AugTTA, ClassTTA~\cite{shanmugam2021better}, GPS~\cite{lyzhov2020greedy}, L2T~\cite{kim2020learning} and SetAgg, an attention aggregator over per-view outputs. Four of the training-free rules trust the whole image or take a Soft Medoid of the view logits (Suppl.~\cref{tab:anchor_main}); they also count toward the best baseline and its paired test. For PatAug~\cite{li2025pataug} we evaluate its voting rule.
The SRT-style fusion and the MTA-style mode are our re-implementations of the ideas of SRT~\cite{lao2024subtoken} and MTA~\cite{zanella2024testtime} on classifier features.
TENT~\cite{wang2021tent} and MEMO~\cite{zhang2022memo} adapt the backbone with gradients at test time, and we list them as references.

\subsection{Two kinds of harmful views}
\label{sec:regimes}

\para{\safe handles both kinds.}
\cref{tab:regimes} compares \safe with two ablations: a \emph{correction-only} mixer, which removes both the message and the input $s_k-u$ of the correction and so sees one view at a time, and a \emph{consensus-only} mixer, which keeps only the message (ViT-B/16 and more ablations: Suppl.~\cref{tab:regimes_vitb,fig:supp_ablations}).
As long as fewer than $K/2$ views show the wrong object, \safe beats \stdtta in every column, by \nWthreeGain{} points with three wrong-object views and by \nDsixGain{} points with six damaged views (every $m$: \cref{fig:regimes}).
At $m=K/2$ it is no better than \stdtta, and beyond that it falls far below \stdtta because the consensus follows the donor, as \cref{rem:foreign} predicts.

\begin{table}[t]
\centering
\footnotesize
\setlength{\tabcolsep}{3pt}
\caption{\textbf{Bundles of 8 real video frames} (ImageNet-Vid-Robust, 1,109 clips, 30 classes), mean of \nVidDraws{} frame draws. 1000-class mixers, never trained on video. Best rule: best training-free rule of \cref{tab:main}. Learned: best of SetAgg and a feature-level Set Transformer, trained on the mixers' data. Same data: head fine-tuned on the mixers' images, with \stdtta. $p$: paired $t$-test over clips against the best other column, learned ones included; $p_{\mathrm{free}}$: against the best training-free column. --: not run.}
\label{tab:vid}
\fittab{\input{tables/tab_vid}}
\end{table}

\para{Each kind needs its own path.}
Wrong-object views need the comparison across views.
With three of them, \safe reaches \nWthreeSafe\% while correction-only stays at \nWthreeCorr\%.
A correction-only mixer with at least as many parameters reaches only \nWthreeCorrL\%, so the gain comes from comparing the views.
Damage shared by all views needs the per-view correction instead.
On IN-100-C (severities 3 and 5) every view carries the same corruption, so comparing the views reveals little: consensus-only stays close to \stdtta, while correction-only gains the most (column C of \cref{tab:regimes}).
With six damaged views both paths help on their own, and the consensus path helps more.
When both kinds appear in the same bundle, \safe beats \stdtta in every column on both backbones, with 100 and with 1000 classes (Suppl.~\cref{tab:mixed}).
Output-level rules handle at most one kind (\cref{tab:regimes}), and so do learned aggregators fit on the same outliers: the best of them reaches \nLrnRWThreeBest\% with three wrong-object views but falls below \stdtta with six damaged views (Suppl.~\cref{tab:learned}).

\subsection{Main comparison}
\label{sec:main}

For ResNet-50, \safe beats every gradient-free baseline in \nMainBold{} of the \nMainCols{} columns of \cref{tab:main}, and for ViT-B/16 in \nVMainBold.
With paired $p<0.05$, the ResNet-50 gain is significant in \nMainSigBest{} columns against the best baseline and in \nMainSigStd{} against \stdtta; on ViT-B/16 the gain over \stdtta is significant in \nVMainSigStd.
On clean images \safe beats both \stdtta and \notta (\nCleanSafe\% on ResNet-50).
On IN-100-C its gain over \stdtta grows with severity (Suppl.~\cref{fig:inc}), and on IN-100-A it raises \stdtta from \nAStd\% to \nASafe\%.

\subsection{ImageNet scale, 1000 classes}
\label{sec:in1k}

\para{The gains hold with 1000 classes.}
With mixers trained on held-out ImageNet-1k images, \safe beats \stdtta in all eight columns of \cref{tab:in1k} on both backbones. On every natural test set (Val, C, R, A, Sketch and V2) it also beats the whole image alone. The ablation rows show the split of \cref{sec:regimes}: correction-only mixers come close to \safe on natural shifts, as on IN-100-C, but not with wrong-object views.
On all \nKallBackbones{} backbones, \safe beats \stdtta on ImageNet-C, on ImageNet-A and with three wrong-object views, with three seeds for ResNet-50 and ViT-B/16 (Suppl.~\cref{fig:supp_backbones}).
On spatter, the only one of the four extra ImageNet-C corruptions that no design choice saw, \safe raises \stdtta on both backbones (all four: Suppl.~\cref{tab:cx}).
The same recipe also raises \stdtta on every shifted test set with CLIP ViT-B/16, whose zero-shot head is kept while the mixers are trained with labels (Suppl.~\ref{sec:supp_clip}).

\subsection{Real crops that miss the object}
\label{sec:natural}

Donor views are a controlled stress test, but the test policy itself also produces views that miss the object, because small random crops often do.
On clean IN-100 images, \stdtta drops from \nCleanStd\% under the standard policy to \nMcStd\% under multi-crop, while \safe keeps \nMcSafe\%, close to the whole image (\nCleanNoTTA\%, Suppl.~\cref{tab:policies_full,tab:policies_in1k}).
To get such real views at 1000 classes, we use the annotated boxes of the ImageNet validation set~\cite{russakovsky2015imagenet,choe2020evaluating}.
A random crop is \emph{off-box} when it overlaps no annotated box of the label (it may still show context) and \emph{on-box} when at least half of it lies inside the boxes. A bundle holds the whole image, $7-m$ on-box and $m$ off-box crops.
With the 1000-class mixers of \cref{sec:in1k} and five off-box crops of eight (test half), \safe keeps \nBoxKRFSafe\% on ResNet-50 and \nBoxKVFSafe\% on ViT-B/16, while \stdtta falls to \nBoxKRFStd\% and \nBoxKVFStd\%.
\safe matches the whole image alone on ResNet-50 and is slightly better on ViT-B/16. On both backbones it beats the strongest baseline, which weights each view by its agreement with the whole image (Suppl.~\cref{tab:box_k}).

\subsection{Real video frames, no clean view}
\label{sec:vid}

\begin{table}[t]
\centering
\footnotesize
\setlength{\tabcolsep}{2.2pt}
\caption{\textbf{In most columns, \safe beats a head fine-tuned on the same data and improves the fine-tuned network.} 1000 classes, top-1 \%, columns of \cref{tab:in1k}, with C$_{30}$ (ImageNet-C at severities 3 and 5) in place of C. FT: classifier head fine-tuned on the images, views and loss that train the mixers. FT + \safe: mixers trained on top of it. Bold: best of the three rows. CLIP and the ImageNet-100 track: Suppl.~\cref{tab:onft}.}
\label{tab:onft_main}
\fittab{\input{tables/tab_onft_main}}
\end{table}

Video has no whole image to trust: neighboring frames of a clip show the same object, but any of them may be blurred, occluded or seen from a hard angle~\cite{shankar2021image}.
We draw 8 frames from each clip of ImageNet-Vid-Robust and treat them as the views of one bundle (\cref{tab:vid}).
With the unchanged 1000-class mixers, \safe gains \nVidGainMin{} to \nVidGainMax{} points over \stdtta and beats every training-free rule on all \nVidBackbones{} backbones, significantly on \nVidSigFree{} (column $p_{\mathrm{free}}$).
It has the highest accuracy on \nVidWins{} of the \nVidBackbones{} backbones, above the learned aggregators trained on the same data and, on the three backbones where we ran it, the fine-tuned head.
Without the consensus path (correction-only mixers), accuracy falls to \nVidResNetFiveZeroCorr\% on ResNet-50, below the best learned aggregator and the fine-tuned head, and to \nVidViTBOneSixCorr\% on ViT-B/16 (Suppl.~\ref{sec:supp_vid}).

%% file: tables/tab_in1k.tex
\begin{tabular}{@{}lc@{\hspace{6pt}}cccc@{\hspace{6pt}}ccc@{}}
\toprule
 & \multicolumn{1}{c}{Clean} & \multicolumn{4}{c}{Shift test sets} & \multicolumn{3}{c}{ImageNet-V2} \\
\cmidrule(lr){2-2}\cmidrule(lr){3-6}\cmidrule(l){7-9}
Method & Val & C & R & A & Sk & V2 & 6/8 dam. & 3/8 wr. \\
\midrule
\multicolumn{9}{@{}l}{\emph{ResNet-50}} \\
\quad \notta & 80.2 & 48.2 & 41.7 & 16.5 & 29.6 & 69.4 & (69.4) & (69.4) \\
\quad \stdtta & 80.3 & 48.6 & 42.1 & 16.3 & 29.0 & 69.4 & 64.5 & 57.7 \\
\quad Best baseline & 80.7 & 49.3 & 42.4 & 17.6 & 29.7 & \textbf{70.2} & 64.5 & \textbf{68.9} \\
\quad \safe, plain mean readout & 81.0 & 50.0 & 43.6 & 18.2 & 30.6 & 70.0 & 66.2 & 68.0 \\
\quad correction-only & 80.6 & -- & 43.4 & 18.2 & 30.5 & 70.1 & \textbf{67.8} & 60.4 \\
\quad per-view loss kept on wrong-object training views & 81.0 & -- & 43.6 & 18.1 & \textbf{31.2} & 70.0 & 67.7 & 67.5 \\
\quad \safe & \textbf{81.1}$^{*}$ & \textbf{50.3}$^{*}$ & \textbf{43.8}$^{*}$ & \textbf{18.7}$^{*}$ & 31.1$^{*}$ & 70.0$^{*}$ & 67.7$^{*}$ & 67.6$^{*}$ \\
\quad TENT & 79.3 & \underline{54.6} & \underline{44.6} & 12.2 & 28.8 & 67.9 & -- & -- \\
\midrule
\multicolumn{9}{@{}l}{\emph{ViT-B/16}} \\
\quad \notta & 84.9 & 69.5 & 59.5 & 50.7 & 46.5 & 75.4 & (75.4) & (75.4) \\
\quad \stdtta & 85.1 & 70.4 & 60.1 & 51.7 & 46.0 & 75.6 & 71.7 & 69.5 \\
\quad Best baseline & 85.2 & 70.7 & 60.4 & 52.7 & 46.6 & 75.8 & 73.1 & \textbf{75.4} \\
\quad \safe, plain mean readout & 85.5 & 71.7 & 61.0 & 54.5 & 47.6 & 76.3 & 73.5 & 69.6 \\
\quad correction-only & 85.4 & -- & \textbf{61.2} & 54.5 & \textbf{47.7} & 76.2 & 73.2 & 70.2 \\
\quad per-view loss kept on wrong-object training views & 85.4 & -- & 60.4 & 53.8 & 47.2 & \textbf{76.4} & 73.0 & 68.0 \\
\quad \safe & \textbf{85.5}$^{*}$ & \textbf{71.7}$^{*}$ & 61.1$^{*}$ & \textbf{55.0}$^{*}$ & 47.7$^{*}$ & 76.3$^{*}$ & \textbf{74.8}$^{*}$ & 71.7$^{*}$ \\
\quad TENT & 84.7 & 69.8 & \underline{61.2} & 51.7 & 46.8 & 75.4 & -- & -- \\
\bottomrule
\end{tabular}

%% file: tables/tab_vid.tex

\begin{tabular}{@{}lcccccccc@{}}
\toprule
Backbone & One frame & \stdtta & Best rule & Learned & Same data & \safe & $p$ & $p_{\mathrm{free}}$ \\
\midrule
ResNet-18 & 60.0 & 61.0 & 61.6 & 62.6 & -- & \textbf{63.3} & 0.21 & 0.003 \\
ResNet-50 & 63.1 & 64.1 & 66.6 & 68.6 & 68.5 & \textbf{71.0} & $<$.001 & $<$.001 \\
EfficientNet-B0 & 64.8 & 66.1 & 67.6 & 67.1 & -- & \textbf{68.3} & 0.24 & 0.24 \\
ConvNeXt-T & 68.8 & 69.7 & 71.8 & 73.5 & -- & \textbf{73.9} & 0.56 & $<$.001 \\
ConvNeXt-S & 72.4 & 73.4 & 74.5 & 75.8 & -- & \textbf{76.2} & 0.34 & $<$.001 \\
ViT-S/16 & 78.1 & 79.5 & 80.1 & 80.3 & -- & \textbf{81.7} & 0.003 & $<$.001 \\
ViT-B/16 & 77.6 & 78.5 & 79.5 & \textbf{81.7} & 80.4 & 81.0 & 0.26 & 0.002 \\
Swin-T & 67.4 & 68.6 & 69.9 & 72.6 & -- & \textbf{73.4} & 0.22 & $<$.001 \\
CLIP ViT-B/16 & 85.6 & 87.0 & 87.5 & 87.5 & 85.8 & \textbf{88.4} & 0.06 & 0.06 \\
\bottomrule
\end{tabular}

%% file: tables/tab_onft_main.tex

\begin{tabular}{@{}llcccccccc@{}}
\toprule
 & & Val & C$_{30}$ & R & A & Sk & V2 & 6/8 dam. & 3/8 wr. \\
\midrule
ResNet-50 & FT + \stdtta & 80.8 & 40.0 & 41.8 & 15.6 & 29.3 & 69.4 & 65.9 & 59.5 \\
 & \safe, frozen backbone & \textbf{81.1} & \textbf{40.3} & \textbf{43.8} & \textbf{18.7} & \textbf{31.1} & \textbf{70.0} & \textbf{67.7} & 67.6 \\
 & FT + \safe & \textbf{81.1} & 40.1 & 43.4 & 17.6 & 30.5 & 69.9 & 66.7 & \textbf{68.1} \\
\midrule
ViT-B/16 & FT + \stdtta & 85.5 & \textbf{67.4} & 60.6 & 51.9 & 47.2 & 75.5 & 72.2 & 70.2 \\
 & \safe, frozen backbone & 85.5 & 66.2 & \textbf{61.1} & \textbf{55.0} & \textbf{47.7} & \textbf{76.3} & \textbf{74.8} & \textbf{71.7} \\
 & FT + \safe & \textbf{85.7} & 67.1 & 61.0 & 53.5 & 47.6 & 75.5 & 73.4 & 70.8 \\
\bottomrule
\end{tabular}

%% file: sec/6_analysis.tex
\section{Analysis}
\label{sec:analysis}


\para{The readout finds the harmful views.}
Over whole test sets, the readout weights rank three wrong-object views below the others with an AUROC of \nDetRhoWrongThree, while a view's own confidence is at chance (\nDetConfWrongThree). For six damaged views the AUROC is \nDetRhoDmgSix{} (ResNet-50, Suppl.~\cref{tab:viewdet}).

\para{The gains need the other views.}
Run on a single view, the mixers fall below \notta on \nCtlRKoneBelowNotta{} of \nCtlRKoneCols{} test sets with ResNet-50 at 1000 classes (Suppl.~\cref{tab:controls}), so they are not a plain adapter.
Nor does a larger aggregator explain the gains: a feature-level Set Transformer after the backbone, with more parameters and the same data, views and curriculum, falls below \safe in \nCtlRSafeAboveSetTf{} of \nCtlRSetTfCols{} columns of that table on ResNet-50 and \nCtlVSafeAboveSetTf{} of \nCtlVSetTfCols{} on ViT-B/16.
SRT with its official alignment also falls below \safe on every natural test set (ViT-B/16).

\para{Fine-tuning the head on the same data.}
On the frozen backbone, \safe beats a classifier head fine-tuned on the same images, views and loss, used with \stdtta, in \nOnftFrozenWinsRV{} of \nOnftFrozenColsRV{} columns (\cref{tab:onft_main}). Trained on top of the fine-tuned head, \safe improves it in \nOnftWins{} of \nOnftCols{} columns over three backbones and both tracks (Suppl.~\cref{tab:onft}).

\para{Cost.}
On ResNet-50 the mixers add \nParamsRfifty{}M parameters (\nParamsRfiftyPct\%) and \nEffLatRfifty\% latency over eight-view \stdtta; on ViT-B/16 they add \nParamsVitb{}M (\nParamsVitbPct\%) and \nEffLatVitb\% (one A100, Suppl.~\cref{tab:efficiency}).
Our timings cover one GPU. Extending hardware-aware latency models developed for LLM inference~\cite{shokoufa2026multilevelmodelinglargelanguage} to multi-view vision models could help estimate this overhead on other devices.
Unlike MEMO, \safe needs no gradients (equal compute: Suppl.~\cref{tab:memo_budget}), and it treats each image on its own, which suits streaming use.

%% file: sec/7_conclusion.tex
\section{Conclusion}
\label{sec:conclusion}

Damage shows in the view itself, while a wrong-object view stands out only against the other views. \safe builds on this split. Its mixers sit after the stages of a frozen backbone and correct and compare the views around a robust consensus, and a learned readout weights them. They are trained once on labeled images and need no gradients at test time. An idealized analysis shows how the medoid weights keep a harmful minority out of the consensus and, through the log-prior, out of the message. \safe beats standard TTA with damaged views, with a minority of wrong-object views and on ImageNet-scale shifts, and it is most useful when no view is known to be clean, as in real video.

\safe needs the harmful views to be a minority: when half or more of the views show the same wrong object, no permutation-invariant rule that sees only the views can tell which object is the labeled one (\cref{rem:foreign}), and a known-clean whole image is the better choice. Suppl.~\ref{sec:discussion} discusses this and the other limitations.

\para{Code availability.} We will release the SAFE-TTA code upon publication.

%% file: sec/8_llm.tex
\section*{LLM Usage Statement}
We used Claude to assist with the code and with polishing the text. We used ChatGPT to prepare the arXiv version and edit its citations.
The authors designed the study and verified all experiments, numbers and claims.

%% file: sec/X_suppl.tex
\makeatletter
\newcommand{\supptoc}{\@ifstar{\supp@toc{\bfseries}}{\supp@toc{}}}
\newcommand{\supp@toc}[2]{{\leftskip=2.4em\rightskip=1.9em plus 1fil\parfillskip=-\rightskip\parindent=0pt
  \interlinepenalty=10000\hypersetup{linkcolor=black}%
  \noindent\hskip-2.4em\hyperref[#2]{\makebox[2.4em][l]{#1\ref*{#2}}{#1\def\hskip##1.~{}\nameref*{#2}}}\nobreak
  \leaders\hbox{$\m@th\mkern3mu\hbox{.}\mkern3mu$}\hfill\nobreak
  \hbox to 1.9em{\hfil\hypersetup{linkcolor=cvprblue}\hyperref[#2]{\pageref*{#2}}}\par}}
\makeatother
\clearpage
\newpage
\twocolumn[{%
  \centering
  {\Large\textbf{\thetitle}\\\vspace{0.5em}Supplementary Material\\}
  \vspace{1.1em}
  \scriptsize\raggedright
  {\small\textbf{Contents}}\par\vspace{2pt}
  \begin{minipage}[t]{0.315\textwidth}
    \supptoc*{sec:discussion}
    \supptoc*{sec:supp_results}
    \supptoc{sec:supp_paths}
    \supptoc{sec:supp_backbones}
    \supptoc{sec:supp_parts}
    \supptoc{sec:supp_readout}
    \supptoc{sec:supp_calib}
    \supptoc{sec:supp_ci}
    \supptoc{sec:supp_mixed}
    \supptoc{sec:supp_policy}
    \supptoc{sec:supp_K}
    \supptoc{sec:supp_box}
  \end{minipage}\hfill
  \begin{minipage}[t]{0.315\textwidth}
    \supptoc{sec:supp_memo}
    \supptoc{sec:supp_learned}
    \supptoc{sec:supp_cx}
    \supptoc{sec:supp_anchmain}
    \supptoc{sec:supp_controls}
    \supptoc{sec:supp_unseen}
    \supptoc{sec:supp_anchor}
    \supptoc{sec:supp_mask}
    \supptoc{sec:supp_prior}
    \supptoc{sec:supp_clip}
  \end{minipage}\hfill
  \begin{minipage}[t]{0.315\textwidth}
    \supptoc{sec:supp_onft}
    \supptoc{sec:supp_vid}
    \supptoc{sec:supp_reselect}
    \supptoc{sec:supp_weak}
    \supptoc{sec:supp_trainimgs}
    \supptoc*{sec:supp_insertion}
    \supptoc*{sec:supp_protocol}
    \supptoc*{sec:supp_baselines}
    \supptoc*{sec:supp_cost}
    \supptoc*{sec:proofs}
    \supptoc{sec:proof1}
    \supptoc{sec:proof2}
    \supptoc{sec:proof3}
  \end{minipage}
  \par\vspace{1.4em}
}]
\appendix
\renewcommand{\thetable}{S\arabic{table}}
\renewcommand{\thefigure}{S\arabic{figure}}
\renewcommand{\theHfigure}{supp.\arabic{figure}}
\renewcommand{\theHtable}{supp.\arabic{table}}
\setcounter{table}{0}
\setcounter{figure}{0}
\renewcommand{\topfraction}{0.95}\renewcommand{\bottomfraction}{0.9}\renewcommand{\textfraction}{0.05}
\renewcommand{\floatpagefraction}{0.5}\renewcommand{\dbltopfraction}{0.95}\renewcommand{\dblfloatpagefraction}{0.5}
\setcounter{topnumber}{4}\setcounter{bottomnumber}{2}\setcounter{totalnumber}{6}\setcounter{dbltopnumber}{3}

\renewcommand{\topfraction}{0.95}\renewcommand{\dbltopfraction}{0.95}\renewcommand{\bottomfraction}{0.9}\renewcommand{\textfraction}{0.05}\renewcommand{\floatpagefraction}{0.5}\renewcommand{\dblfloatpagefraction}{0.6}\setcounter{topnumber}{5}\setcounter{dbltopnumber}{5}\setcounter{bottomnumber}{3}\setcounter{totalnumber}{8}
\makeatletter\setlength{\@fptop}{0pt}\setlength{\@dblfptop}{0pt}
\setlength{\@fpsep}{8pt}\setlength{\@dblfpsep}{8pt}
\setlength{\@fpbot}{0pt plus 1fil}\setlength{\@dblfpbot}{0pt plus 1fil}\makeatother
\small
\section*{Overview}
This supplement gives the evidence behind the claims of the paper. Supplementary sections use letters, and supplementary tables and figures carry an S prefix. Equations, remarks and citations follow the numbering of the main paper.
Unless a section names other models, every result uses the final models of the paper. Within each comparison all methods see the same test images, and all methods that combine views see identical views.
The table on this page maps each part of the paper to its supporting results.

\para{Key questions.}
\begin{itemize}\setlength\itemsep{0pt}
\item \emph{Is the gain luck?} No. Each of three training seeds is above \stdtta with damaged views and with up to three wrong-object views (\cref{fig:supp_seeds}), and against \stdtta the paired 95\% intervals lie above zero in \nSuppCiRStdAbove{} of \nSuppCiCols{} columns on ResNet-50, none below (\cref{fig:supp_paths}a).
\item \emph{Does it depend on one backbone?} No. One recipe is above \stdtta in \nBbInPos{} of \nBbInCells{} cells on the ImageNet-100 track and in \nBbKPos{} of \nBbKCells{} at 1000 classes, on eight backbones (\cref{fig:supp_backbones}).
\item \emph{Do harmful views occur without synthetic changes?} Yes, and \safe handles them. With real crops that miss the object it is above \stdtta in \nSuppBoxAllCellsAbove{} of \nSuppBoxAllCells{} settings on nine backbones (\cref{fig:supp_boxall}). On real video with eight frames it is above \stdtta and every training-free rule on every backbone (mean of \nVidDraws{} frame draws, \cref{tab:vid}); on one draw with 4, 8 and 16 frames it is above \stdtta at all \nSuppVidAboveStd{} points and above every training-free rule at \nSuppVidWins{}, with one tie (\cref{fig:supp_vid}).
\item \emph{Is it just the extra labeled data?} No. Other uses of the same labeled images are below \safe in \nCtlFigPos{} of \nCtlFigCells{} comparisons (\cref{fig:supp_controls}), and \safe also improves a network fine-tuned on those images in \nOnftWins{} of \nOnftCols{} cells (\cref{fig:supp_onft}).
\item \emph{Do the gains with harmful views survive selection on validation images alone?} Yes. With the three early choices re-selected on the validation split, the ResNet-50 model keeps every gain with harmful views (Sec.~\ref{sec:supp_reselect}), and the 1000-class recipe was chosen on the validation split only (Sec.~\ref{sec:supp_trainimgs}).
\item \emph{Does it need a temperature to be calibrated?} No. Without one, its ECE is lower than that of \stdtta with a tuned temperature in \nCalFigWinsTs{} of \nCalFigCells{} settings (\cref{fig:supp_calib}).
\item \emph{Does it work for the stated reason?} Yes. The readout gives every kind of harmful view less weight than a uniform mean would, in all \nShareFigN{} settings (\cref{fig:supp_share}), and the trained mixers keep the medoid log-prior (\cref{fig:supp_beta}).
\end{itemize}

\begin{table}[t]
\centering\footnotesize
\setlength{\tabcolsep}{3pt}
\renewcommand{\arraystretch}{1.15}
\begin{tabular}{@{}>{\raggedright\arraybackslash}p{0.31\linewidth}>{\raggedright\arraybackslash}p{0.66\linewidth}@{}}
\toprule
In the paper & Supporting results in this supplement \\
\midrule
Medoid prior (\cref{sec:theory}) & trained mixers (\cref{fig:supp_beta}, \cref{tab:theory,tab:theory_beta0}), proofs (Sec.~\ref{sec:proofs}) \\
Protocol (\cref{sec:protocol}) & insertion points (\cref{tab:insertion}), training (\cref{tab:protocol}), baselines (Sec.~\ref{sec:supp_baselines}), re-selection on validation (Sec.~\ref{sec:supp_reselect}) \\
Two kinds of harmful views, one path for each (\cref{sec:regimes}) & intervals for each path (\cref{fig:supp_paths}b), ViT-B/16 (\cref{tab:regimes_vitb}), every part of the mixer (\cref{fig:supp_ablations}), both kinds in one bundle (\cref{tab:mixed}), learned aggregators (\cref{tab:learned}) \\
Main comparison (\cref{sec:main}) & intervals of \cref{tab:main} (\cref{fig:supp_paths}a), three seeds (\cref{fig:supp_seeds}), example bundles (\cref{fig:supp_bundles}), severity (\cref{fig:inc}), 4 and 16 views (\cref{fig:supp_K}), calibration (\cref{tab:calib_ts}, \cref{fig:supp_calib}), identity-anchored rules (\cref{tab:anchor_main}) \\
ImageNet scale (\cref{sec:in1k}) & eight backbones (\cref{fig:supp_backbones}), held-out corruptions (\cref{tab:cx}), controls (\cref{tab:controls,tab:paths1k}, \cref{fig:supp_controls}), which images train the mixers (\cref{fig:supp_trainimgs}), CLIP (Sec.~\ref{sec:supp_clip}) \\
Real crops that miss the object (\cref{sec:natural}) & multi-crop on every test set (\cref{tab:policies_full,tab:policies_in1k}), off-box crops on nine backbones (\cref{tab:box_k}, \cref{fig:supp_box,fig:supp_boxall}), examples (\cref{fig:supp_examples}) \\
Real video (\cref{sec:vid}) & 4, 8 and 16 frames on \nSuppVidN{} backbones (\cref{fig:supp_vid}) \\
Analysis (\cref{sec:analysis}) & readout (\cref{tab:viewdet}, \cref{fig:supp_share}), same-data controls (\cref{tab:controls}), fine-tuned head (\cref{tab:onft}, \cref{fig:supp_onft}), compute (\cref{tab:memo_budget,tab:efficiency}) \\
Scope (\cref{sec:conclusion}) & Sec.~\ref{sec:discussion} and Sec.~\ref{sec:supp_weak} \\
\bottomrule
\end{tabular}
\end{table}

\input{sec/6b_discussion}

\section{Additional results}
\label{sec:supp_results}

\begin{figure*}[tp]
\centering
\includegraphics{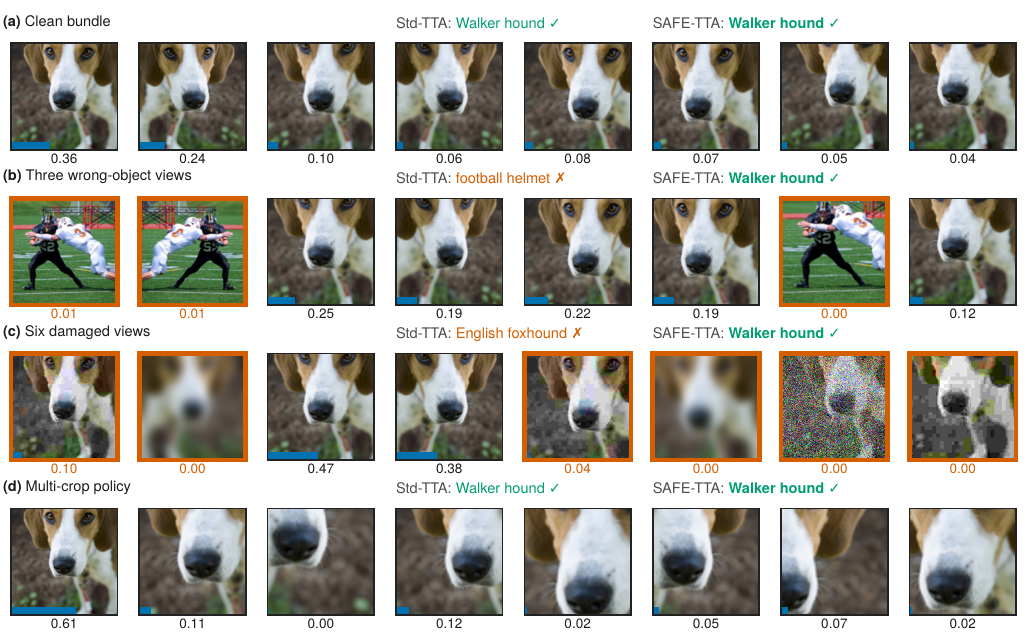}
\caption{\textbf{One test image in the test conditions of the paper} (IN-100 val, ResNet-50, final model; the views shown are the evaluated ones). The number under each view is its readout weight $\pi_k$ (\cref{eq:readout}; 0.00: below 0.005), also drawn as a blue bar (full width: 1); replaced views have an orange frame. (d) The multi-crop policy: the whole image and seven random crops. The image, chosen for a clearly visible object, is one of the \nBunRule{} of \nBunN{} test images in which \stdtta is right on the clean bundle and wrong with both kinds of harmful views while \safe is right in all three; the reverse happens for \nBunRev{} images.}
\label{fig:supp_bundles}
\end{figure*}

Each subsection answers one question raised by the paper. \cref{fig:supp_bundles} shows what the test bundles look like for one image. ImageNet-C cells use a fixed subset of the official files, the same for every method (\cref{tab:protocol}).
The complete tables, with every baseline setting and every test cell, will accompany the code release.

\subsection{What each path adds}\label{sec:supp_paths}
\begin{figure*}[tp]
\centering
\includegraphics{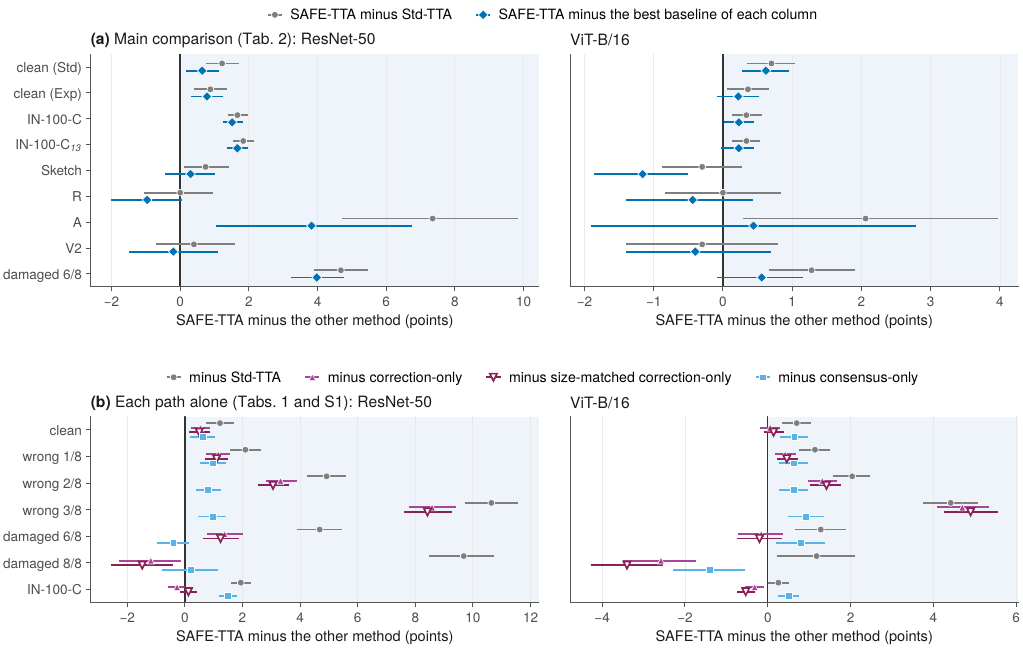}
\caption{\textbf{Paired differences with 95\% bootstrap intervals.} (a) The $\Delta$ rows of \cref{tab:main}: \safe minus \stdtta and minus the best baseline of each column (baselines: Sec.~\ref{sec:supp_baselines}; intervals: Sec.~\ref{sec:supp_ci}). (b) What each path adds: \safe minus \stdtta, the two correction-only models and the consensus-only model (IN-100, \nEvalImages{} images; \cref{tab:regimes,tab:regimes_vitb}). Every comparison uses the same images and identical views. Shaded side: \safe is higher. Against \stdtta, \nSuppCiRStdAbove{} of the \nSuppCiCols{} ResNet-50 intervals and \nSuppCiVStdAbove{} ViT-B/16 intervals lie above zero, and none below (Sec.~\ref{sec:supp_ci}). Four and five wrong-object views of eight, outside the scope of Sec.~\ref{sec:discussion}, are not drawn in (b); \cref{tab:regimes,tab:regimes_vitb} give their $\Delta$ and $p$, and \cref{fig:supp_seeds} shows them for three seeds.}
\label{fig:supp_paths}
\end{figure*}
\begin{table*}[tp]
\centering
\footnotesize
\setlength{\tabcolsep}{2.2pt}
\caption{\textbf{Two kinds of harmful views, ViT-B/16} (same layout as \cref{tab:regimes}).\noteViewsRegimesVitb}
\label{tab:regimes_vitb}
\fittab{\input{tables/tab_regimes_vitb}}
\end{table*}

\para{Each path has its own job.}
The cross-view path handles wrong-object views. With three of them, \safe is far above both correction-only models on both backbones and about one point above consensus-only.
The per-view correction carries much of the gain when many views are damaged.
Together, the two paths keep \safe above \stdtta in every condition with fewer than half wrong-object views (\cref{fig:supp_paths}b).
\cref{tab:regimes_vitb} lists the ViT-B/16 accuracies behind this panel.

\subsection{One recipe on eight backbones}\label{sec:supp_backbones}
\begin{figure*}[tp]
\centering
\includegraphics{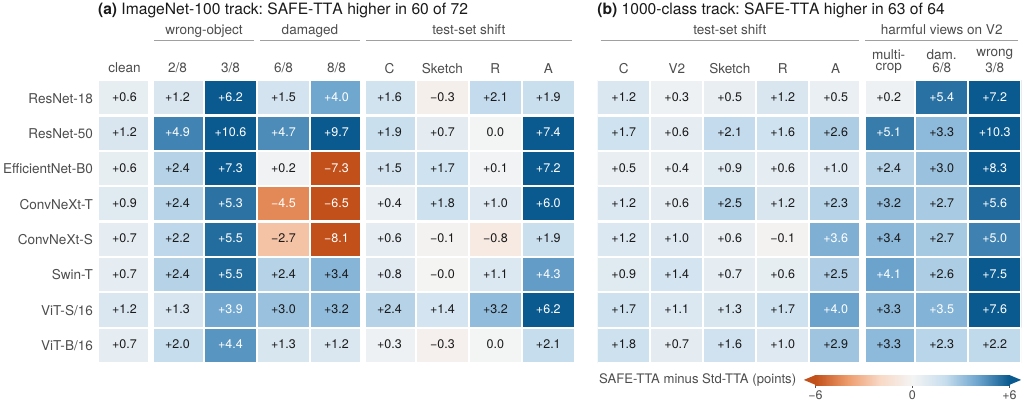}
\caption{\textbf{One recipe on eight backbones.} \safe minus \stdtta, in points. (a) ImageNet-100 track, mixers trained on IN-100. (b) 1000-class track, mixers trained on the fit half of ImageNet-1k val; ResNet-50 and ViT-B/16: mean over three seeds, so these rows can differ slightly from \cref{tab:in1k}, which shows the final model. C: IN-100-C in (a), ImageNet-C in (b), each the 30 cells at severities 3 and 5. In all difference maps the colors saturate at $\pm$6 points, and $\pm$0.0 marks a difference below 0.05 points.}
\label{fig:supp_backbones}
\end{figure*}

\para{The recipe transfers.}
The same recipe, without any change, improves standard TTA in \nBbInPos{} of the \nBbInCells{} cells of the ImageNet-100 track and in \nBbKPos{} of the \nBbKCells{} cells at 1000 classes (\cref{fig:supp_backbones}; ImageNet-C at severities 3 and 5). In every other cell \safe is at most one point below \stdtta, except with heavy damage.
The gains are largest with wrong-object views and on ImageNet-A in the ImageNet-100 track, and on ImageNet-C, ImageNet-A and multi-crop views at 1000 classes.

\para{Heavy damage.}
The exceptions come with heavy damage in the ImageNet-100 track, when damaged views are the majority of the bundle and so outside the scope of Sec.~\ref{sec:discussion} (\cref{fig:supp_backbones}a).

\para{Seeds.}
The results are stable across training seeds (\cref{fig:supp_seeds}). Over three seeds, the standard deviation of \safe is at most \nSuppSeedSdR{} points on ResNet-50 and \nSuppSeedSdV{} on ViT-B/16 in every ImageNet-100 column with at least one clean view.
Every seed is above \stdtta on clean images, with damaged views, with up to three wrong-object views, on IN-100-C and on ImageNet-A. On Sketch, ImageNet-R and V2 the two stay within one point of each other.

\subsection{What each part of the mixer adds}\label{sec:supp_parts}
\begin{figure*}[tp]
\centering
\includegraphics{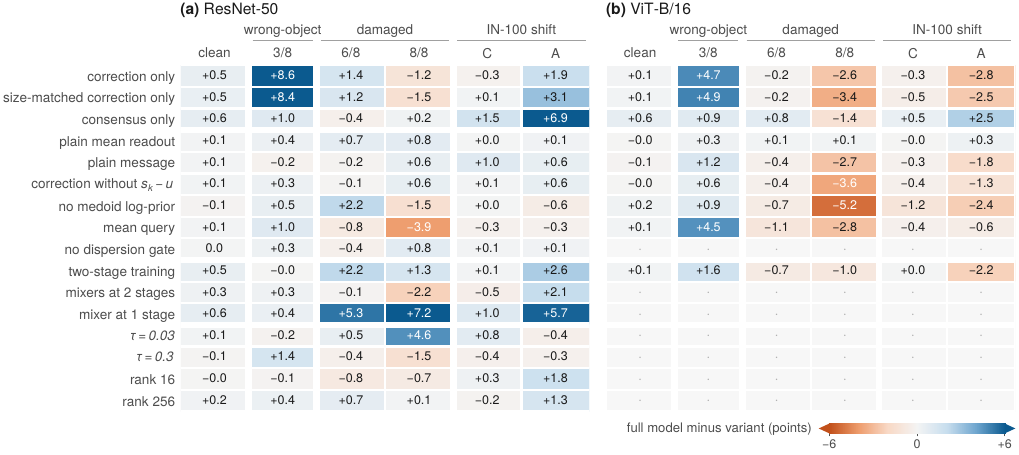}
\caption{\textbf{What each part adds.} The full model minus a model trained without one part or with another setting, in points, ImageNet-100 track (C: IN-100-C, A: IN-100-A). A dot marks a variant trained for ResNet-50 only.}
\label{fig:supp_ablations}
\end{figure*}

\para{Each part helps where it was designed to.}
Each part helps most in the condition it was designed for (\cref{fig:supp_ablations}).
Without the cross-view path the model loses the most with wrong-object views.
The medoid log-prior is built for a minority of views that disagree with the rest (\cref{sec:theory}). It helps with wrong-object views on both backbones (three wrong-object views: $+$\nSuppAblRWthree{} points on ResNet-50 and $+$\nSuppAblVWthree{} on ViT-B/16) and lowers their share of the message at every mixer (\cref{tab:theory_beta0}). With all eight views damaged there is no clean majority for it to protect: there the model without it is higher (by \nSuppAblRDeight{} and \nSuppAblVDeight{} points), as on IN-100-A, and the per-view correction does the work.
The other robust parts (medoid query, consensus minus self) have smaller effects, about one point in most columns.

\para{The variants.}
\begin{itemize}\setlength\itemsep{0pt}
\item \emph{correction only}, \emph{size-matched correction only}: the per-view correction alone, and a version with at least as many parameters as \safe (as in \cref{tab:regimes});
\item \emph{consensus only}: the message and the readout without the correction;
\item \emph{plain mean readout}: uniform weights instead of the learned readout;
\item \emph{plain message}: the consensus of all views instead of the consensus minus self;
\item \emph{correction without $s_k-u$}: the correction does not see how the view differs from the consensus;
\item \emph{no medoid log-prior}: $\beta=0$; \emph{mean query}: the plain mean of the views instead of the soft medoid;
\item \emph{no dispersion gate}: the message is not gated by $\delta$ of \cref{eq:disp};
\item \emph{two-stage training}: the correction first, then the message and the readout;
\item \emph{mixers at 2 stages}, \emph{mixer at 1 stage}: mixers only after the last two stages, or the last stage;
\item $\tau$: temperature of the soft medoid (default 0.1); \emph{rank}: rank of the consensus path (default 64).
\end{itemize}

\subsection{The learned readout finds harmful views}\label{sec:supp_readout}
\begin{table*}[tp]
\centering
\scriptsize
\setlength{\tabcolsep}{2pt}
\caption{\textbf{Separating the harmful views of a bundle} (AUROC, 0.5 is chance; IN-100, final models) and readout weight on them (uniform share in brackets). Scores of each view, a low score marking a harmful view: the readout weight $\pi_k$ of \safe, the view's own top softmax probability, and its agreement, the inner product of its softmax with the mean softmax of the bundle (the \stdtta prediction). AUROC over all views of all test images.}
\label{tab:viewdet}
\fittab{\input{tables/tab_viewdet_main}}
\end{table*}

\para{The readout sees what confidence cannot.}
A wrong-object view looks clean, so its own confidence carries no signal about it (AUROC 0.50).
The learned readout still ranks such views below the others, and on ResNet-50 it separates damaged views almost perfectly (\cref{tab:viewdet}).
It also gives every kind of harmful view less weight than a uniform mean would (\cref{fig:supp_share}).

\para{ViT-B/16.}
On ViT-B/16 the readout also ranks wrong-object views low (AUROC 0.93 with three) and gives damaged views less than their uniform share at every number of them. With six damaged views the confidence of each view separates them better (0.85 against 0.67), and the per-view correction does most of the work.

\subsection{Calibration}
\label{sec:supp_calib}
\begin{table*}[tp]
\centering
\scriptsize
\setlength{\tabcolsep}{3pt}
\caption{\textbf{Calibration against temperature-scaled standard TTA.} ECE (15 equal-width bins) and NLL of the final prediction for each image, on the same images and views. \stdtta{} + TS: one temperature $T$ per run, fit by NLL on the validation cells of that run (clean, two and three wrong-object views, six and eight damaged views, all on the validation split; no test image). \safe: as trained, no temperature. IN-100-C: severities 3 and 5. 1k: 1000-class track. Lowest value per row in bold.}
\label{tab:calib_ts}
\fittab{\input{tables/tab_calib_ts}}
\end{table*}
\begin{table*}[tp]
\centering
\scriptsize
\caption{\textbf{Damaged and wrong-object views in the same bundle.} $m$ of $K{=}8$ views are replaced, each at random by a damaged view (blur, noise or JPEG) or by the same view of an image of another class. Standard policy, same images and views in every row. \safe: final model, seed 0 (three seeds give a spread of at most 0.1 points on ImageNet-100). 1000 cl.: models of the 1000-class track on ImageNet-V2. Best per column in bold.}
\label{tab:mixed}
\fittab{\input{tables/tab_mixed}}
\end{table*}

\para{\safe is better calibrated than plain \stdtta in most settings.}
On ResNet-50, the expected calibration error (ECE) falls from \nCalEceStdClean\% to \nCalEceSafeClean\% on clean ImageNet-100 and from \nCalEceStdCk\% to \nCalEceSafeCk\% on 1000-class ImageNet-C.
Over the \nSuppCalCells{} settings of \cref{tab:calib_ts}, \safe has a lower NLL than \stdtta in \nSuppCalNllBetter{} and a lower ECE in \nSuppCalEceBetter.
The largest drops come where standard TTA is most miscalibrated: under multi-crop views and with harmful views.

\begin{figure*}[tp]
\centering
\includegraphics{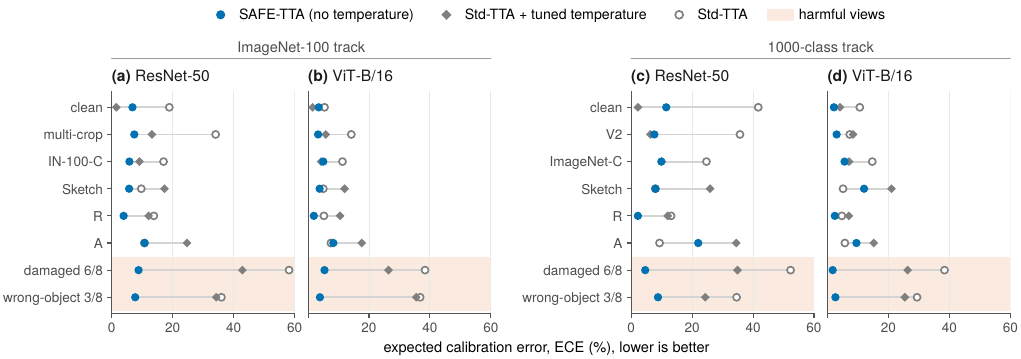}
\caption{\textbf{\safe needs no temperature to be well calibrated.} Expected calibration error (\%, lower is better) in the \nCalFigCells{} settings of \cref{tab:calib_ts} (\cref{sec:supp_calib}). A temperature fit on validation bundles repairs \stdtta on clean images, but not under harmful views (shaded) or multi-crop views. \safe has a lower ECE than \stdtta with a temperature in \nCalFigWinsTs{} of the \nCalFigCells{} settings.}
\label{fig:supp_calib}
\end{figure*}

\para{A tuned temperature does not close the gap.}
A single temperature is the standard fix, so we also fit one for \stdtta by NLL on the validation bundles of each run (clean, damaged and wrong-object).
It repairs \stdtta on clean images, where it is then better calibrated than \safe on three of the four tracks.
It cannot repair harmful views or multi-crop, since one temperature cannot tell which views to trust. There \safe, with no temperature, has the lower ECE in \nCalTsHarmWins{} of \nCalTsHarmCells{} settings (ResNet-50 with six damaged views: \nCalTsRDsixSafe\% against \nCalTsRDsixStdTs\%).
The temperature can also make shifted test sets worse (Sketch).
Over all \nCalTsCells{} settings, \safe has a lower ECE than \stdtta with the temperature in \nCalTsEceWins{} and a lower NLL in \nCalTsNllWins{} (\cref{fig:supp_calib}).

\subsection{Paired statistics of the main comparison}
\label{sec:supp_ci}
\cref{fig:supp_paths}a shows the paired 95\% bootstrap intervals behind the $\Delta$ rows of \cref{tab:main}.
For ResNet-50 the interval against \stdtta lies above zero in \nSuppCiRStdAbove{} of the \nSuppCiCols{} columns and the interval against the best baseline of each column in \nSuppCiRBestAbove, and none lies below zero.
For ViT-B/16 the interval against \stdtta lies above zero in \nSuppCiVStdAbove{} columns and none lies below zero. Against the best baseline of each column, it lies above zero on clean images under the standard policy and on IN-100-C.

\subsection{Both kinds of harmful views in one bundle}\label{sec:supp_mixed}
When a bundle holds damaged and wrong-object views at the same time, \safe is the best TTA method in every ImageNet-100 column for both backbones (\cref{tab:mixed}). At 1000 classes it is above \stdtta in every column and above the whole image with three replaced views.

\subsection{Harmful views from the test policy itself}\label{sec:supp_policy}
\begin{table}[!htbp]
\centering
\scriptsize
\setlength{\tabcolsep}{3.5pt}
\caption{\textbf{Harmful views from the test policy itself, on the clean and natural-shift test sets of the ImageNet-100 track} (the multi-crop result of \cref{sec:natural} in full). Top-1 \%, $K{=}8$, no synthetic change. Bold: the higher of \stdtta (Std) and \safe.}
\label{tab:policies_full}
\fittab{\input{tables/tab_policies_full}}
\end{table}
\begin{table}[!htbp]
\centering
\scriptsize
\setlength{\tabcolsep}{3.5pt}
\caption{\textbf{Harmful views from the test policy itself, 1000 classes} (layout of \cref{tab:policies_full}, 1000-way, R and A on their 200 classes).}
\label{tab:policies_in1k}
\fittab{\input{tables/tab_policies_in1k}}
\end{table}
Without any synthetic change, small crops of the multi-crop policy often miss the object, and under this policy \safe keeps more accuracy than \stdtta on every test set of the ImageNet-100 track (\cref{tab:policies_full,tab:policies_in1k}).

\subsection{Number of views and corruption severity}
\label{sec:supp_K}
\begin{figure*}[tp]
\centering
\includegraphics{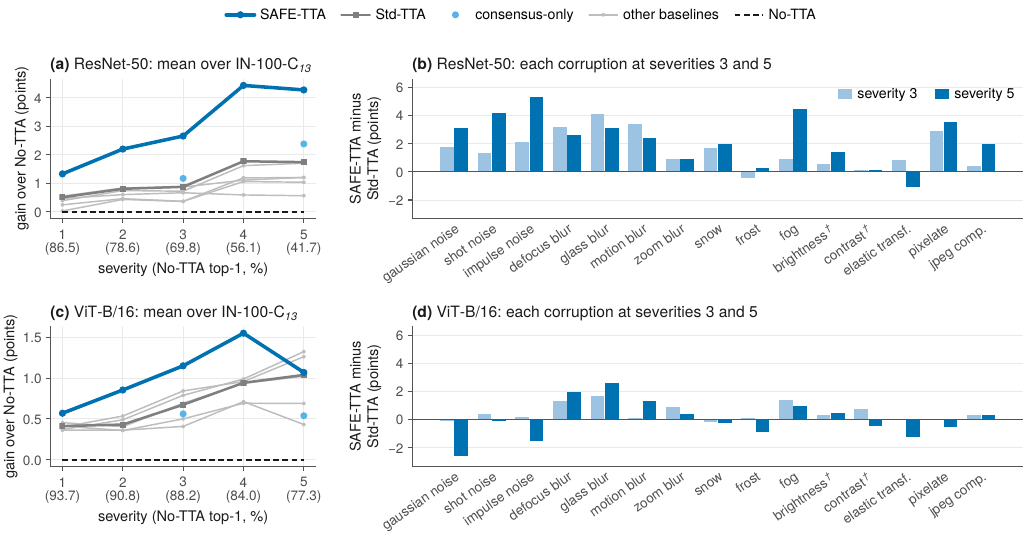}
\caption{\textbf{On ResNet-50, \safe is above \stdtta on IN-100-C at every severity, with the largest gains at severities 4 and 5.} (a, c) Gain over \notta at each severity, mean over the 13 types of IN-100-C$_{13}$ (\cref{tab:main}: without brightness and contrast, marked $^\dagger$); grey: AugTTA, GPS, SetAgg, SRT-style and MTA-style; consensus-only was run at severities 3 and 5. (b, d) \safe minus \stdtta for each corruption type. Over all 15 types, the mean gain of ResNet-50 over \stdtta is \nCGainSevThree{} points at severity 3 and \nCGainSevFive{} points at severity 5.}
\label{fig:inc}
\end{figure*}
\begin{figure*}[tp]
\centering
\includegraphics{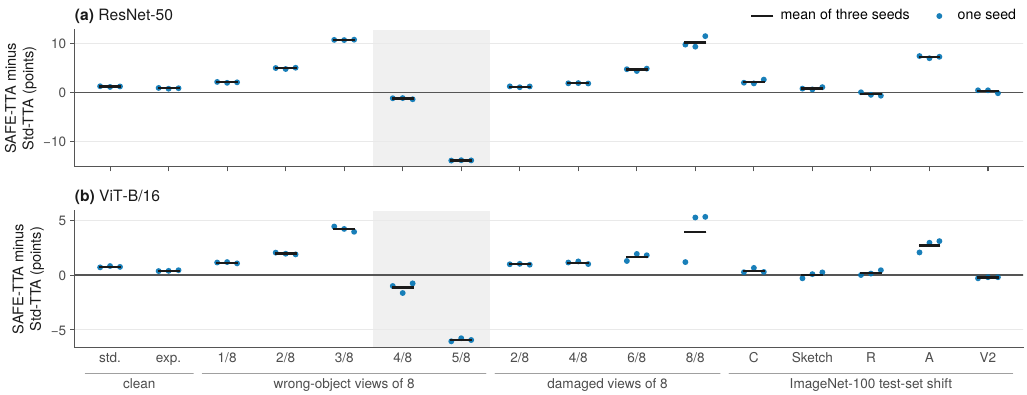}
\caption{\textbf{Three training seeds give the same picture.} \safe minus \stdtta in top-1 points on the ImageNet-100 track, one dot per training seed of the mixers. std., exp.: clean images under the standard and expanded policies. C: IN-100-C, 30 cells at severities 3 and 5. Shaded: four or five of eight views from another image, outside the scope of Sec.~\ref{sec:discussion}.}
\label{fig:supp_seeds}
\end{figure*}
\begin{table*}[tp]
\centering
\footnotesize
\setlength{\tabcolsep}{3pt}
\caption{\textbf{Real crops that miss the object, at ImageNet scale.} 1000-class mixers, test half of IN-1k val, 1000-way, \nBoxKRN{} images, identical views. $p$: exact McNemar test. Anchored weights: views weighted by their agreement with the whole image (Sec.~\ref{sec:supp_anchmain}).}
\label{tab:box_k}
\fittab{\input{tables/tab_box_k}}
\end{table*}
\begin{figure*}[tp]
\centering
\includegraphics{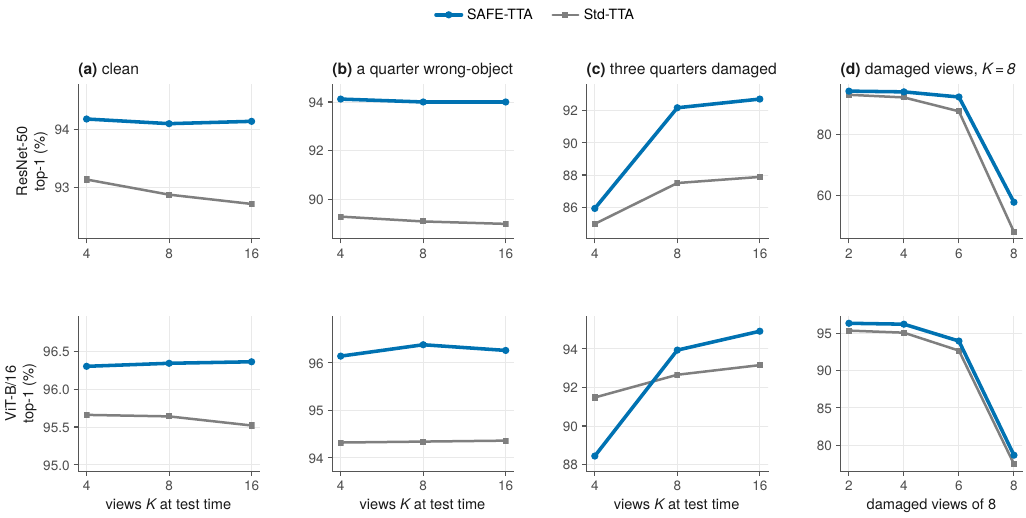}
\caption{\textbf{Trained with $K{=}8$ views, \safe stays above \stdtta with 4 and 16 views in all settings but one, and at every number of damaged views.} Top-1 \% on IN-100 (standard policy) with the final ImageNet-100 mixers. (a--c) At each $K$ the same fraction of the views is harmful: none, a quarter from another image, or three quarters damaged. \safe is higher in \nSuppKAbove{} of these \nSuppKCells{} points, and lower only for ViT-B/16 with three of four views damaged. (d) 2, 4, 6 or 8 of $K{=}8$ views damaged.}
\label{fig:supp_K}
\end{figure*}

\para{Severity.}
\cref{fig:inc} breaks IN-100-C down by severity and corruption type.

\para{Number of damaged views.}
\safe stays above \stdtta at every number of damaged views (2, 4, 6 and 8 of 8) on ResNet-50 and ViT-B/16 (\cref{fig:supp_K}d).

\para{Number of views.}
The mixers are trained with $K{=}8$ views. At test time, with the same fraction of harmful views, \safe stays above \stdtta with 4 and with 16 views in every setting but one (\cref{fig:supp_K}).
The exception is ViT-B/16 with three of four views damaged (\nSuppKVFourDsixSafe\% against \nSuppKVFourDsixStd\%), where damaged views are the majority of the bundle; with 12 of 16 damaged views \safe is higher again (\nSuppKVOneSixDsixSafe\% against \nSuppKVOneSixDsixStd\%). With 3 of 4 damaged views the bundle holds a single clean view, with 12 of 16 it holds four.
For example, on ResNet-50 with a quarter of the views from another image, \safe reaches \nSuppKFourWtwoSafe\% and \nSuppKOneSixWtwoSafe\% with 4 and 16 views, against \nSuppKFourWtwoStd\% and \nSuppKOneSixWtwoStd\% for \stdtta.

\subsection{Off-box crops of real images}
\label{sec:supp_box}
\begin{figure*}[tp]
\centering
\includegraphics{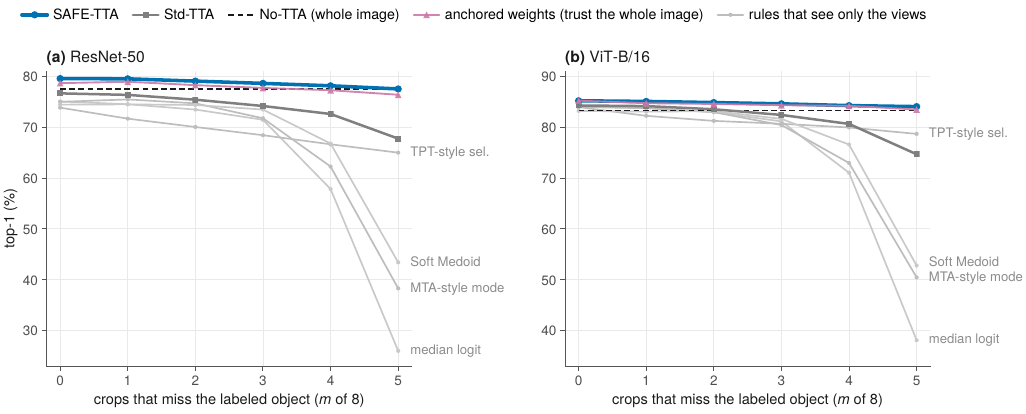}
\caption{\textbf{Real crops that miss the object: \safe stays nearly flat while robust rules that see only the views (grey) collapse.} Top-1 \% against the number of the $K{=}8$ multi-crop views that miss every box of the labeled object (values of \cref{tab:box_k}; 1000-class mixers, \nBoxKRN{} images of the test half of IN-1k val, 1000-way, identical views). Anchored weights need the whole image to be clean.}
\label{fig:supp_box}
\end{figure*}
\begin{figure*}[tp]
\centering
\includegraphics{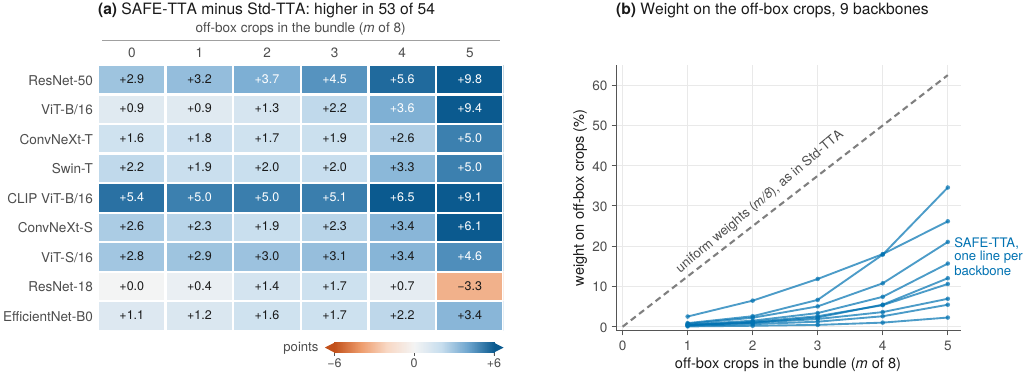}
\caption{\textbf{Off-box crops on all \nSuppBoxAllN{} 1000-class backbones.} (a) \safe minus \stdtta in top-1 points on the controlled test of \cref{tab:box_k} (test half of IN-1k val, 1000-way, the same images and identical views for every backbone). \safe is higher in \nSuppBoxAllCellsAbove{} of the \nSuppBoxAllCells{} cells. The one cell below is ResNet-18 with five off-box crops, the majority of the bundle. (b) Share of the readout weights on the off-box crops, one line per backbone.}
\label{fig:supp_boxall}
\end{figure*}
\begin{figure*}[tp]
\centering
\includegraphics{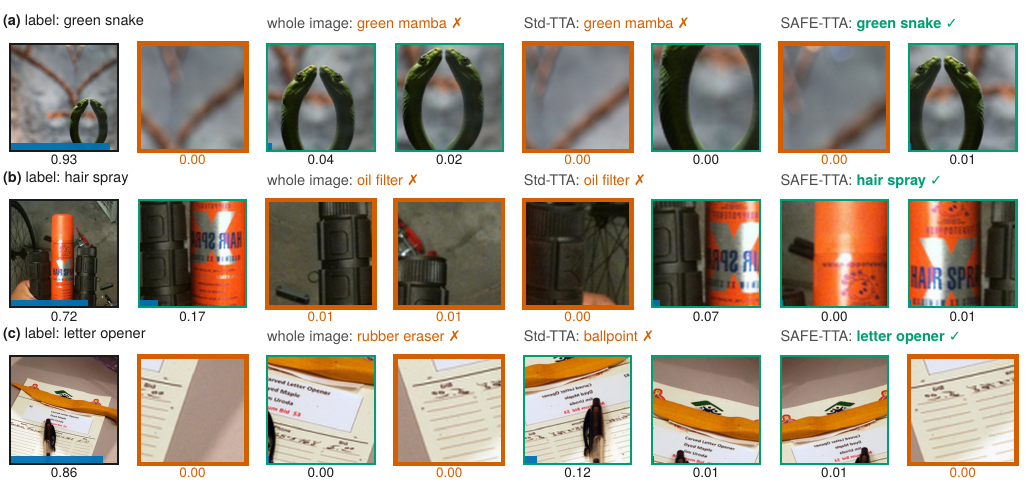}
\caption{\textbf{What the readout does with real off-box crops} (\nExRun, 1000-class mixers, \nExM{} off-box crops of eight). Each row is one test image: the whole image (black frame), on-box crops (green) and off-box crops (orange), each with its readout weight (number, and blue bar of full width 1; 0.00: below 0.005). The rows are the first test images, with distinct labels, where the whole image alone and \stdtta are both wrong and \safe is right, which happens in \nExSafeBoth{} of the \nExN{} bundles. Over all bundles, \safe is right where \stdtta is wrong in \nExSafeOnly, and the reverse holds in \nExStdOnly.}
\label{fig:supp_examples}
\end{figure*}
\begin{figure*}[tp]
\centering
\includegraphics{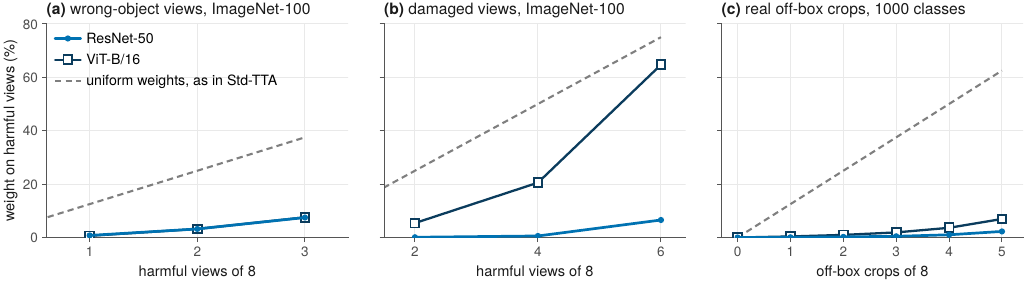}
\caption{\textbf{The learned readout gives harmful views less than their uniform share, in all \nShareFigN{} settings.} Share of the readout weights $\pi_k$ (\cref{eq:readout}) that falls on the harmful views. (a, b) Final ImageNet-100 models (values of \cref{tab:viewdet}). (c) Real off-box crops, 1000-class mixers (\cref{sec:supp_box}). On ViT-B/16 with six damaged views the per-view correction does most of the work (\cref{tab:viewdet}).}
\label{fig:supp_share}
\end{figure*}

\para{Setup.}
Off-box crops are defined by the human boxes of the ImageNet validation set~\cite{russakovsky2015imagenet}, in the copy distributed with the WSOL benchmark~\cite{choe2020evaluating}, mapped to our base image (shorter side 256, center crop 224).
For each image we draw 200 random crops of the multi-crop policy (8 to 40\% of the area, random position and flip).
A crop is off-box when it overlaps no box of the labeled class (it may still show context) and on-box when at least half of it lies inside the boxes. A bundle with $m$ off-box crops holds the whole image, $7-m$ on-box and $m$ off-box crops (\cref{tab:box_k}).
An image enters the controlled test when it has at least five off-box and seven on-box crops, so that every number of off-box crops from 0 to 5 is tested on the same images. This holds for images whose object fills a limited part of the frame, and leaves \nBoxKRN{} test images. Every method sees the same crops of them.
\cref{tab:box_k} runs this test with the 1000-class mixers, on the test half of the validation set and 1000-way. These mixers were trained on the other half, so no test image was seen in training.

\para{\safe barely moves.}
As more crops miss the object, the robust rules that see only the views (median logit, MTA-style mode, Soft Medoid) collapse, while \safe loses little (\cref{fig:supp_box}). From zero to \nSuppBoxTop{} such crops, \safe goes from \nSuppBoxRSafeZero\% to \nSuppBoxRSafeTop\% on ResNet-50 and from \nSuppBoxVSafeZero\% to \nSuppBoxVSafeTop\% on ViT-B/16, while \stdtta drops from \nSuppBoxRStdZero\% to \nSuppBoxRStdTop\% and from \nSuppBoxVStdZero\% to \nSuppBoxVStdTop\%.

\para{The readout ignores the off-box crops.}
We measure the share of the readout weights $\pi_k$ of \cref{eq:readout} that falls on the $m$ off-box crops,
\begin{equation*}
\text{share}=\sum_{k\ \text{off-box}}\pi_k ,\qquad \text{uniform mean: } m/K .
\end{equation*}
The learned readout gives these crops little weight. With three off-box crops of eight they receive \nSuppBoxShareRThree\% of the readout weight on ResNet-50 and \nSuppBoxShareVThree\% on ViT-B/16, where a uniform mean gives 37.5\% (\cref{fig:supp_share}c), and with five \nSuppBoxShareRFive\% and \nSuppBoxShareVFive\% (uniform: 62.5\%).

\para{Nine backbones.}
On all \nSuppBoxAllN{} 1000-class backbones, \safe is above \stdtta in \nSuppBoxAllCellsAbove{} of the \nSuppBoxAllCells{} combinations of backbone and number of off-box crops (\cref{fig:supp_boxall}a).
The one exception is ResNet-18 with five off-box crops, where they are the majority of the bundle.
On every backbone, whenever the bundle holds off-box crops, the readout gives them less weight than a uniform mean would (\cref{fig:supp_boxall}b).

\para{Examples.}
\cref{fig:supp_examples} shows three such bundles. The off-box crops get almost no weight, and the other views still help: even where the readout puts most of its weight on the whole image, \safe names the right class while the whole image alone does not.

\subsection{MEMO at equal compute}\label{sec:supp_memo}
\begin{table*}[tp]
\centering
\footnotesize
\setlength{\tabcolsep}{3pt}
\caption{\textbf{MEMO at equal compute.} Top-1 \% on the first 1,000 images of each test set, the images of the MEMO rows of \cref{tab:main}, IN-100 classes (Clean: IN-100 val. C: IN-100-C, 100 images per corruption and severity. Sk, R, A, V2: ImageNet-Sketch, -R, -A and -V2). GFLOPs per image and ms per image on one A40. With up to four augmentations one MEMO step on one image takes almost the same time: the augmentations pass through the network as one batch, and the fixed cost of the backward pass and the update dominates. $^\dagger$GFLOPs and time interpolated between the profiled runs with 16 and 64 augmentations; the accuracy is measured with 32.}
\label{tab:memo_budget}
\fittab{\input{tables/tab_memo_budget}}
\end{table*}
MEMO~\cite{zhang2022memo} takes one gradient step on each test image and then predicts with the adapted network. It runs one image at a time, because it resets the network after each image.
\cref{tab:memo_budget} runs MEMO with 1, 2 and 4 augmentations on the same 1,000-image subsets as the MEMO rows of \cref{tab:main}.

\para{Equal FLOPs.}
With 2 augmentations MEMO uses fewer FLOPs per image than \safe, though several times its time (below). \safe is then higher on all \nMemoCols{} test sets with ViT-B/16; with ResNet-50, MEMO is higher on four of them.

\para{Time.}
In time per image, every MEMO setting is several times slower than \safe, since it takes a gradient step for each image (ResNet-50: \nMemoRMemoBTwoMs{} ms with 2 augmentations against \nMemoRSafeMs{} ms; ViT-B/16: \nMemoVMemoBTwoMs{} ms against \nMemoVSafeMs{} ms).

\subsection{Learned aggregators on both kinds of harmful views}\label{sec:supp_learned}
\begin{table}[!htbp]
\centering
\footnotesize
\setlength{\tabcolsep}{3pt}
\caption{\textbf{Learned aggregators on harmful views.} ImageNet-100, standard policy, top-1 \%, 5,000 images, identical views. $m$ of 8 views are wrong-object (same donor image) or damaged (blur, noise or JPEG). \notta sees the clean image (in brackets for damaged views). The learned aggregators use their fit on clean bundles for 1/8 and their fit with half of the views replaced from 2/8 on (Sec.~\ref{sec:supp_baselines}); all rows use the same cached views. Bold: best TTA method of the column.}
\label{tab:learned}
\fittab{\input{tables/tab_learned}}
\end{table}
\cref{tab:learned} adds the learned output-level aggregators to the conditions of \cref{tab:regimes}. They are fit on the same training images and outliers as \safe, once on clean bundles and once with half of the views replaced, and each column uses the nearer of the two fits (Sec.~\ref{sec:supp_baselines}).
With damaged views, and with fewer than half wrong-object views, \safe is the best TTA method in every column on both backbones.

\para{Why AugTTA and GPS drop at one wrong-object view.}
This column uses the fit on clean bundles. There the identity view and its flip are the best views, so the fit relies on them.
On ResNet-50, AugTTA gives them weights \nAugWRZero{} and \nAugWROne{} and the other six views none, and GPS picks them in \nGpsPickR{} of its \nGpsStepsR{} steps.
A single replaced view is one of these two in a quarter of the bundles. From two wrong-object views on, the fit with replaced views spreads the weight over all views.

\subsection{The development corruptions of ImageNet-C}
\label{sec:supp_cx}
\begin{table*}[tp]
\centering
\footnotesize
\setlength{\tabcolsep}{3pt}
\caption{\textbf{The development corruptions of ImageNet-C}, the four extra ImageNet-C corruptions of the paper. Spatter was never used by any design choice. Close versions of the other three were validation shifts on the ImageNet-100 track. Top-1 \%, 1000-way, mean of severities 3 and 5, 3,000 images of the test half of ImageNet-1k val per cell. Same data: as in \cref{tab:controls}.}
\label{tab:cx}
\fittab{\input{tables/tab_cx}}
\end{table*}
Besides its 15 test corruptions, ImageNet-C~\cite{hendrycks2019benchmarking} releases four extra corruptions meant for validation: speckle noise, Gaussian blur, spatter and saturate.
Close versions of speckle noise, Gaussian blur and saturate were the validation shifts of the ImageNet-100 design search (Sec.~\ref{sec:supp_protocol}), so only spatter was never used by any design choice. None of the four was used for training or on the 1000-class track.
We generate them with the reference recipe on 3,000 test-half images at severities 3 and 5.

\para{Result.}
\safe is above \stdtta on three of the four corruptions with each backbone and in the mean over all four (\cref{tab:cx}). Per severity, it is above \stdtta in \nCxRUp{} of the \nCxCells{} cells with ResNet-50 and \nCxVUp{} with ViT-B/16. Fine-tuning on the same data gives a similar mean gain on these image-level shifts, and TENT is higher on ResNet-50, as on ImageNet-C.

\subsection{Identity-anchored rules on the main comparison}
\label{sec:supp_anchmain}
\begin{table*}[tp]
\centering
\footnotesize
\setlength{\tabcolsep}{3pt}
\caption{\textbf{Identity-anchored rules on the main comparison.} Top-1 \%, same images and views as \cref{tab:main} (ImageNet-100 track) and \cref{tab:in1k} (1000 classes). MC: multi-crop policy (clean IN-100, and ImageNet-V2 at 1000 classes). Bold: best TTA method of the column.}
\label{tab:anchor_main}
\fittab{\input{tables/tab_anchor_main}}
\end{table*}
\cref{tab:anchor_main} adds two training-free rules that trust the identity view to the real-data columns of \cref{tab:main,tab:in1k}. With $p_0$ the softmax of the identity view and $p_k$ that of view $k$, they are
\begin{align*}
\text{anchored vote:}\quad & \hat p=\tfrac{1}{|A|}\textstyle\sum_{k\in A}p_k,\\
& A=\{k:\arg\max p_k=\arg\max p_0\},\\
\text{anchored weights:}\quad & \hat p\ \propto\ \textstyle\sum_{k}e^{-\mathrm{KL}(p_0\,\|\,p_k)}\,p_k .
\end{align*}
We also apply the Soft Medoid of \cref{eq:medoid} to the view logits, alone and multiplied with the anchored weights.

\para{Result.}
\safe is above the best of these four training-free rules in \nAncMainWins{} of \nAncMainCols{} columns (the expanded policy is not counted: it uses the same clean images as the standard policy, only with other views).
On the conditions of \cref{tab:regimes} with ResNet-50, the Soft Medoid of the logits reaches \nSmTWThree\% with three wrong-object views and \nSmTDSix\% with six damaged views (\safe: \nWthreeSafe\% and \nDsixSafe\%). Under the multi-crop policy, where the whole image is clean, the anchored vote, which is close to \notta, is the best rule at 1000 classes with ResNet-50 and on the ImageNet-100 track.

\subsection{Controls at 1000 classes}
\label{sec:supp_controls}
\begin{table}[!htbp]
\centering
\scriptsize
\setlength{\tabcolsep}{3pt}
\caption{\textbf{Each path alone and both together, 1000 classes.} Top-1 \%, test cells of \cref{tab:in1k}; Video: ImageNet-Vid-Robust bundles of \cref{tab:vid}, mean of ten frame draws. Correction only: mixers that see one view at a time. Consensus only: the message and the readout without the per-view correction.}
\label{tab:paths1k}
\fittab{\input{tables/tab_paths1k}}
\end{table}
\begin{table*}[tp]
\centering
\scriptsize
\setlength{\tabcolsep}{3pt}
\caption{\textbf{Controls at 1000 classes.} Top-1 \%, same test images as \cref{tab:in1k}, 1000-way (R, A: 200 classes). C$_{30}$: ImageNet-C at severities 3 and 5. Same data: fine-tuned on the fit half of IN-1k val with the views, curriculum and loss of \safe. BN adaptation, LAME, T3A, TENT: batches of 64 test images. Learned aggregator: best of AugTTA, ClassTTA, GPS and SetAgg per column, fit on the fine-tuned head's views of the same fit images. Set Transformer: two self-attention blocks over the penultimate features of the views and attention pooling, then the frozen classifier, trained with the data, views, curriculum and readout loss of \safe. $^{\S}$SRT~\cite{lao2024subtoken}: the official sub-token alignment over ten shifted copies, defined for ViTs. --: not run. Set Transformer: the better of two settings ($10^{-3}$ with KL weight 1, $3{\cdot}10^{-4}$ with KL weight 2), which favors the control; the second was added so that it reaches \notta on clean images.}
\label{tab:controls}
\fittab{\input{tables/tab_controls}}
\end{table*}
\begin{figure*}[tp]
\centering
\includegraphics{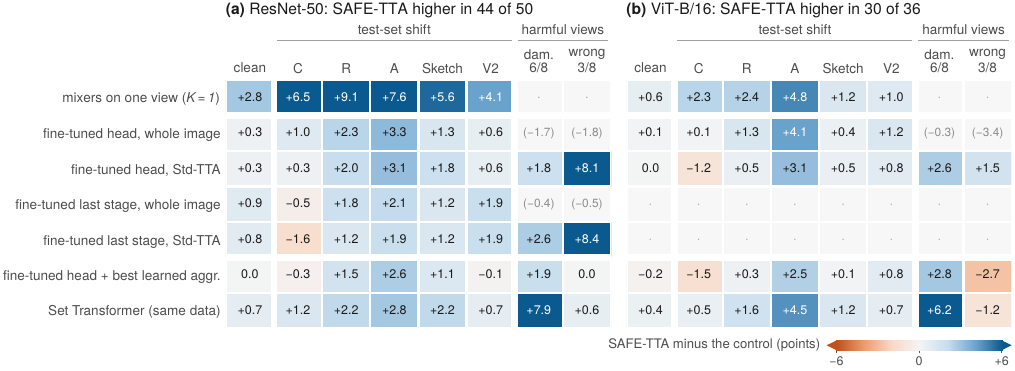}
\caption{\textbf{Other uses of the same labeled images fall short of \safe in most settings.} \safe minus each control of \cref{tab:controls} that uses the same labeled images, in points (C: ImageNet-C at severities 3 and 5). \safe is higher in \nCtlFigPos{} of the \nCtlFigCells{} comparisons and lower in \nCtlFigNeg, \nCtlFigNegC{} of them on ImageNet-C. Grey, in brackets: the whole image is the clean original in the harmful-view columns, so these cells do not compare two TTA methods. ``$\cdot$'': not run (one view has no harmful views; the last stage is fine-tuned only for ResNet-50).}
\label{fig:supp_controls}
\end{figure*}
\cref{tab:controls} asks where the gains of \safe come from, on the test cells of \cref{tab:in1k} (ImageNet-C: the 30 cells at severities 3 and 5).
\cref{fig:supp_controls} summarizes it: \safe is higher than the controls that use the same labeled images in \nCtlFigPos{} of \nCtlFigCells{} comparisons.

\para{One view.}
The trained mixers applied to a single view ($K{=}1$) have no other views to compare with. They are below \notta on \nCtlRKoneBelowNotta{} of \nCtlRKoneCols{} test sets with ResNet-50 and \nCtlVKoneBelowNotta{} of \nCtlVKoneCols{} with ViT-B/16.
So the gain of \safe needs the other views; it is not the gain of a plain adapter.

\para{Same data, no mixers.}
We fine-tune the classifier head on the same images, views, curriculum and loss as the mixers, and for ResNet-50 also the last stage (learning rate $10^{-4}$, chosen on the validation split). The fine-tuned network is then used with \notta and with \stdtta.
\safe stays higher on ImageNet-R, -A, -Sketch and V2 on both backbones, and with harmful views it beats every fine-tuned model used with \stdtta.
The fine-tuned last stage of ResNet-50 and head of ViT-B/16 are stronger on ImageNet-C.
On ImageNet-100, the head fine-tuned with \stdtta is below \safe in most columns with ResNet-50, and above it on IN-100-C, -R and -Sketch with ViT-B/16.

\para{Larger and later aggregators.}
A feature-level Set Transformer~\cite{lee2019set} sits after the frozen backbone. It has more parameters than the mixers (7.4M for ResNet-50) and uses the same data, views, curriculum and readout loss.
It is below \safe in \nCtlRSafeAboveSetTf{} of \nCtlRSetTfCols{} columns on ResNet-50 and \nCtlVSafeAboveSetTf{} of \nCtlVSetTfCols{} on ViT-B/16, where the one exception is three wrong-object views.
The best of four learned aggregators fit on the fine-tuned head is below \safe on ImageNet-R, -A and with six damaged views, and higher on ImageNet-C and, on ViT-B/16, with three wrong-object views.
SRT with its official alignment is below \safe on every test set of ViT-B/16.

\para{Both paths at 1000 classes and on video.}
\cref{tab:paths1k} trains correction-only and consensus-only mixers with the 1000-class recipe. Neither path alone matches \safe. \safe is above consensus-only in \nPathRFiveZeroSafeAboveCons{} of \nPathRFiveZeroConsCols{} columns on ResNet-50 and \nPathVitbSafeAboveCons{} of \nPathVitbConsCols{} on ViT-B/16, and above correction-only in \nPathRFiveZeroSafeAboveCorr{} of \nPathRFiveZeroCorrCols{} and \nPathVitbSafeAboveCorr{} of \nPathVitbCorrCols{}.
The correction alone carries most of the gain on clean and shifted images; the comparison across views adds the rest with wrong-object views and on real video frames.

\para{Correction-only mixer plus a robust output rule.}
A simpler combination applies a training-free rule to the per-view outputs of the correction-only mixer of \cref{tab:regimes}. We compare on \nCprCols{} columns: both tracks, both backbones, and clean, C$_{30}$, Sk, R, A, V2 and the harmful-view cells. For each of the \nCprRules{} rules, \safe is above this combination in at least \nCprMinWins{} of them, and in \nCprSmWins{} with the Soft Medoid of the logits.

\para{Test-time adaptation without gradients.}
BN adaptation~\cite{10.5555/3495724.3496692} uses the statistics of each test batch (64 images, with all their views for \stdtta and \safe). Single-image BN calibration (as in SITA~\cite{khurana2021sita} and $\alpha$-BN~\cite{you2021test}, $\alpha{=}0.1$) mixes the source statistics with those of the views of one image. LAME~\cite{boudiaf2022parameter} and T3A~\cite{iwasawa2021test} adapt the output of one view per image, on the same shuffled stream as TENT.
Like TENT, BN adaptation is much higher than every TTA method on ImageNet-C, because it adapts the backbone to the corruption of the whole batch.
Added to BN adaptation, \safe raises clean, R, A and Sketch accuracy but not ImageNet-C, since its mixers were trained on features with fixed statistics.
Single-image BN calibration lowers clean accuracy; \safe on top of it adds a little on R, A and Sketch. LAME and T3A stay close to \notta.

\subsection{Classes never seen in training}
\label{sec:supp_unseen}
\begin{figure*}[tp]
\centering
\includegraphics{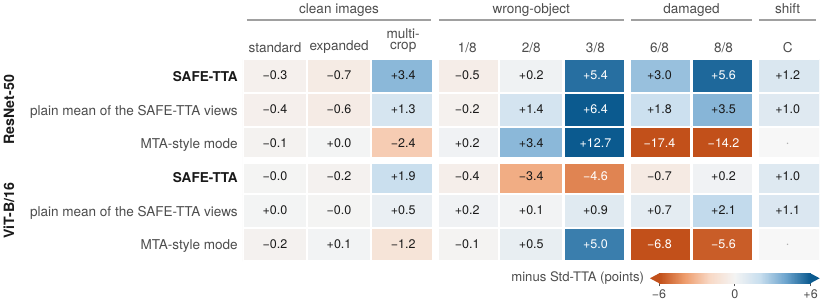}
\caption{\textbf{The frozen ImageNet-100 mixers on the 900 classes they never saw.} Top-1 points above \stdtta (differences of unrounded accuracies), 900-way, standard policy unless named (C: ImageNet-C, mean of the 30 cells at severities 3 and 5). Plain mean: the same \safe views averaged with uniform weights instead of the learned readout. ``$\cdot$'': not run.}
\label{fig:supp_unseen}
\end{figure*}
This is a stress test beyond the setting of the paper: the ImageNet-100 mixers, frozen, are evaluated on the 900 ImageNet classes outside ImageNet-100, with 900-way logits (\cref{fig:supp_unseen}).

\para{Gains carry over.}
\safe keeps its gains under multi-crop views (\nTrRMCSafe\% against \nTrRMCStd\% for \stdtta on ResNet-50, \nTrVMCSafe\% against \nTrVMCStd\% on ViT-B/16), and with damaged views on ResNet-50 (six damaged views: \nTrRSixEightdamSafe\% against \nTrRSixEightdamStd\%).

\para{ViT-B/16.}
The corrected views still help: with three donor views their plain mean is above \stdtta (\nTrVThreeEightwrSafeMean\% against \nTrVThreeEightwrStd\%), while the learned readout, trained on ImageNet-100 classes, transfers less well and gives donor views of unseen classes too much weight. With damaged views \safe stays close to \stdtta (six damaged views: \nTrVSixEightdamSafe\% against \nTrVSixEightdamStd\%).

\subsection{An identity anchor}\label{sec:supp_anchor}
\begin{table*}[tp]
\centering
\footnotesize
\setlength{\tabcolsep}{3pt}
\caption{\textbf{Identity-anchored rules.} ImageNet-100, standard policy, top-1 \%. Anchored vote: softmax mean over the views whose top-1 equals that of the identity view. Anchored weights: softmax mean with weights $\exp(-\mathrm{KL}(p_0\,\|\,p_k))$. wr.: wrong-object views from one donor. dam.: damaged views. Identity view alone: the prediction of the identity view, which may itself be replaced (unlike \notta in the other tables, which always sees the clean image). Identity view clean: the images of that bundle type whose identity view was not replaced, a random subset, so the identity view alone changes slightly from row to row. Any view harmed: all images.}
\label{tab:anchor}
\fittab{\input{tables/tab_anchor}}
\end{table*}
Standard TTA knows which view is the identity view. If that view is known to be clean, an anchored rule can tell the labeled object from a donor at any number of donor views.
In every harmful-view condition of the paper the $m$ replaced views are drawn at random among all $K$ views, so the identity view can be replaced too, while \notta always sees the clean image.
We test two anchored rules on the images whose identity view was not replaced (a random subset) and on all images (\cref{tab:anchor}).

\para{The anchor helps only when the identity view is clean.}
The anchor keeps the accuracy of the identity view, so it passes the limit of \cref{rem:foreign}. It fails as soon as the identity view itself can be harmed.
\safe uses no anchor and is the better rule whenever harmful views are a minority.

\subsection{Masking the per-view loss on wrong-object training views}\label{sec:supp_mask}
\begin{table*}[tp]
\centering
\footnotesize
\setlength{\tabcolsep}{3pt}
\caption{\textbf{The same choice on the 1000-class track}, validation split (10,683 ImageNet-V2 images outside its matched-frequency set), top-1 \%. With the per-view loss kept, ViT-B/16 loses accuracy with wrong-object views. Masked is the 1000-class recipe.}
\label{tab:donormask_k}
\fittab{\input{tables/tab_donormask_k}}
\end{table*}
In \cref{eq:loss} a training view that shows another image is asked to predict the label of the original image.
Masking the two per-view terms on these views, and keeping the readout loss, gives the same accuracy on wrong-object views and slightly higher accuracy with many damaged views.
The per-view target on donor views is therefore not what drives the gains on ImageNet-100.
On the 1000-class track the mask matters for ViT-B/16 on the validation split (\cref{tab:donormask_k}), so the 1000-class recipe uses it for every backbone.

\subsection{The learned log-prior and the bounds on trained mixers}\label{sec:supp_prior}
\begin{figure*}[tp]
\centering
\includegraphics{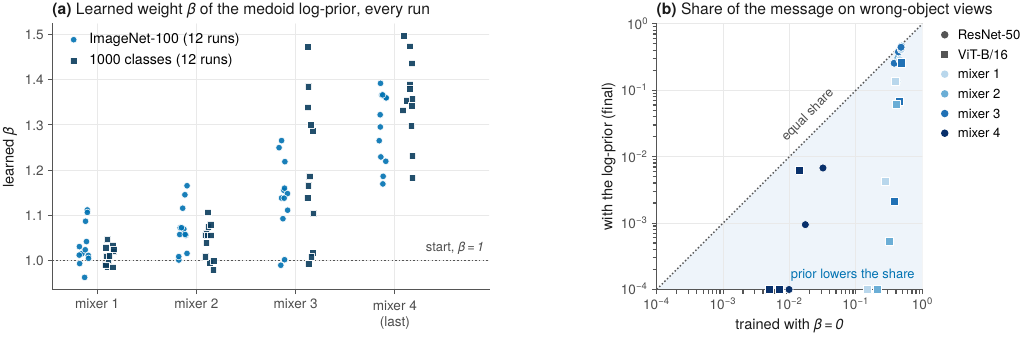}
\caption{\textbf{The trained mixers keep the medoid log-prior.} (a) Learned weight $\beta$ of the log-prior in each of the four mixers of all \nSuppBetaRuns{} final runs (eight backbones, both tracks, three seeds for ResNet-50 and ViT-B/16); $\beta$ starts at 1. (b) Mean share of the message taken by wrong-object views, $\sum_o\alpha_o$, in the final model against a model trained with $\beta{=}0$ (1,000 IN-100 images per bundle with 1, 2 or 3 wrong-object views, every mixer, ResNet-50 and ViT-B/16; values of \cref{tab:theory_beta0}). Shaded, below the diagonal: the prior lowers the share. Shares below $10^{-4}$ are drawn at $10^{-4}$.}
\label{fig:supp_beta}
\end{figure*}
\begin{table*}[tp]
\centering
\scriptsize
\setlength{\tabcolsep}{3pt}
\caption{\textbf{Mean outlier share of the message, $\sum_o\alpha_o$, with the medoid log-prior (final model) and in a model trained with $\beta{=}0$}, at each of the four mixers, 1,000 IN-100 images per bundle type. The share is that of the message attention $\alpha$, not of the readout weights $\pi$, which stay low on damaged views (\cref{fig:supp_share}). Means over bundles; \cref{tab:theory} and \cref{sec:theory} give medians at the last mixer, and a few bundles with a large share raise the mean far above the median. In damaged bundles the outliers are the damaged views, which the per-view correction handles (see text).}
\label{tab:theory_beta0}
\fittab{\input{tables/tab_theory_beta0}}
\end{table*}
\begin{table*}[tp]
\centering
\scriptsize
\setlength{\tabcolsep}{3pt}
\caption{\textbf{Quantities of \cref{sec:theory} on the trained last mixer}, medians over bundles. $A$: largest attention score. $w_o/w_i$, $\alpha_o/\alpha_i$: largest ratio of an outlier's to a clean view's medoid and attention weight. Bound: right-hand side of \cref{eq:prop2} with the measured $A$, $w$ and $\beta$, capped at 1. The measured share lies far below this worst-case bound in every row.}
\label{tab:theory}
\fittab{\input{tables/tab_theory}}
\end{table*}

\para{Every trained mixer keeps the prior.}
In all \nSuppBetaRuns{} final runs, the learned $\beta$ of every mixer lies between \nSuppBetaMin{} and \nSuppBetaMax, and between \nSuppBetaLastMin{} and \nSuppBetaLastMax{} at the last mixer (\cref{fig:supp_beta}a). So every trained model keeps the log-prior, and on average the deeper mixers weight it more. With the prior, wrong-object views take a smaller share of the message than in a model trained with $\beta{=}0$ in all \nSuppShareN{} cases (\cref{fig:supp_beta}b).
\cref{tab:theory} gives the quantities of \cref{prop:medoid,prop:message} at the last mixer, measured on 1,000 IN-100 images with harmful views. The bundles have one to three wrong-object views or two and three damaged views, so that the outliers are a minority, as \cref{sec:theory} assumes.

\para{The bounds.}
The bounds are worst-case statements, and the trained mixers do much better: the measured outlier share is far below the bound.
The medoid weights of outliers stay small even though real clean views are less tight than \cref{prop:medoid} asks. The comparison with $\beta{=}0$ above measures the effect of the prior directly.

\para{Every mixer.}
\cref{tab:theory_beta0} compares the mean outlier share at every mixer with a model trained with $\beta{=}0$. With the prior, wrong-object views take a smaller share in all \nThBzWAll{} cases (four mixers, two backbones, one to three wrong-object views).
Damaged views are handled by the per-view correction, not by the message. In the first two ResNet-50 mixers they can draw much of the message attention, which \cref{eq:prop2} allows when the scores $A$ are large, while the readout still gives them less weight than a uniform mean would (\cref{fig:supp_share}).

\subsection{CLIP ViT-B/16}
\label{sec:supp_clip}
\begin{table*}[tp]
\centering
\footnotesize
\setlength{\tabcolsep}{3pt}
\caption{\textbf{\safe on CLIP ViT-B/16}, zero-shot head, 8 views, test cells of \cref{tab:in1k}, top-1 \%. Best training-free rule: best of the rules of \cref{tab:main} per column. Same data: the projection head fine-tuned on the 25 labeled images per class that train the mixers. $p$: exact McNemar test of the difference between \safe and the best other row of the column (two-sided; the table gives the sign).}
\label{tab:clip}
\fittab{\input{tables/tab_clip8}}
\end{table*}
\begin{table*}[tp]
\centering
\footnotesize
\setlength{\tabcolsep}{3pt}
\caption{\textbf{CLIP ViT-B/16 with the 64 views of TPT} (whole image and 63 random resized crops), top-1 \%, \nClipN{} images per set, identical crops for all methods. Same data: the projection head fine-tuned on the images that train the mixers. OOD mean: A, V2, R, Sketch. $\Delta$, $p$: \safe minus the best other row, exact McNemar test.}
\label{tab:clip64}
\fittab{\input{tables/tab_clip}}
\end{table*}

\para{Setup.}
The image encoder is the OpenAI CLIP ViT-B/16 (timm, QuickGELU, equal to the OpenAI encoder to $10^{-7}$) with the zero-shot head of the TPT code (``a photo of a [class].'' with its class names, logit scale 100), and the mixers use the 1000-class recipe unchanged. The 64-view comparison uses the whole image and 63 random resized crops (8 to 100\% of the area) shared by all methods. TPT~\cite{shu2022test}, ZERO~\cite{farina2024frustratingly}, MTA~\cite{zanella2024testtime} and TDA~\cite{karmanov2024efficient} run their official code and settings.

\para{Eight views.}
With the standard 8 views (\cref{tab:clip}), \safe raises \stdtta on every test set, for example ImageNet-R from \nClipKRStd\% to \nClipKRSafe\% and six damaged views from \nClipKDSixStd\% to \nClipKDSixSafe\%. Against a projection head fine-tuned on the same labeled images, \safe stays higher on ImageNet-R, -A and -Sketch and with three wrong-object views (\nClipKWThreeSafe\% against \nClipKWThreeFtStd\%), where the comparison across views matters; on clean ImageNet, ImageNet-C, V2 and with damaged views the fine-tuned head gains as much, so there the gain comes from the data.

\para{The 64 views of TPT.}
The whole image and 63 crops are the protocol of the CLIP test-time methods, and \cref{tab:clip64} compares the methods on it. TPT, ZERO, MTA and TDA use no labeled images, while \safe was trained on 25 per class. The table therefore also runs ZERO, MTA and \stdtta on the projection head fine-tuned on these images (the same-data control of \cref{tab:clip}). Without harmful views, \safe has a higher mean over the four shifted test sets (OOD mean) than every method that uses no labeled images. It is also higher than every same-data row except MTA on the fine-tuned head.

\subsection{\safe on top of the fine-tuned head}
\label{sec:supp_onft}
\begin{table*}[tp]
\centering
\scriptsize
\setlength{\tabcolsep}{3pt}
\caption{\textbf{\safe trained on top of the network fine-tuned on the same data.} Top-1 \%, test cells of \cref{tab:controls} (1000 classes) and of \cref{tab:regimes,tab:main} (ImageNet-100 track; Val: IN-100 val, C$_{30}$: IN-100-C at severities 3 and 5). Fine-tuned: head (or last stage and head) fine-tuned on the images, views and loss of \safe. \safe on the fine-tuned backbone is above the fine-tuned network with \stdtta in \nOnftWins{} of \nOnftCols{} columns (\cref{fig:supp_onft}).}
\label{tab:onft}
\fittab{\input{tables/tab_onft}}
\end{table*}
\begin{figure}[tp]
\centering
\includegraphics{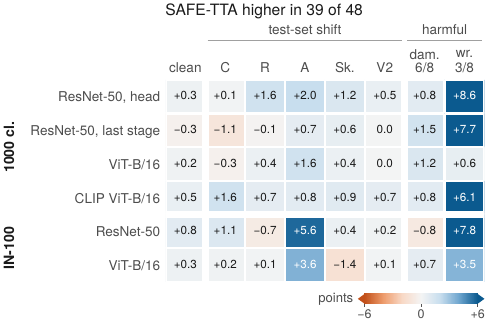}
\caption{\textbf{\safe also improves a network fine-tuned on its labeled images.} \safe trained on top of the fine-tuned network minus that network with \stdtta, in points (values of \cref{tab:onft}; 1000 cl.: 1000-class track; IN-100: ImageNet-100 track, where clean is IN-100 val and C is IN-100-C; Sk.: Sketch). \safe is higher in \nOnftWins{} of \nOnftCols{} cells.}
\label{fig:supp_onft}
\end{figure}
The same-data controls of \cref{tab:controls} fine-tune the classifier head (or the last stage and the head) on the images that train the mixers. \cref{tab:onft} trains the mixers of \safe on top of these fine-tuned networks, with the unchanged recipe, and compares them with the fine-tuned network and \stdtta. Over all backbones and both tracks, \safe on the fine-tuned network is higher in \nOnftWins{} of \nOnftCols{} columns (\cref{fig:supp_onft}), so it also improves a network adapted to the extra labeled data.
Its 48 columns are six blocks of eight: ResNet-50 with a fine-tuned head and with a fine-tuned last stage, ViT-B/16 and CLIP ViT-B/16 at 1000 classes, and ResNet-50 and ViT-B/16 on the ImageNet-100 track.

\subsection{Real video frames}
\label{sec:supp_vid}
\begin{figure*}[tp]
\centering
\includegraphics{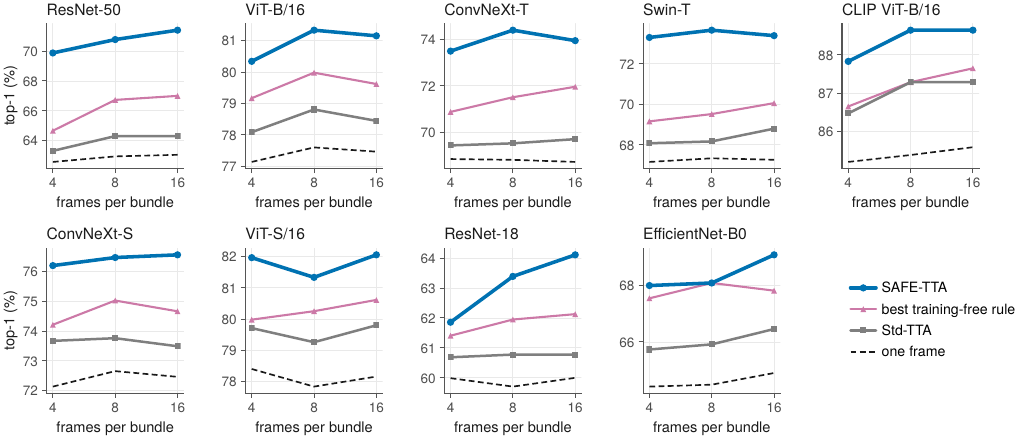}
\caption{\textbf{Real video bundles on \nSuppVidN{} backbones: with 4, 8 and 16 frames, \safe is above \stdtta at every point and above every training-free rule at \nSuppVidWins{} of \nSuppVidCells{} (one tie).} Top-1 \% on ImageNet-Vid-Robust (1,109 clips, 30 classes) for bundles of 4, 8 and 16 frames from the same clip (first frame draw, so the 8-frame values differ slightly from the mean over \nVidDraws{} draws in \cref{tab:vid}). 1000-class mixers, unchanged. Best training-free rule: the best of all training-free rules of \cref{tab:main} at each point. One frame: a single frame of the bundle.}
\label{fig:supp_vid}
\end{figure*}

\para{Setup.}
ImageNet-Vid-Robust~\cite{shankar2021image} holds 1,109 clips, each given by a frame of ImageNet-Vid reviewed by people and up to 20 reviewed neighboring frames of the same clip. For each clip we draw 8 frames from the reviewed frame and its neighbors with a fixed seed (\nVidDraws{} draws), resize each to shorter side 256 and take the center $224\times224$ crop. For every method and view $k$, the 1000-way logits $z_k$ are restricted to the 288 ImageNet classes of the class map released with the benchmark, and their softmax is summed within each of its 30 classes $c$:
\begin{equation*}
q_k(c)=\sum_{j\in c}\operatorname{softmax}_{288}(z_k)_j .
\end{equation*}
\stdtta averages $q_k$ over the views. \safe computes $q_k$ from its corrected logits and weights the views with its readout $\pi_k$. Every training-free rule takes $\log q_k$ as its logits, so all rules get the same input; rules that trust the first view are left out, since here the first view is just one frame.
A bundle is correct when its predicted class is one of the reviewed labels of the clip. \safe uses the 1000-class mixers of \cref{tab:in1k} without any change.

\para{Eight frames.}
Over \nVidResNetFiveZeroSeedN{} mixer seeds, \safe reaches \nVidResNetFiveZeroSeedMin{}--\nVidResNetFiveZeroSeedMax\% on ResNet-50 and \nVidViTBOneSixSeedMin{}--\nVidViTBOneSixSeedMax\% on ViT-B/16 (\stdtta: \nVidResNetFiveZeroStd\% and \nVidViTBOneSixStd\%). Correction-only mixers, which see one frame at a time, reach \nVidResNetFiveZeroCorr\% and \nVidViTBOneSixCorr\%.

\para{4 and 16 frames, \nSuppVidN{} backbones.}
With 4 and with 16 frames per bundle (first draw), \safe is again above \stdtta and every training-free rule on all \nSuppVidN{} 1000-class backbones (\cref{fig:supp_vid}; ResNet-50: \nVidKResNetFiveZeroSafeFour\% and \nVidKResNetFiveZeroSafeOneSix\%, against \nVidKResNetFiveZeroStdFour\% and \nVidKResNetFiveZeroStdOneSix\% for \stdtta).
Over all \nSuppVidCells{} points of \cref{fig:supp_vid}, \safe is above \stdtta in all \nSuppVidAboveStd{} and above every training-free rule in \nSuppVidWins; the remaining point, EfficientNet-B0 with 8 frames, is a tie with TPT-style selection on this draw. No mixer saw video or more than eight views in training.

\subsection{Re-selecting the pilot choices on the validation split}
\label{sec:supp_reselect}
\begin{table*}[tp]
\centering
\footnotesize
\setlength{\tabcolsep}{3pt}
\caption{\textbf{The model chosen on the validation split alone, on the test cells}, ResNet-50 and ViT-B/16, ImageNet-100 track, top-1 \%. C$_{30}$: IN-100-C at severities 3 and 5. MC: multi-crop policy. \stdtta is that of this table's own evaluation pass and can differ from \cref{tab:main} by 0.1 points.}
\label{tab:reselect_test}
\fittab{\input{tables/tab_reselect_test}}
\end{table*}
\begin{table*}[tp]
\centering
\scriptsize
\setlength{\tabcolsep}{3pt}
\caption{\textbf{1000 classes with the recipe chosen on validation only, and \stdtta at equal latency.} Top-1 \%, test cells of \cref{tab:in1k} (C$_{30}$: severities 3 and 5; R, A on their 200 classes).}
\label{tab:val1k}
\fittab{\input{tables/tab_val1k}}
\end{table*}
Every result of the paper uses the final recipe. Three choices of that recipe came from early pilots that saw test images (IN-100 val, IN-100-C, 1000-way ImageNet-V2 and ImageNet-C noise; Sec.~\ref{sec:supp_protocol}): the loss weights, the image-level shifts of the curriculum and the use of both paths (\cref{sec:protocol}).
We re-select them on the validation split alone, with the criterion of the design search (mean of five validation cells: clean, two and three wrong-object views, six and eight damaged views).

\para{ImageNet-100 track.}
Both paths are kept and so is the readout loss. On ResNet-50 the validation split prefers no image-level shifts and, given that, a KL weight of 2. \cref{tab:reselect_test} evaluates this model on the test cells.
It keeps every gain with harmful views and under multi-crop views, and stays above \stdtta on IN-100-A and IN-100-C. The image-level shifts of the final recipe add one to three points on the shifted test sets, and without them \safe is below \stdtta on IN-100-R and V2 with ResNet-50.
ViT-B/16 also prefers no image-level shifts on the validation split. On the test cells this model is as good as the final one or better in most columns, for example \nRsTVDeightVal\% against \nRsTVDeightFinal\% with eight damaged views and \nRsTVCVal\% against \nRsTVCFinal\% on IN-100-C.

\para{1000-class track.}
We also train the 1000-class mixers with the recipe chosen on the ImageNet-100 validation split (no image-level shifts, and KL weight 2 for ResNet-50), with everything else unchanged, and test them on all cells of \cref{tab:in1k}. Over both backbones they are above \stdtta and the whole image on \nValKWins{} of \nValKCols{} natural test columns (\cref{tab:val1k}).

\para{\stdtta at equal latency.}
\cref{tab:val1k} also gives \stdtta with more views at the latency of \safe ($K{=}\nEqRK$ for ResNet-50, $K{=}\nEqVK$ for ViT-B/16), which \safe with eight views beats on \nEqRSafeWins{} of \nEqRCols{} and \nEqVSafeWins{} of \nEqVCols{} natural test columns.

\subsection{Settings in which other methods are higher}
\label{sec:supp_weak}
Beyond the cells of \cref{tab:main} with a negative $\Delta$, the settings in which another method is higher than \safe fall almost all into the three cases that Sec.~\ref{sec:discussion} leaves outside its scope: a whole image known to be clean, half or more harmful views, and methods that adapt the network. Cells in which \safe is below \stdtta by less than one point are shown in \cref{fig:supp_backbones,fig:supp_seeds}.

\para{A whole image known to be clean.}
An anchored vote that trusts a clean identity view keeps \nAncRWFiveCleanAnchor\% with five wrong-object views on ResNet-50 (\safe: \nAncRWFiveCleanSafe\%) and \nAncRDSixCleanAnchor\% with six damaged views (\safe: \nAncRDSixCleanSafe\%, \cref{tab:anchor}).
Under multi-crop views, the whole image alone and the anchored vote are higher on both backbones of the ImageNet-100 track and on ResNet-50 at 1000 classes (\cref{tab:anchor_main}).
At 1000 classes with three wrong-object views, \safe is far above \stdtta but below the whole image alone on \nWkKBelowNotta{} of \nWkKGroups{} backbones (ViT-B/16 \nWkKVWthreeSafe\% against \nWkKVWthreeNotta\%), and robust output rules match the whole image.

\para{Half or more harmful views.}
With half or more views from one donor, every rule that sees only the views falls, \safe included (\cref{rem:foreign}).
With most views damaged, \safe is below \stdtta on both ConvNeXts with six damaged views and also on EfficientNet-B0 with eight (\cref{fig:supp_backbones}a), on ViT-B/16 with three of four views damaged (\cref{fig:supp_K}) and on ResNet-18 with five off-box crops of eight (\cref{fig:supp_boxall}).
With all eight views damaged, correction-only mixers are higher (\cref{tab:regimes}, \cref{tab:regimes_vitb}), and on ViT-B/16 the log-prior costs \nSuppAblVDeight{} points (\cref{fig:supp_ablations}).

\para{Adapting the network.}
BN adaptation and TENT adapt the backbone to the test batch. At 1000 classes both are higher on ImageNet-C with ResNet-50, TENT is higher on ImageNet-R with both backbones, and BN adaptation with \stdtta on ImageNet-R with ResNet-50 (\cref{tab:in1k}, \cref{tab:controls}).
Single-image BN calibration with \stdtta is higher on ImageNet-R, -A and ImageNet-C with ResNet-50 (\cref{tab:controls}).
MEMO takes a gradient step for each image; with two augmentations, fewer FLOPs than \safe but several times its time, it is higher on four of the \nMemoCols{} test sets with ResNet-50 (\cref{tab:memo_budget}).
Controls that fine-tune on the same labeled images or use them otherwise are higher in \nCtlFigNeg{} of \nCtlFigCells{} comparisons, \nCtlFigNegC{} of them on ImageNet-C (\cref{fig:supp_controls}).
With CLIP ViT-B/16, the head fine-tuned on the same images is higher with \stdtta on ImageNet, ImageNet-C, V2 and six damaged views with eight views (\cref{tab:clip}), and rows with that head are higher on ImageNet, ImageNet-A, V2 and Sketch with 64 views (\cref{tab:clip64}).

\para{Other settings.}
On IN-100-C, correction-only mixers are higher (\cref{tab:regimes}, \cref{tab:regimes_vitb}).
With CLIP ViT-B/16, the best training-free rule is higher with three wrong-object views of eight (\cref{tab:clip}); with 64 views, TPT, ZERO, MTA and TDA are higher on ImageNet-A (\cref{tab:clip64}), and with 24 of the 63 crops from another image, TPT, MTA and the whole image are higher.
On the 900 unseen classes of the stress test of Sec.~\ref{sec:supp_unseen}, robust output rules are higher with three donor views (ResNet-50 MTA-style mode \nTrRThreeEightwrMta\% against \nTrRThreeEightwrSafe\%), the ViT-B/16 readout gives the donor views too much weight (\nTrVThreeEightwrSafe\% against \nTrVThreeEightwrStd\% for \stdtta), and \stdtta is slightly higher on clean images with ResNet-50 (\nTrRStdStd\% against \nTrRStdSafe\%, \cref{fig:supp_unseen}).

\subsection{Which images the 1000-class mixers are trained on}
\label{sec:supp_trainimgs}
\begin{figure*}[tp]
\centering
\includegraphics{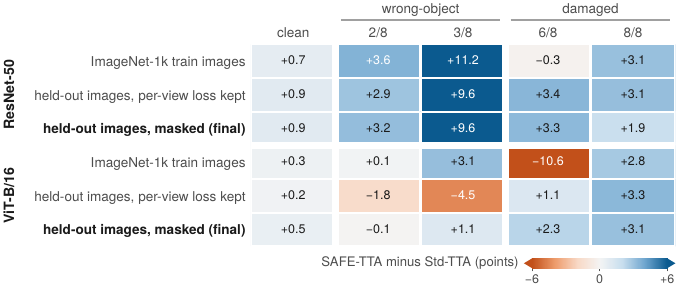}
\caption{\textbf{Which labeled images the 1000-class mixers are trained on.} \safe minus \stdtta in top-1 points on the validation split (10,683 ImageNet-V2 images, \cref{tab:protocol}). Training images: seen by the backbone in its own training. Held-out images: the training half of ImageNet-1k val. Masked: the per-view loss is masked on wrong-object training views, the final 1000-class recipe. \stdtta is that of each run's own evaluation pass and can differ from \cref{tab:donormask_k} by 0.1 points.}
\label{fig:supp_trainimgs}
\end{figure*}

The frozen backbones have seen their training images, and on them damaged views are still recognized.
Mixers trained on ImageNet-1k training images therefore learn to trust damaged views: on the validation split, ViT-B/16 with six damaged views reaches \nKvalVDsixSafe\% against \nKvalVDsixStd\% for \stdtta (\cref{fig:supp_trainimgs}).
Mixers trained on held-out images, half of ImageNet-1k val, no longer do. Masking the per-view loss on wrong-object training views (\cref{tab:donormask_k}) then removes the remaining loss of ViT-B/16 with three wrong-object views.
This is how the 1000-class recipe was chosen, on the validation split only.

\begingroup\scriptsize
\section{Insertion points and parameters}
\label{sec:supp_insertion}

\begin{table*}[tp]
\centering
\footnotesize
\setlength{\tabcolsep}{3.5pt}
\caption{\textbf{Where the mixers sit in each backbone and how many parameters they add.} Module names refer to the timm model. Summary: the spatial mean of the stage output or the CLS token. The rank is $r=64$, or $r=d$ where the stage width $d$ is smaller. Parameter counts are those of the trained mixers, and the overhead is relative to the backbone.}
\label{tab:insertion}
\fittab{\input{tables/tab_insertion}}
\end{table*}

One mixer follows each of four stages (\cref{tab:insertion}).
For a ViT with $L$ blocks the mixers follow blocks $L/4$, $L/2$, $3L/4$ and $L$, counted from 1 (\texttt{blocks[2]}, \texttt{[5]}, \texttt{[8]} and \texttt{[11]} in timm for $L{=}12$).
The first stage of EfficientNet-B0 is narrower than the rank, so its mixer uses $r=d$.

\section{Training protocol}
\label{sec:supp_protocol}

\begin{table*}[t]
\centering
\scriptsize
\setlength{\tabcolsep}{3pt}
\caption{\textbf{Full training protocol.} One recipe for every backbone.}
\label{tab:protocol}
\begin{tabular}{@{}p{0.27\linewidth}p{0.69\linewidth}@{}}
\toprule
Backbone & frozen ImageNet-1k weights, evaluation mode (normalization statistics fixed) \\
Input & shorter side 256, center crop 224. IN-100 train and val images are stored at 160 pixels on the shorter side and are upsampled. IN-100-C, V2, Sketch, R, A and every 1000-class set are read at their released resolution. All methods, \notta included, see the same inputs. ImageNet-C cells keep a fixed subset of the official files, the first file names of each class, identical in every corruption and severity (3,000 images per cell at 1000 classes, 2,000 for IN-100-C), so that every method is compared on the same images; absolute ImageNet-C accuracies therefore differ from full-set results \\
Objective & all three parts trained together with the loss of \cref{eq:loss}: per-view cross-entropy and KL to the clean prediction, cross-entropy of the readout, and the gate penalty with $\lambda=0.05$ \\
\midrule
\multicolumn{2}{@{}l}{\emph{ImageNet-100 track}}\\
Training images & one half of IN-100 train (63,344 images, part of the backbones' ImageNet-1k training data) \\
Validation split & the other half of IN-100 train, on which no mixer and no baseline is trained. Model selection uses a fixed set of 5,000 of its images \\
Length & 2 epochs (3,958 steps) \\
Per-view loss & cross-entropy over the 100 classes and KL to the backbone's prediction on the clean image (weight 1) \\
\midrule
\multicolumn{2}{@{}l}{\emph{1000-class track}}\\
Training images & the fit half of the ImageNet-1k validation set: 25 images per class (25,000), never seen by the backbones. The other half (25,000 images) is the clean test set and holds every image of the ImageNet-C cells \\
Validation split & the 10,683 images of the threshold-0.7 and top-images sets of ImageNet-V2 outside its matched-frequency set \\
Length & 5 epochs (3,905 steps) \\
Per-view loss & as above, with the cross-entropy over all 1000 classes, and not applied to training views that show another image (the readout loss is kept). Chosen on the validation split (\cref{tab:donormask_k}) \\
\midrule
\multicolumn{2}{@{}l}{\emph{Both tracks}}\\
Optimiser & Adam, learning rate $10^{-3}$, 200 linear warm-up steps, cosine decay \\
Batch & 32 images $\times$ $K{=}8$ views, bfloat16 autocast \\
Mixer settings & $\tau=0.1$, $r=64$, $\beta=1$ at the start. All output maps start at zero and the readout starts as the plain mean \\
Image-level shift & with probability 0.25: partial phase scramble, posterize to 1 or 2 bits, $2{\times}2$ patch shuffle, grid dropout (16-pixel cells, 20--50\%), hue rotation or solarize \\
Views & the first view is the image. Every other view is, with probability 0.5, a random resized crop (scale 0.5--1) with a random flip, else a random operation from a pool of 19 (flips, $\pm20^\circ$ rotation, shear, translation, solarize, posterize, equalise, autocontrast, greyscale, sharpness, zoom, crops) \\
Outliers & with probability 0.75, $m\sim\mathcal U\{1,\dots,K\}$ views are replaced by occlusion, cutout, phase scramble, patch shuffle, a crop of another image, a tiny crop or an extreme color change \\
Relation to the tests & no training operation is one of the 15 ImageNet-C types or one of the three damages (blur, noise, JPEG) of the damaged views. A crop of another image is a training outlier, with a different image for each replaced view \\
Seeds & three for ResNet-50 and ViT-B/16 \\
\bottomrule
\end{tabular}
\end{table*}

\cref{tab:protocol} lists every training setting.

\para{Model selection.}
The design was selected on 5,000 images of the validation split (the half of IN-100 train that no mixer and no baseline is trained on), with clean bundles, two and three wrong-object views and six and eight damaged views.
Three image-level shifts were used for selection only: speckle noise, Gaussian blur and saturate, three of the four corruption types that ImageNet-C reserves for development. The fourth, spatter, was never used (Sec.~\ref{sec:supp_cx}).
The accompanying results archive will list every option compared on this split.

\para{Origin of each design choice.}
The values of $\tau$, $r$ and $\lambda$ were fixed before any evaluation, and so were the probabilities of the curriculum, except for the two parts added after pilots (below).
The form of the correction, the consensus-minus-self message, the learned readout, one-stage training and the training length were selected on the validation split.
Three other choices were made early, in small pilot runs that saw test images:
\begin{itemize}\setlength\itemsep{0pt}
\item the loss weights (cross-entropy over the training classes, KL weight 1), from seven short pilot runs evaluated on IN-100 val (the clean test images of \cref{tab:regimes,tab:main}), 1000-way ImageNet-V2 and ImageNet-C Gaussian noise at severity 3;
\item the bundles in which all views are replaced, together with the image-level shifts, added after a pilot on IN-100-C;
\item the combination of the correction with the consensus path, taken after a comparison with correction-only and consensus-only mixers on the benchmarks of this paper.
\end{itemize} Sec.~\ref{sec:supp_reselect} re-selects all three on the validation split alone; the re-selected model keeps every gain with harmful views (\cref{tab:reselect_test}).

\para{Initialization and numerical details.}
The gates start at $\gamma=\gamma_c=-1$ ($\tanh(-1)\approx-0.76$), so $W_O$, $W_a$ and $W_b$ receive gradients from the first step although they start at zero. Since these maps start at zero, each mixer is still an exact identity at the start. The dispersion gate starts at $\theta_1=\theta_0=0$ (value $0.5$), with $\beta=1$ and $v_\pi=c_\pi=0$.
In Step A, $\Dbar$ and $\delta$ (mean pairwise distance divided by mean summary norm) are clamped at $10^{-6}$. If all summaries coincide, every $D_i=0$ and the medoid weights are uniform, $1/K$; the scale invariance of \cref{eq:medoid} is exact whenever $\Dbar$ lies above the clamp.
On the 1000-class track the per-view cross-entropy and KL terms of \cref{eq:loss} are averaged over the kept views, those that are not crops of another image, while the readout term uses all views.

\para{Evaluation.}
Evaluation views are generated with a seed derived from the batch index, and every run uses the same image order and batch size (64), so all methods and backbones see identical views.
The damaged or wrong-object views are drawn at random among all $K$ views, the identity view included; \notta always sees the clean image.
A few evaluations that exist only in this supplement ran in fp32 on CPUs instead of bfloat16 on GPUs; within each comparison every method comes from the same run, and with 8 views on 1,000 test images ViT-B/16 gives the same \safe accuracy on both (96.3\%).
The per-view outputs are cached, and all output-level baselines are computed from the cache.
Two runs are paired only when their stored views agree view by view.
The two halves of the IN-100 training split share no index, and IN-100-C uses ImageNet validation images only.
The mixers work within the views of one image, so the prediction of \safe for an image does not depend on the other images of the batch.

\section{Baseline details}
\label{sec:supp_baselines}

\para{Which baselines count.}
The \nBaselines{} of the paper are the following gradient-free methods and two gradient-based references. Training-free rules: \stdtta, logit mean, median logit, trimmed mean, entropy weighting, drop high-entropy half, TPT-style selection, ZERO, the PatAug voting rule, the most confident view (the prediction of the view with the highest softmax probability), and the anchored vote, anchored weights, Soft Medoid and anchored Soft Medoid (Sec.~\ref{sec:supp_anchmain}). Feature-level rules: feature mean, feature median, SRT-style fusion and the MTA-style mode. Learned: AugTTA, ClassTTA, GPS, L2T, L2T-view and SetAgg. Gradient-based references: TENT and MEMO.
Temperatures, calibrated temperatures and other hyperparameter values are settings of one method and are not counted separately.
$\Delta$ to the best baseline in \cref{tab:main} uses the best gradient-free method or \notta of each column; TENT and MEMO adapt the network, are shown as references and are underlined where they are higher.

All output-level baselines run on the cached per-view logits of the frozen backbone, with the logits restricted to the evaluation classes before any softmax or entropy.
The accompanying results archive will list every setting of every baseline.

\para{Training-free rules.}
With $p_k$ the softmax of view $k$ and $H$ the entropy, the main rules are
\begin{align*}
\text{\stdtta:}\quad & \hat p=\tfrac1K\textstyle\sum_k p_k ,\\
\text{entropy weighting:}\quad & \hat p=\textstyle\sum_k w_k\,p_k ,\quad w_k\propto 1/\big(H(p_k)+10^{-6}\big),\ \textstyle\sum_k w_k=1 ,\\
\text{TPT-style selection:}\quad & \hat p=\tfrac1n\textstyle\sum_{k\in L_n}p_k ,\quad n=\max(1,\lfloor\phi K\rfloor),
\end{align*}
where $L_n$ holds the $n$ views of lowest entropy and $\phi\in\{0.1,0.3,0.5\}$ (1, 2 or 4 views~\cite{shu2022test}).
\stdtta is also evaluated at temperatures $0.5$ and $2$.
Logit mean and median logit aggregate the logits.
The trimmed mean removes the 25\% largest and smallest logits per class.
Drop high-entropy half is the logit mean of the four views of lowest entropy.
ZERO~\cite{farina2024frustratingly} takes a zero-temperature vote of the most confident views ($\phi\in\{0.3,0.5\}$).
The PatAug voting rule keeps the 30\% views of lowest entropy and takes the mode of their predictions~\cite{li2025pataug}. PatAug is built for CLIP (it learns class patches with the text encoder); on a frozen classifier we evaluate its voting rule, the part that applies there.
For \stdtta, entropy weighting, TPT-style selection and ZERO we also report the rule with a temperature calibrated on the training split.

\para{Feature-level rules.}
Feature mean and feature median aggregate the features before the classifier.
SRT-style fusion shifts the stage-3 features of each view so that their spatial mean (CNN, Swin) or CLS token (ViT) equals the coordinate-wise median over the views, and then runs the remaining stages. Unlike SRT~\cite{lao2024subtoken}, it does not align or fuse spatial maps.
The MTA-style mode is our re-implementation of the idea of MTA~\cite{zanella2024testtime} on classifier features, not the official method. It uses a Gaussian affinity between the features before the classifier with a global median-heuristic bandwidth, computes inlierness weights by 10 power iterations, and runs a mean-shift from the weighted mean. MTA itself uses affinities between the softmax predictions of a vision-language model, per-point bandwidths and an entropy-regularized inlierness update.

\para{Learned baselines.}
AugTTA and ClassTTA~\cite{shanmugam2021better} learn non-negative weights by SGD with projection, and the choice between the two is made on a held-out part of the training split, as in the original method.
GPS~\cite{lyzhov2020greedy} selects views greedily with replacement by calibrated log-likelihood.
L2T~\cite{kim2020learning} uses an EfficientNet-B0 loss predictor on the $64{\times}64$ image and averages the $k$ transformations with the lowest predicted loss, $k\in\{1,2,4\}$. A differentiable soft-rank loss takes the place of the SoDeep sorter, which has no public implementation. L2T-view applies the predictor to every view.
SetAgg is a permutation-equivariant attention aggregator over per-view outputs.
All of them are fit on cached views of the training split under the same policy, with outliers of the training family of \safe. Each test condition uses the fit at the nearest contamination level (for the standard policy: clean bundles, or half of the views replaced).
For the 1000-class track they are fit on the same images as the mixers, the fit half of the ImageNet-1k validation set.

\para{Gradient-based references.}
TENT~\cite{wang2021tent} updates the affine parameters of the normalization layers online (batches of 64, SGD, learning rate $2.5\cdot10^{-4}$, momentum 0.9, one step per batch).
MEMO~\cite{zhang2022memo} is episodic: one step of marginal-entropy minimization over 64 augmented copies with a batch-norm prior ($N{=}16$) for ResNet-50, and over 32 copies with AdamW for ViT-B/16, then a prediction on the identity view. The cost table profiles 16 copies. It runs on 1,000 images per set and 100 images per IN-100-C cell.

\section{Cost}
\label{sec:supp_cost}
\cref{tab:efficiency} lists time, throughput, FLOPs, memory and parameters for ResNet-50 and ViT-B/16.

\begin{table}[!htbp]
\centering
\scriptsize
\setlength{\tabcolsep}{3pt}
\caption{\textbf{Cost on ResNet-50 and ViT-B/16.} Forward pass of 32 images with $K{=}8$ views in bfloat16 on one GPU: time per image, throughput, FLOPs per image, peak memory and parameters. MEMO: one adaptation step with a backward pass per image, one image at a time, 16 augmentations. Measured on one A100. Time per image over eight-view \stdtta: $+$\nEffLatRfifty\% on ResNet-50, $+$\nEffLatVitb\% on ViT-B/16. \cref{tab:memo_budget} was measured on one A40, so absolute times differ between the two tables.}
\label{tab:efficiency}
\fittab{\input{tables/tab_efficiency_main}}
\end{table}

\footnotesize
\section{Proofs}
\label{sec:proofs}

\para{Notation.}
We use the setting of \cref{eq:setting}: $\C$ is the set of $K-m$ clean views and $\Ocal$ the set of $m<K/2$ outliers, with
\begin{equation*}
\|s_i-c\|\le r_c\ \ (i\in\C),\qquad \rho_o=\|s_o-c\|\in[\rho,\eta\rho]\ \ (o\in\Ocal).
\end{equation*}
We write $D_k=\sum_j\|s_k-s_j\|_2$, $\Dbar=\frac1K\sum_kD_k$, and
\begin{equation*}
S=\sum_{o\in\Ocal}\rho_o,\qquad d_{oo'}=\|s_o-s_{o'}\|,\qquad T_o=\sum_{o'\in\Ocal}d_{oo'} .
\end{equation*}

\subsection{Proof of Proposition 1}\label{sec:proof1}

\para{Goal.}
By \cref{eq:medoid}, $w_o/w_i=\exp(-R_o/\tau)$ with $R_o:=(D_o-D_i)/\Dbar$.
It is enough to show
\begin{equation}
R_o\ \ge\ \kappa_\eta(K,m)-c_{K,m}\,\frac{r_c}{\rho},\qquad c_{K,m}=\frac{(\kappa+3)K^2}{m(K-m)},
\label{eq:pf1goal}
\end{equation}
with $\kappa=\kappa_1(K,m)$, under the small-radius condition $r_c\le m(K-m)\rho/(2K^2)$.

\para{Step 1: clean views at the center ($r_c=0$).}
We mark the quantities of this case with a superscript $0$.
A clean view is at distance $\rho_o$ from each outlier, and an outlier is at distance $\rho_o$ from each clean view, so
\begin{align}
D^0_i&=S\qquad(i\in\C),\\
D^0_o&=(K-m)\rho_o+T_o\qquad(o\in\Ocal),\\
K\Dbar^0&=(K-m)S+\textstyle\sum_{o}\big[(K-m)\rho_o+T_o\big]\nonumber\\
&=2(K-m)S+\textstyle\sum_{o}T_o .
\end{align}
By the reverse triangle inequality $d_{oo'}\ge\rho_{o'}-\rho_o$, hence $E_o:=T_o-S+m\rho_o\ge0$ and
\begin{equation}
N_o:=D^0_o-D^0_i=(K-2m)\rho_o+E_o .
\end{equation}
By the triangle inequality $d_{o'o''}\le d_{o'o}+d_{oo''}$, so $\sum_{o'}T_{o'}\le 2mT_o=2m(E_o+S-m\rho_o)$ and
\begin{equation}
K\Dbar^0\le b+2mE_o,\qquad b:=2KS-2m^2\rho_o .
\end{equation}
With $\alpha:=(K-2m)\rho_o>0$ this gives
\begin{equation}
R^0_o\ \ge\ f(E_o):=\frac{K(\alpha+E_o)}{b+2mE_o},
\end{equation}
where the denominator is positive because it bounds $K\Dbar^0>0$ from above.
The function $f$ is monotone in $E_o$ with limit $K/(2m)$, so
\begin{equation}
f(E_o)\ \ge\
\begin{cases}
f(0)=K\alpha/b & \text{if } b\ge2m\alpha \ \ (f \text{ non-decreasing}),\\
K/(2m) & \text{if } b<2m\alpha \ \ (f \text{ non-increasing}).
\end{cases}
\end{equation}
For the first case, $\rho_o\ge\rho$ gives $S\le\rho_o+(m-1)\eta\rho\le\rho_o\,(1+(m-1)\eta)$, so
\begin{align}
b&\le2\rho_o\,\big[K(1+(m-1)\eta)-m^2\big],\\
\frac{K\alpha}{b}&\ge\frac{K(K-2m)}{2\,[K(1+(m-1)\eta)-m^2]}=\kappa_\eta(K,m),
\end{align}
where the bracket is positive because $K(1+(m-1)\eta)-m^2\ge m(K-m)$.
For the second case, $K/(2m)\ge\kappa_1\ge\kappa_\eta$, because $(K-2m)/(K-m)<1$ and $\kappa_\eta$ decreases in $\eta$.
Therefore $R^0_o\ge\kappa_\eta(K,m)$ for every outlier.
For coincident outliers ($T_o=0$) with $\eta=1$, $N_o=(K-2m)\rho$ and $K\Dbar^0=2m(K-m)\rho$, so $R^0_o=\kappa$ and the bound is tight.

\para{Step 2: clean radius $r_c>0$.}
Moving each clean summary from $c$ to $s_i$ changes a distance with one clean endpoint by at most $r_c$, and a distance with two clean endpoints by at most $2r_c$. Hence
\begin{align}
|D_o-D^0_o|&\le(K-m)\,r_c,\\
|D_i-D^0_i|&\le\big(2(K-m-1)+m\big)\,r_c\le2Kr_c,\\
|\Dbar-\Dbar^0|&\le\tfrac1K\big[2(K-m)(K-m-1)+2m(K-m)\big]\,r_c\nonumber\\
&\le2Kr_c .
\end{align}
Write $\epsilon'=Kr_c$, $x=\Dbar^0$ and $L:=2m(K-m)\rho/K$.
Then $L\le2(K-m)S/K\le x$, and the small-radius condition gives $4\epsilon'\le L$.
Moreover $D_o-D_i\ge N_o-3\epsilon'$, with $N_o\ge\kappa_\eta x$ by Step 1.
If $N_o-3\epsilon'\ge0$,
\begin{equation}
R_o\ \ge\ \frac{N_o-3\epsilon'}{x+2\epsilon'}\ \ge\ \kappa_\eta-\frac{(2\kappa_\eta+3)\,\epsilon'}{x+2\epsilon'}\ \ge\ \kappa_\eta-\frac{(2\kappa+3)\,\epsilon'}{L}.
\end{equation}
Otherwise, using $x-2\epsilon'\ge L/2$,
\begin{equation}
R_o\ \ge\ \frac{\kappa_\eta x-3\epsilon'}{x-2\epsilon'}=\kappa_\eta-\frac{(3-2\kappa_\eta)\,\epsilon'}{x-2\epsilon'}\ \ge\ \kappa_\eta-\frac{6\,\epsilon'}{L}.
\end{equation}
In both cases $R_o\ge\kappa_\eta-(2\kappa+6)\,\epsilon'/L$, and substituting $\epsilon'$ and $L$ gives \cref{eq:pf1goal}. \qed

We write $\varepsilon=\exp(-(\kappa_\eta-c_{K,m}r_c/\rho)/\tau)$ for the right-hand side of \cref{eq:prop1}, so that $w_o\le w_o/w_i\le\varepsilon$ for every outlier $o$ and clean view $i$.

\para{Derivation for Remark~\ref{rem:scale}.}
With weights $\propto\exp(-D_i/T)$, Step 1 and the perturbation bounds of Step 2 give
\begin{equation*}
D_o-D_i\ge N_o-3Kr_c\ge(K-2m)\rho_o-3Kr_c ,
\end{equation*}
so $w_o/w_i\le e^{-((K-2m)\rho_o-3Kr_c)/T}$ and $w_o\rho_o\to0$ as $\rho_o\to\infty$.
This is the redescending behavior behind the breakdown point $\lfloor(K{+}1)/2\rfloor/K$ proven by Geisler \etal~\cite{geisler2020reliable} (via~\cite{lopuhaa1991breakdown}).
With $\Dbar$-normalization the exponent is scale-free but bounded: $R_o\to\kappa_\eta$ as $\rho\to\infty$ at a fixed configuration shape, so $w_o\rho_o$ grows linearly with $\rho_o$ with slope at most $\varepsilon$.
For $K=8$, $\tau=0.1$ and $\eta=1$, $\varepsilon\le e^{-34.3},e^{-13.3},e^{-5.3}$ for $m=1,2,3$.

\begin{remark}[Fixed temperature]
\label{rem:scale}
With a fixed temperature $T$ (unnormalized distances), $w_o/w_i\le e^{-((K-2m)\rho-3Kr_c)/T}$ decays exponentially in $\rho$, and the estimator keeps the breakdown point $\lfloor(K{+}1)/2\rfloor/K$ of~\cite{geisler2020reliable}, but the weights depend on the feature scale, which varies by orders of magnitude across stages and backbones.
With $\Dbar$-normalization the weights are scale-free, and the suppression factor is the constant $e^{-\kappa_\eta/\tau}$. The displacement $m\varepsilon\eta\rho$ is then tiny but grows linearly with $\rho$ (formal breakdown point below $1/2$).
\end{remark}

\subsection{Proof of Proposition 2}\label{sec:proof2}

\para{(i) With the log-prior.}
For any $\beta>0$, $\alpha_i=w_i^{\beta}e^{\zeta_i}/\sum_jw_j^{\beta}e^{\zeta_j}$, and by \cref{prop:medoid}
\begin{equation}
\frac{\alpha_o}{\alpha_i}=\Big(\frac{w_o}{w_i}\Big)^{\beta}e^{\zeta_o-\zeta_i}\le e^{2A}\Big(\frac{w_o}{w_i}\Big)^{\beta}\le e^{2A}\varepsilon^{\beta} .
\end{equation}
Since $\alpha_i\le1$, $\alpha_o\le\alpha_o/\alpha_i$, and summing over the $m$ outliers gives \cref{eq:prop2}. For $\beta=1$ this is the bound with $\varepsilon$, and every $\beta\ge1$ makes it stronger. The trained mixers have $\beta$ between \nSuppBetaMin{} and \nSuppBetaMax{} (\cref{fig:supp_beta}a).
For the message, let $M_\C=\sum_{i\in\C}\alpha_iv_i/\sum_{i\in\C}\alpha_i$. It is an affine image $W_V\bar s_\C+b_V$ of a point $\bar s_\C$ within $r_c$ of $c$.
Then $M-M_\C=\sum_o\alpha_o(v_o-M_\C)$ and $\|v_o-M_\C\|\le\|W_V\|(\rho_o+r_c)$, so
\begin{equation}
\|M-M_\C\|\le e^{2A}\,\|W_V\|\sum_{o}\Big(\frac{w_o}{w_i}\Big)^{\beta}(\rho_o+r_c).
\end{equation}
With $\Dbar$-normalization this gives $\|M-M_\C\|\le m\,e^{2A}\varepsilon^{\beta}\,\|W_V\|(\eta\rho+r_c)$.

\para{(ii) Without the log-prior.}
Let $\beta=0$, $m=1$, and place all clean views at $c$ ($r_c=0$). Assume $d\ge r+2$ and generic projections. We build an outlier that is arbitrarily far away and still takes a fixed attention share.
\begin{enumerate}[label=\arabic*.,leftmargin=*,itemsep=1pt,topsep=2pt]
\item Let $N=\ker W_Q$, with $\dim N\ge d-r\ge2$. If $s_o-c\in N$, then $u-c=w_o(s_o-c)\in N$, so $q=W_Qu+b_Q=W_Qc+b_Q=:q_0$ does not depend on the outlier.
\item Choose $b_K$ with $q_0^{\top}(W_Kc+b_K)=-A\sqrt r$, so every clean view has $\zeta_i=-A$.
\item The linear functional $\ell(e)=q_0^{\top}W_Ke$ is non-zero on $N$ for generic $W_K$. Pick $e_2\in N$ with $\ell(e_2)=2A\sqrt r$, and a unit vector $e_1\in N\cap\ker\ell$ with $W_Ve_1\ne0$.
\item For $s_o=c+e_2+te_1$ we get $\zeta_o=A$ and $\|s_o-c\|\ge t-\|e_2\|$, while for every $t$
\begin{equation*}
\alpha_o=\frac{e^{A}}{e^{A}+(K-1)e^{-A}}=\frac{e^{2A}}{e^{2A}+K-1}.
\end{equation*}
\item Then $\|M-v_c\|=\alpha_o\|W_V(e_2+te_1)\|\to\infty$ as $t\to\infty$.
\end{enumerate}
One outlier, a fraction $1/K$ of the views, breaks the message. \qed

\subsection{Proof of Proposition 3}\label{sec:proof3}

The bounds of part (ii), for every clean view $i$ and every outlier $o$, are
\begin{align}
\|M-v_i\|&\le\|W_V\|\,\big(2r_c+\epsilon_\alpha(\eta\rho+r_c)\big),\label{eq:prop3a}\\
\|(M-v_o)-W_V(c-s_o)\|&\le\|W_V\|\,\big(r_c+\epsilon_\alpha\eta\rho\big).\label{eq:prop3b}
\end{align}
\Cref{eq:prop3a} bounds how far the message moves a clean view: little, when the clean views are close and the outliers get little attention. \Cref{eq:prop3b} says that the message moves an outlier toward the clean center $c$.

Write $v_i=W_Vs_i+b_V$. Because the weights sum to one, the bias cancels:
\begin{equation}
M-v_k=\sum_i\alpha_i\,(v_i-v_k)=W_V\sum_i\alpha_i\,(s_i-s_k).
\label{eq:pf3}
\end{equation}

\para{(i)} If all $s_i$ are equal, every term of \cref{eq:pf3} is zero.

\para{(ii), clean view.}
Let $k=i$ be clean and split the sum of \cref{eq:pf3}. The clean views $j$ have $\|s_j-s_i\|\le2r_c$ and weights that sum to at most one. The outliers $o$ have $\|s_o-s_i\|\le\rho_o+r_c\le\eta\rho+r_c$ and weights that sum to $\epsilon_\alpha$. This gives \cref{eq:prop3a}.

\para{(ii), outlier.}
Let $k=o$ be an outlier. Since the weights sum to one,
\begin{equation*}
(M-v_o)-W_V(c-s_o)=W_V\sum_i\alpha_i\,(s_i-c).
\end{equation*}
The clean views contribute at most $r_c$ in norm and the outliers at most $\epsilon_\alpha\,\eta\rho$, which gives \cref{eq:prop3b}.

\para{(ii), identity at initialization.} With $W_O=0$ the message is zero, and with $W_a=W_b=0$ the correction is zero ($a_k=\tanh(0)=0$, $b_k=0$), so each mixer returns its input. With $v_\pi=0$ and $c_\pi=0$ the readout weights are $1/K$, so \safe equals \stdtta.
Here $\|W_V\|$ is the operator norm. \qed
\endgroup

%% file: sec/6b_discussion.tex
\section{Scope and limitations}
\label{sec:discussion}

\safe is built for bundles in which harmful views are a minority and no view is known to be clean, as in video.
When half or more of the views show the same wrong object, no permutation-invariant rule that sees only the views can tell which object is the labeled one (\cref{rem:foreign}), and a rule that trusts a known-clean whole image is the better choice (\cref{tab:anchor}, rows with a clean identity view). For damaged views the condition is softer: with six damaged views of eight \safe is above \stdtta with ResNet-50 and ViT-B/16 on both tracks (\cref{tab:main,tab:in1k}), though not on all eight backbones (\cref{fig:supp_backbones}a).
When a whole image is known to be clean, it is a strong reference: it is also higher with six damaged views on both tracks (\cref{tab:main,tab:in1k}) and with three wrong-object views at 1000 classes (\cref{tab:in1k}). \safe is built for the other case, in which no view is known to be clean and the views themselves must show which to trust.
Methods that adapt the backbone to a test batch can also be stronger, for example TENT on 1000-class ImageNet-C with ResNet-50 (\cref{tab:in1k}) and BN adaptation (\cref{tab:controls}; all such settings: Sec.~\ref{sec:supp_weak}).
Finally, the 1000-class mixers are trained on labeled images that the backbone did not see in training: at 1000 classes, mixers trained on the backbone's own training images learn to trust damaged views (Sec.~\ref{sec:supp_trainimgs}).

Predictive uncertainty has been used to decide whether to apply TTA~\cite{son2023selective} and, in hardware synthesis, which candidate designs to evaluate under a fixed budget~\cite{abdollahi2026prism}. For \safe, an open question is whether disagreement among the first few views can guide the choice of additional views.

\para{Heterogeneous sensors.}
\safe uses agreement among views of the same example to guide fusion. Extending this idea to sensors requires deciding which signals should agree. In neural recordings, disagreement can reflect region-specific activity~\cite{soroushmojdehi2026spire}, and relationships between regions can vary with behavior~\cite{asadi2026bace}. Possible ways to define comparison groups include learning functional representations of electrodes~\cite{javadzadeh2025functional} or grouping traffic sensors by similarity~\cite{woelker2025smallgraph}. Timing and task also matter: clinical measurements can be irregularly sampled~\cite{Hajisafi_2025}, while brain--language retrieval compares neural and linguistic representations at both word and sentence levels~\cite{asadi2026glancegloballocalalignmentneural}.

%% file: tables/tab_regimes_vitb.tex
\begin{tabular}{@{}lccccc|cc|cc@{}}
\toprule
 & \multicolumn{5}{c}{Wrong-object views, $m$ of 8} & \multicolumn{2}{c}{Damaged, $m$ of 8} &  &  \\
\cmidrule(lr){2-6}\cmidrule(lr){7-8}
Method & 1 & 2 & 3 & 4 & 5 & 6 & 8 & Clean & C \\
\midrule
\stdtta & 95.2 & 94.3 & 91.5 & \textbf{49.6} & 6.4 & 92.7 & 77.5 & 95.6 & 84.4 \\
Median logit & 95.4 & 95.5 & 95.4 & 8.3 & 0.1 & 78.8 & 67.3 & 95.5 & 83.6 \\
TPT-style sel. & 57.8 & 54.2 & 51.4 & 49.4 & \textbf{47.5} & 92.8 & 78.2 & 95.6 & 84.4 \\
MTA-style mode & 95.4 & 95.5 & 95.4 & 47.5 & 0.1 & 89.3 & 74.4 & 95.6 & 84.0 \\
Correction-only & 95.9 & 95.1 & 91.2 & 49.5 & 6.9 & 94.1 & 81.2 & 96.3 & 84.9 \\
\quad size-matched & 95.9 & 95.0 & 91.0 & 49.1 & 7.2 & \textbf{94.1} & \textbf{82.1} & 96.2 & \textbf{85.1} \\
Consensus-only & 95.7 & 95.8 & 95.0 & 48.2 & 1.1 & 93.1 & 80.1 & 95.7 & 84.1 \\
\safe & \textbf{96.4} & \textbf{96.4} & \textbf{95.9} & 48.6 & 0.4 & 93.9 & 78.7 & \textbf{96.3} & 84.6 \\
\midrule
$\Delta_{\mathrm{corr}}$ & $+$0.4 & $+$1.3 & $+$4.7 & $-$0.9 & $-$6.5 & $-$0.2 & $-$2.6 & $+$0.1 & $-$0.3 \\
{\scriptsize\quad$p$} & {\scriptsize 0.002} & {\scriptsize $<$.001} & {\scriptsize $<$.001} & {\scriptsize 0.30} & {\scriptsize $<$.001} & {\scriptsize 0.61} & {\scriptsize $<$.001} & {\scriptsize 0.74} & {\scriptsize 0.006} \\
$\Delta_{\mathrm{size}}$ & $+$0.5 & $+$1.4 & $+$4.9 & $-$0.5 & $-$6.8 & $-$0.2 & $-$3.4 & $+$0.1 & $-$0.5 \\
{\scriptsize\quad$p$} & {\scriptsize $<$.001} & {\scriptsize $<$.001} & {\scriptsize $<$.001} & {\scriptsize 0.58} & {\scriptsize $<$.001} & {\scriptsize 0.52} & {\scriptsize $<$.001} & {\scriptsize 0.34} & {\scriptsize $<$.001} \\
$\Delta_{\mathrm{cons}}$ & $+$0.6 & $+$0.6 & $+$0.9 & $+$0.4 & $-$0.7 & $+$0.8 & $-$1.4 & $+$0.6 & $+$0.5 \\
{\scriptsize\quad$p$} & {\scriptsize $<$.001} & {\scriptsize $<$.001} & {\scriptsize $<$.001} & {\scriptsize 0.59} & {\scriptsize $<$.001} & {\scriptsize 0.010} & {\scriptsize 0.003} & {\scriptsize $<$.001} & {\scriptsize $<$.001} \\
$\Delta_{\mathrm{Std}}$ & $+$1.1 & $+$2.0 & $+$4.4 & $-$1.0 & $-$6.0 & $+$1.3 & $+$1.2 & $+$0.7 & $+$0.3 \\
{\scriptsize\quad$p$} & {\scriptsize $<$.001} & {\scriptsize $<$.001} & {\scriptsize $<$.001} & {\scriptsize 0.22} & {\scriptsize $<$.001} & {\scriptsize $<$.001} & {\scriptsize 0.02} & {\scriptsize $<$.001} & {\scriptsize 0.05} \\
\bottomrule
\end{tabular}

%% file: tables/tab_viewdet_main.tex
\begin{tabular}{@{}llcccc@{}}
\toprule
 & & \multicolumn{3}{c}{AUROC for harmful views} & Readout weight on\\
\cmidrule(lr){3-5}
Backbone & Bundle & \safe readout & own confidence & agreement & harmful views (uniform) \\
\midrule
ResNet-50 & damaged 2/8 & \textbf{1.00} & 0.89 & 0.88 & 0.1\% (25.0\%) \\
 & damaged 4/8 & \textbf{1.00} & 0.89 & 0.87 & 0.6\% (50.0\%) \\
 & damaged 6/8 & \textbf{0.99} & 0.90 & 0.85 & 6.6\% (75.0\%) \\
 & wrong 1/8 & \textbf{0.98} & 0.50 & 0.93 & 0.8\% (12.5\%) \\
 & wrong 2/8 & \textbf{0.95} & 0.50 & 0.87 & 3.2\% (25.0\%) \\
 & wrong 3/8 & \textbf{0.93} & 0.50 & 0.78 & 7.5\% (37.5\%) \\
\midrule
ViT-B/16 & damaged 2/8 & \textbf{0.93} & 0.84 & 0.75 & 5.4\% (25.0\%) \\
 & damaged 4/8 & \textbf{0.88} & 0.85 & 0.73 & 20.5\% (50.0\%) \\
 & damaged 6/8 & 0.67 & \textbf{0.85} & 0.71 & 64.7\% (75.0\%) \\
 & wrong 1/8 & \textbf{0.98} & 0.50 & 0.98 & 0.6\% (12.5\%) \\
 & wrong 2/8 & \textbf{0.96} & 0.50 & 0.95 & 3.2\% (25.0\%) \\
 & wrong 3/8 & \textbf{0.93} & 0.50 & 0.89 & 7.6\% (37.5\%) \\
\bottomrule
\end{tabular}

%% file: tables/tab_calib_ts.tex

\begin{tabular}{@{}llccc@{\hspace{6pt}}ccc@{}}
\toprule
 & & \multicolumn{3}{c}{ECE (\%) $\downarrow$} & \multicolumn{3}{c}{NLL $\downarrow$}\\
\cmidrule(lr){3-5}\cmidrule(l){6-8}
Backbone & Test & \stdtta & \stdtta{} + TS & \safe & \stdtta & \stdtta{} + TS & \safe \\
\midrule
ResNet-50 ($T{=}0.52$) & clean & 18.9 & \textbf{1.5} & 6.8 & 0.48 & \textbf{0.25} & 0.27 \\
 & multi-crop & 34.1 & 13.2 & \textbf{7.4} & 0.85 & 0.52 & \textbf{0.31} \\
 & IN-100-C (sev. 3, 5) & 17.0 & 9.1 & \textbf{5.8} & 1.87 & 1.77 & \textbf{1.58} \\
 & Sketch & 9.7 & 17.3 & \textbf{5.7} & 2.32 & 2.47 & \textbf{2.25} \\
 & R & 13.8 & 12.1 & \textbf{3.9} & \textbf{2.21} & 2.27 & 2.22 \\
 & A & \textbf{10.7} & 24.7 & 10.8 & 2.93 & 3.12 & \textbf{2.51} \\
 & damaged 6/8 & 58.2 & 42.9 & \textbf{8.8} & 1.45 & 1.16 & \textbf{0.39} \\
 & wrong 3/8 & 36.0 & 34.3 & \textbf{7.7} & 0.95 & 0.72 & \textbf{0.32} \\
\midrule
ViT-B/16 ($T{=}0.50$) & clean & 5.4 & \textbf{1.5} & 3.5 & 0.20 & \textbf{0.17} & \textbf{0.17} \\
 & multi-crop & 14.2 & 5.8 & \textbf{3.3} & 0.36 & 0.28 & \textbf{0.20} \\
 & IN-100-C (sev. 3, 5) & 11.3 & \textbf{4.3} & 5.0 & 0.71 & 0.64 & \textbf{0.63} \\
 & Sketch & 5.0 & 12.0 & \textbf{3.8} & \textbf{1.27} & 1.45 & 1.29 \\
 & R & 5.2 & 10.5 & \textbf{1.9} & \textbf{1.32} & 1.54 & \textbf{1.32} \\
 & A & \textbf{7.5} & 17.6 & 8.3 & 1.47 & 1.76 & \textbf{1.33} \\
 & damaged 6/8 & 38.4 & 26.4 & \textbf{5.4} & 0.78 & 0.63 & \textbf{0.27} \\
 & wrong 3/8 & 36.8 & 35.5 & \textbf{3.9} & 0.67 & 0.64 & \textbf{0.20} \\
\midrule
ResNet-50, 1k ($T{=}0.60$) & clean & 41.7 & \textbf{2.2} & 11.5 & 1.42 & \textbf{0.78} & 0.85 \\
 & V2 & 35.7 & \textbf{6.3} & 7.6 & 1.90 & \textbf{1.36} & 1.38 \\
 & ImageNet-C (75) & 24.7 & 10.0 & \textbf{9.9} & 3.01 & 2.68 & \textbf{2.58} \\
 & Sketch & \textbf{7.9} & 25.9 & 8.0 & 4.28 & 4.65 & \textbf{4.03} \\
 & R & 13.1 & 12.0 & \textbf{2.2} & 3.11 & 3.08 & \textbf{2.90} \\
 & A & \textbf{9.3} & 34.5 & 22.0 & 3.79 & 4.15 & \textbf{3.72} \\
 & damaged 6/8 & 52.3 & 34.9 & \textbf{4.6} & 2.93 & 2.34 & \textbf{1.50} \\
 & wrong 3/8 & 34.6 & 24.3 & \textbf{8.8} & 2.36 & 1.83 & \textbf{1.55} \\
\midrule
ViT-B/16, 1k ($T{=}0.72$) & clean & 10.6 & 4.1 & \textbf{2.1} & 0.65 & 0.56 & \textbf{0.54} \\
 & V2 & 7.3 & 8.4 & \textbf{3.0} & 1.08 & 1.05 & \textbf{0.98} \\
 & ImageNet-C (75) & 14.7 & 7.1 & \textbf{5.6} & 1.44 & 1.30 & \textbf{1.25} \\
 & Sketch & \textbf{5.1} & 21.0 & 12.0 & 2.75 & 3.02 & \textbf{2.68} \\
 & R & 4.7 & 7.0 & \textbf{2.4} & 2.01 & 2.04 & \textbf{1.93} \\
 & A & \textbf{5.7} & 15.2 & 9.5 & 2.10 & 2.17 & \textbf{1.95} \\
 & damaged 6/8 & 38.4 & 26.3 & \textbf{1.7} & 1.83 & 1.68 & \textbf{1.05} \\
 & wrong 3/8 & 29.4 & 25.4 & \textbf{2.6} & 1.54 & 1.52 & \textbf{1.20} \\
\bottomrule
\end{tabular}

%% file: tables/tab_mixed.tex
\begin{tabular}{@{}lcccccccc@{}}
\toprule
 & \multicolumn{2}{c}{ResNet-50} & \multicolumn{2}{c}{ViT-B/16} & \multicolumn{2}{c}{R-50, 1000 cl.} & \multicolumn{2}{c}{ViT-B, 1000 cl.} \\
\cmidrule(lr){2-3}\cmidrule(lr){4-5}\cmidrule(lr){6-7}\cmidrule(lr){8-9}
Method & 3/8 & 4/8 & 3/8 & 4/8 & 3/8 & 4/8 & 3/8 & 4/8 \\
\midrule
\notta & 93.4 & \textbf{93.4} & 95.7 & \textbf{95.7} & 69.4 & \textbf{69.4} & 75.4 & \textbf{75.4} \\
\stdtta & 90.8 & 88.3 & 94.7 & 92.8 & 67.8 & 65.4 & 74.9 & 73.7 \\
Correction-only & 92.1 & 89.9 & 95.4 & 93.9 & 68.9 & 66.9 & \textbf{75.6} & 74.7 \\
Size-matched correction-only & 92.1 & 90.1 & -- & -- & -- & -- & -- & -- \\
Consensus-only & 93.5 & 91.7 & 95.7 & 94.3 & -- & -- & -- & -- \\
\safe & \textbf{94.0} & 92.3 & \textbf{96.2} & 94.6 & \textbf{69.8} & 68.8 & 75.6 & 74.2 \\
\bottomrule
\end{tabular}

%% file: tables/tab_policies_full.tex
\begin{tabular}{@{}lccccccc@{}}
\toprule
Test set &  & \multicolumn{2}{c}{Standard} & \multicolumn{2}{c}{Expanded} & \multicolumn{2}{c}{Multi-crop} \\
\cmidrule(lr){3-4}\cmidrule(lr){5-6}\cmidrule(lr){7-8}
 & \notta & Std & \safe & Std & \safe & Std & \safe \\
\midrule
\multicolumn{8}{@{}l}{\emph{ResNet-50}} \\
\quad IN-100 & 93.5 & 92.9 & \textbf{94.1} & 93.4 & \textbf{94.3} & 89.0 & \textbf{93.0} \\
\quad V2 & 86.4 & 87.4 & \textbf{87.8} & \textbf{87.2} & 86.7 & 83.2 & \textbf{86.0} \\
\quad Sketch & 49.5 & 50.1 & \textbf{50.8} & \textbf{51.1} & 51.0 & 40.0 & \textbf{44.1} \\
\quad R & 55.3 & \textbf{55.4} & \textbf{55.4} & \textbf{57.3} & 56.3 & 49.7 & \textbf{52.0} \\
\quad A & 31.8 & 33.2 & \textbf{40.6} & 33.4 & \textbf{36.8} & 33.2 & \textbf{41.0} \\
\midrule
\multicolumn{8}{@{}l}{\emph{ViT-B/16}} \\
\quad IN-100 & 95.7 & 95.6 & \textbf{96.3} & 95.9 & \textbf{96.2} & 93.7 & \textbf{95.4} \\
\quad V2 & 90.5 & \textbf{90.5} & 90.2 & 89.6 & \textbf{89.7} & 87.8 & \textbf{88.7} \\
\quad Sketch & 71.1 & \textbf{70.3} & 70.0 & \textbf{71.9} & 71.7 & 60.6 & \textbf{60.7} \\
\quad R & 70.8 & \textbf{71.7} & \textbf{71.7} & \textbf{72.4} & 70.6 & 64.8 & \textbf{65.0} \\
\quad A & 63.4 & 64.4 & \textbf{66.5} & 63.4 & \textbf{65.4} & 65.1 & \textbf{69.3} \\
\bottomrule
\end{tabular}

%% file: tables/tab_policies_in1k.tex
\begin{tabular}{@{}lccccccc@{}}
\toprule
Test set &  & \multicolumn{2}{c}{Standard} & \multicolumn{2}{c}{Expanded} & \multicolumn{2}{c}{Multi-crop} \\
\cmidrule(lr){3-4}\cmidrule(lr){5-6}\cmidrule(lr){7-8}
 & \notta & Std & \safe & Std & \safe & Std & \safe \\
\midrule
\multicolumn{8}{@{}l}{\emph{ResNet-50}} \\
\quad V2 & 69.4 & 69.4 & \textbf{70.0} & 69.4 & \textbf{70.1} & 64.1 & \textbf{69.0} \\
\quad Sketch & 29.6 & 29.0 & \textbf{31.1} & 30.1 & \textbf{32.3} & 20.5 & \textbf{28.2} \\
\quad R & 41.7 & 42.1 & \textbf{43.8} & 43.7 & \textbf{44.5} & 36.1 & \textbf{41.7} \\
\quad A & 16.5 & 16.3 & \textbf{18.7} & 15.4 & \textbf{17.1} & 20.5 & \textbf{20.8} \\
\midrule
\multicolumn{8}{@{}l}{\emph{ViT-B/16}} \\
\quad V2 & 75.4 & 75.6 & \textbf{76.3} & 75.4 & \textbf{76.0} & 72.4 & \textbf{75.8} \\
\quad Sketch & 46.5 & 46.0 & \textbf{47.7} & 47.5 & \textbf{48.2} & 37.4 & \textbf{46.0} \\
\quad R & 59.5 & 60.1 & \textbf{61.1} & 61.1 & \textbf{61.4} & 52.8 & \textbf{59.3} \\
\quad A & 50.7 & 51.7 & \textbf{55.0} & 51.0 & \textbf{51.7} & 51.8 & \textbf{56.3} \\
\bottomrule
\end{tabular}

%% file: tables/tab_box_k.tex

\begin{tabular}{@{}llcccccc@{}}
\toprule
 & & \multicolumn{6}{c}{crops that miss every box, $m$ of 8} \\
\cmidrule(lr){3-8}
Backbone & Method & 0 & 1 & 2 & 3 & 4 & 5 \\
\midrule
ResNet-50 & No-TTA & 77.5 & 77.5 & 77.5 & 77.5 & 77.5 & 77.5 \\
 & \stdtta & 76.7 & 76.4 & 75.5 & 74.2 & 72.6 & 67.8 \\
 & Median logit & 75.1 & 74.6 & 73.5 & 71.5 & 57.9 & 26.0 \\
 & MTA-style mode & 75.0 & 75.5 & 74.7 & 71.8 & 62.3 & 38.3 \\
 & TPT-style sel. & 73.9 & 71.7 & 70.1 & 68.5 & 66.7 & 65.0 \\
 & Soft Medoid (logits) & 74.5 & 74.5 & 74.4 & 73.5 & 66.8 & 43.4 \\
 & Anchored weights & 78.7 & 79.0 & 78.3 & 77.8 & 77.3 & 76.4 \\
 & Anchored + Soft Medoid & 76.2 & 76.5 & 76.6 & 76.3 & 74.3 & 65.1 \\
 & \safe & \textbf{79.6} & \textbf{79.6} & \textbf{79.1} & \textbf{78.7} & \textbf{78.2} & \textbf{77.6} \\
 & {\scriptsize $p$ vs \stdtta} & {\scriptsize $<$.001} & {\scriptsize $<$.001} & {\scriptsize $<$.001} & {\scriptsize $<$.001} & {\scriptsize $<$.001} & {\scriptsize $<$.001} \\
\midrule
ViT-B/16 & No-TTA & 83.3 & 83.3 & 83.3 & 83.3 & 83.3 & 83.3 \\
 & \stdtta & 84.3 & 84.2 & 83.6 & 82.4 & 80.7 & 74.7 \\
 & Median logit & 84.1 & 83.9 & 83.0 & 81.2 & 71.1 & 38.1 \\
 & MTA-style mode & 84.0 & 83.8 & 83.0 & 80.5 & 73.0 & 50.5 \\
 & TPT-style sel. & 84.0 & 82.3 & 81.3 & 80.7 & 80.0 & 78.7 \\
 & Soft Medoid (logits) & 83.2 & 83.1 & 83.2 & 81.7 & 76.6 & 52.8 \\
 & Anchored weights & \textbf{85.3} & 84.8 & 84.6 & 84.4 & 84.2 & 83.5 \\
 & Anchored + Soft Medoid & 84.3 & 84.2 & 84.6 & 83.8 & 83.4 & 80.8 \\
 & \safe & 85.2 & \textbf{85.1} & \textbf{84.9} & \textbf{84.6} & \textbf{84.3} & \textbf{84.1} \\
 & {\scriptsize $p$ vs \stdtta} & {\scriptsize 0.03} & {\scriptsize 0.03} & {\scriptsize 0.002} & {\scriptsize $<$.001} & {\scriptsize $<$.001} & {\scriptsize $<$.001} \\
\bottomrule
\end{tabular}

%% file: tables/tab_memo_budget.tex

\begin{tabular}{@{}llcccccccc@{}}
\toprule
Backbone & Method & GFLOPs & ms & Clean & C & Sk & R & A & V2 \\
\midrule
ResNet-50 & \notta & 8 & 0.4 & 94.7 & 65.1 & 50.2 & 58.1 & 31.8 & 86.5 \\
 & \stdtta, $K{=}8$ & 65 & 3.2 & 93.4 & 65.1 & 50.5 & 57.6 & 33.2 & 87.4 \\
 & \safe, $K{=}8$ & 65 & 3.8 & 94.4 & 67.9 & 51.6 & 57.1 & 40.6 & 87.8 \\
 & MEMO, 1 aug. & 32 & 26.1 & 94.0 & 67.2 & 53.3 & 59.7 & 37.4 & 87.0 \\
 & MEMO, 2 aug. & 57 & 26.1 & 94.6 & 68.6 & 53.1 & 61.0 & 37.9 & 86.6 \\
 & MEMO, 4 aug. & 105 & 26.1 & 94.8 & 68.9 & 53.6 & 61.9 & 38.5 & 86.9 \\
 & MEMO, 64 aug. & 1563 & 90.8 & 95.0 & 69.2 & 53.7 & 61.5 & 39.0 & 87.0 \\
\midrule
ViT-B/16 & \notta & 35 & 0.7 & 96.0 & 86.1 & 69.6 & 72.2 & 63.4 & 90.5 \\
 & \stdtta, $K{=}8$ & 281 & 4.9 & 95.7 & 86.9 & 68.6 & 72.1 & 64.4 & 90.5 \\
 & \safe, $K{=}8$ & 281 & 5.2 & 96.3 & 87.2 & 69.7 & 72.5 & 66.5 & 90.3 \\
 & MEMO, 1 aug. & 141 & 23.0 & 94.9 & 84.0 & 66.9 & 70.4 & 63.5 & 89.4 \\
 & MEMO, 2 aug. & 247 & 23.0 & 95.1 & 85.2 & 66.5 & 71.7 & 63.5 & 89.6 \\
 & MEMO, 4 aug. & 459 & 23.0 & 95.2 & 85.9 & 66.6 & 72.7 & 64.7 & 89.9 \\
 & MEMO, 32 aug. & 3423$^\dagger$ & 70.8$^\dagger$ & 95.3 & 86.7 & 67.3 & 72.8 & 65.9 & 90.2 \\
\bottomrule
\end{tabular}

%% file: tables/tab_learned.tex

\begin{tabular}{@{}lccccccc@{}}
\toprule
 & \multicolumn{5}{c}{Wrong-object views} & \multicolumn{2}{c}{Damaged views} \\
\cmidrule(lr){2-6}\cmidrule(l){7-8}
Method & 1/8 & 2/8 & 3/8 & 4/8 & 5/8 & 6/8 & 8/8 \\
\midrule
\multicolumn{8}{@{}l}{\emph{ResNet-50}} \\
\quad \notta & 93.5 & 93.5 & 93.5 & 93.5 & 93.5 & (93.5) & (93.5) \\
\quad \stdtta & 92.1 & 89.1 & 82.7 & 48.8 & 14.4 & 87.5 & 48.1 \\
\quad Median logit & 92.8 & 92.5 & 92.3 & 8.5 & 0.1 & 44.9 & 22.3 \\
\quad MTA-style mode & 93.0 & 92.9 & 92.8 & 47.9 & 0.1 & 76.1 & 36.4 \\
\quad AugTTA & 81.5 & 92.1 & 86.9 & 48.7 & 7.8 & 78.3 & 39.0 \\
\quad ClassTTA & 92.8 & 92.2 & 87.2 & 47.7 & 7.1 & 80.6 & 40.8 \\
\quad GPS & 83.0 & 89.0 & 80.9 & \textbf{49.8} & \textbf{15.6} & 86.7 & 47.2 \\
\quad SetAgg & 92.7 & 92.7 & 90.0 & 48.2 & 5.1 & 82.4 & 41.7 \\
\quad \safe & \textbf{94.2} & \textbf{94.0} & \textbf{93.4} & 47.6 & 0.5 & \textbf{92.2} & \textbf{57.8} \\
\midrule
\multicolumn{8}{@{}l}{\emph{ViT-B/16}} \\
\quad \notta & 95.7 & 95.7 & 95.7 & 95.7 & 95.7 & (95.7) & (95.7) \\
\quad \stdtta & 95.2 & 94.3 & 91.5 & 49.6 & 6.4 & 92.7 & 77.5 \\
\quad Median logit & 95.4 & 95.5 & 95.4 & 8.3 & 0.1 & 78.8 & 67.3 \\
\quad MTA-style mode & 95.4 & 95.5 & 95.4 & 47.5 & 0.1 & 89.3 & 74.4 \\
\quad AugTTA & 95.4 & 94.9 & 91.8 & 48.8 & 4.6 & 89.5 & 75.2 \\
\quad ClassTTA & 95.5 & 94.8 & 91.7 & 49.4 & 4.3 & 91.2 & 76.2 \\
\quad GPS & 89.4 & 94.4 & 90.8 & \textbf{50.2} & \textbf{6.9} & 92.3 & 77.1 \\
\quad SetAgg & 95.5 & 95.1 & 93.3 & 49.5 & 4.5 & 92.7 & 76.6 \\
\quad \safe & \textbf{96.4} & \textbf{96.4} & \textbf{95.9} & 48.6 & 0.4 & \textbf{93.9} & \textbf{78.7} \\
\bottomrule
\end{tabular}

%% file: tables/tab_cx.tex

\begin{tabular}{@{}lccccc@{}}
\toprule
Method & Speckle & Gauss.\ blur & Spatter & Saturate & Mean \\
\midrule
\multicolumn{6}{@{}l}{\emph{ResNet-50}} \\
\quad \notta & 40.5 & 35.6 & 48.9 & 70.4 & 48.8 \\
\quad \stdtta & 41.1 & 33.9 & 47.7 & 69.9 & 48.1 \\
\quad \safe & 40.1 & 34.8 & 49.8 & 73.3 & 49.5 \\
\quad Same data: head fine-tuned, \stdtta & 42.6 & 35.0 & 48.8 & 70.9 & 49.3 \\
\quad Same data: last stage and head fine-tuned, \stdtta & 44.4 & 36.2 & 50.6 & 72.2 & 50.9 \\
\quad TENT (one view) & 44.7 & 29.0 & 58.1 & 74.0 & 51.5 \\
\midrule
\multicolumn{6}{@{}l}{\emph{ViT-B/16}} \\
\quad \notta & 72.7 & 58.9 & 74.8 & 79.3 & 71.4 \\
\quad \stdtta & 73.0 & 59.6 & 76.3 & 80.2 & 72.3 \\
\quad \safe & 74.6 & 59.2 & 78.2 & 81.6 & 73.4 \\
\quad Same data: head fine-tuned, \stdtta & 73.9 & 61.7 & 77.9 & 81.5 & 73.8 \\
\quad TENT (one view) & 72.8 & 59.6 & 74.7 & 79.3 & 71.6 \\
\bottomrule
\end{tabular}

%% file: tables/tab_anchor_main.tex

\begin{tabular}{@{}l@{}}
\begin{tabular}{@{}llcccccccc@{}}
\toprule
\multicolumn{10}{@{}l}{\emph{ImageNet-100 track}} \\
Backbone & Method & Std & Exp & C & Sk & R & A & V2 & MC \\
\midrule
ResNet-50 & \notta & 93.5 & 93.5 & 69.2 & 49.5 & 55.3 & 31.8 & 86.4 & 93.5 \\
 & \stdtta & 92.9 & 93.4 & 70.2 & 50.1 & \textbf{55.4} & 33.2 & 87.4 & 89.0 \\
 & Anchored vote & 93.4 & 93.4 & 69.1 & 49.5 & \textbf{55.4} & 31.9 & 86.5 & \textbf{93.4} \\
 & Anchored weights & 93.0 & 93.4 & 70.3 & 50.3 & 55.3 & 33.1 & \textbf{87.8} & 91.6 \\
 & Soft Medoid (logits) & 92.9 & 93.3 & 69.6 & 49.9 & 55.0 & 32.8 & 87.1 & 86.6 \\
 & Anchored + Soft Medoid & 92.9 & 93.3 & 69.7 & 50.0 & 55.2 & 32.8 & 87.2 & 88.9 \\
 & \safe & \textbf{94.1} & \textbf{94.3} & \textbf{71.8} & \textbf{50.8} & \textbf{55.4} & \textbf{40.6} & \textbf{87.8} & 93.0 \\
\midrule
ViT-B/16 & \notta & 95.7 & 95.7 & 87.4 & 71.1 & 70.8 & 63.4 & 90.5 & 95.7 \\
 & \stdtta & 95.6 & 95.9 & 88.1 & 70.3 & 71.7 & 64.4 & 90.5 & 93.7 \\
 & Anchored vote & 95.7 & 95.7 & 87.4 & \textbf{71.1} & 70.8 & 63.4 & 90.5 & \textbf{95.7} \\
 & Anchored weights & 95.7 & 95.8 & 88.2 & 71.0 & \textbf{71.9} & 64.9 & \textbf{90.6} & 94.8 \\
 & Soft Medoid (logits) & 95.6 & 95.7 & 87.7 & 69.4 & 71.4 & 63.7 & 89.9 & 92.9 \\
 & Anchored + Soft Medoid & 95.6 & 95.8 & 87.9 & 70.0 & 71.6 & 63.1 & 89.9 & 94.3 \\
 & \safe & \textbf{96.3} & \textbf{96.2} & \textbf{88.5} & 70.0 & 71.7 & \textbf{66.5} & 90.2 & 95.4 \\
\bottomrule
\end{tabular}
\\[6pt]
\begin{tabular}{@{}llccccccc@{}}
\toprule
\multicolumn{9}{@{}l}{\emph{1000 classes}} \\
Backbone & Method & Val & C & Sk & R & A & V2 & MC \\
\midrule
ResNet-50 & \notta & 80.2 & 48.2 & 29.6 & 41.7 & 16.5 & 69.4 & 69.4 \\
 & \stdtta & 80.3 & 48.6 & 29.0 & 42.1 & 16.3 & 69.4 & 64.1 \\
 & Anchored vote & 80.3 & 48.2 & 29.6 & 41.7 & 16.4 & 69.4 & \textbf{69.4} \\
 & Anchored weights & 80.4 & 48.7 & 29.1 & 42.1 & 16.6 & 69.5 & 67.7 \\
 & Soft Medoid (logits) & 80.1 & 48.0 & 29.0 & 41.7 & 16.1 & 68.9 & 61.3 \\
 & Anchored + Soft Medoid & 80.2 & 48.2 & 29.1 & 41.8 & 16.2 & 69.0 & 64.0 \\
 & \safe & \textbf{81.1} & \textbf{50.3} & \textbf{31.1} & \textbf{43.8} & \textbf{18.7} & \textbf{70.0} & 69.0 \\
\midrule
ViT-B/16 & \notta & 84.9 & 69.5 & 46.5 & 59.5 & 50.7 & 75.4 & 75.4 \\
 & \stdtta & 85.1 & 70.4 & 46.0 & 60.1 & 51.7 & 75.6 & 72.4 \\
 & Anchored vote & 84.9 & 69.4 & 46.5 & 59.5 & 50.7 & 75.3 & 75.3 \\
 & Anchored weights & 85.2 & 70.7 & 46.6 & 60.3 & 52.2 & 75.7 & 75.2 \\
 & Soft Medoid (logits) & 84.9 & 70.0 & 46.0 & 59.7 & 50.7 & 75.3 & 70.7 \\
 & Anchored + Soft Medoid & 85.0 & 70.3 & 46.1 & 59.9 & 51.4 & 75.5 & 73.6 \\
 & \safe & \textbf{85.5} & \textbf{71.7} & \textbf{47.7} & \textbf{61.1} & \textbf{55.0} & \textbf{76.3} & \textbf{75.8} \\
\bottomrule
\end{tabular}
\end{tabular}

%% file: tables/tab_paths1k.tex

\begin{tabular}{@{}lccccccccc@{}}
\toprule
Mixer & Val & C$_{30}$ & R & A & Sk & V2 & 6/8 dam. & 3/8 wr. & Video \\
\midrule
\multicolumn{10}{@{}l}{\emph{ResNet-50}} \\
\quad \stdtta & 80.3 & 38.7 & 42.1 & 16.3 & 29.0 & 69.4 & 64.5 & 57.7 & 64.1 \\
\quad Correction only & 80.6 & 40.4 & 43.4 & 18.2 & 30.5 & 70.1 & 67.8 & 60.4 & 68.2 \\
\quad Consensus only & 80.3 & 39.8 & 42.3 & 16.3 & 29.2 & 69.5 & 60.5 & 62.4 & 64.7 \\
\quad \safe (both) & 81.1 & 40.3 & 43.8 & 18.7 & 31.1 & 70.0 & 67.7 & 67.6 & 71.0 \\
\midrule
\multicolumn{10}{@{}l}{\emph{ViT-B/16}} \\
\quad \stdtta & 85.1 & 64.8 & 60.1 & 51.7 & 46.0 & 75.6 & 71.7 & 69.5 & 78.5 \\
\quad Correction only & 85.4 & 67.3 & 61.2 & 54.5 & 47.7 & 76.2 & 73.2 & 70.2 & 80.4 \\
\quad Consensus only & 85.3 & 65.5 & 60.0 & 52.0 & 46.8 & 75.8 & 72.0 & 55.5 & 79.0 \\
\quad \safe (both) & 85.5 & 66.2 & 61.1 & 55.0 & 47.7 & 76.3 & 74.8 & 71.7 & 81.0 \\
\bottomrule
\end{tabular}

%% file: tables/tab_controls.tex

\begin{tabular}{@{}lcccccccc@{}}
\toprule
Method & Val & C$_{30}$ & R & A & Sk & V2 & 6/8 dam. & 3/8 wr. \\
\midrule
\multicolumn{9}{@{}l}{\emph{ResNet-50}} \\
\quad \notta & 80.2 & 38.3 & 41.7 & 16.5 & 29.6 & 69.4 & (69.4) & (69.4) \\
\quad \stdtta & 80.3 & 38.7 & 42.1 & 16.3 & 29.0 & 69.4 & 64.5 & 57.7 \\
\quad \safe & 81.1 & 40.3 & 43.8 & 18.7 & 31.1 & 70.0 & 67.7 & 67.6 \\
\quad \safe mixers on one view ($K{=}1$) & 78.3 & 33.8 & 34.7 & 11.1 & 25.5 & 65.9 & -- & -- \\
\quad Same data: head fine-tuned, \notta & 80.8 & 39.3 & 41.5 & 15.4 & 29.8 & 69.4 & 69.4 & 69.4 \\
\quad Same data: head fine-tuned, \stdtta & 80.8 & 40.0 & 41.8 & 15.6 & 29.3 & 69.4 & 65.9 & 59.5 \\
\quad Same data: last stage and head fine-tuned, \notta & 80.2 & 40.8 & 42.0 & 16.6 & 29.9 & 68.1 & 68.1 & 68.1 \\
\quad Same data: last stage and head fine-tuned, \stdtta & 80.3 & 41.9 & 42.6 & 16.8 & 29.9 & 68.1 & 65.1 & 59.2 \\
\quad Same data: head fine-tuned + learned aggregator (best per column) & 81.1 & 40.6 & 42.3 & 16.1 & 30.0 & 70.1 & 65.8 & 67.6 \\
\quad Same data: feature-level Set Transformer & 80.4 & 39.1 & 41.6 & 15.9 & 28.9 & 69.3 & 59.8 & 67.0 \\
\quad BN adaptation, \notta & 79.1 & 46.4 & 44.5 & 12.2 & 29.4 & 67.8 & -- & -- \\
\quad BN adaptation, \stdtta & 79.1 & 47.2 & 44.9 & 15.8 & 29.4 & 68.1 & -- & -- \\
\quad BN adaptation + \safe & 79.9 & 46.6 & 45.6 & 16.0 & 30.8 & 68.3 & -- & -- \\
\quad Single-image BN calibration, \notta & 78.0 & 41.3 & 43.8 & 17.1 & 31.0 & 67.0 & -- & -- \\
\quad Single-image BN calibration, \stdtta & 78.4 & 41.2 & 44.6 & 19.3 & 31.1 & 66.9 & -- & -- \\
\quad Single-image BN calibration + \safe & 78.4 & 40.2 & 45.1 & 20.0 & 31.7 & 66.6 & -- & -- \\
\quad LAME (one view) & 80.2 & 37.5 & 41.1 & 16.5 & 28.8 & 69.2 & -- & -- \\
\quad T3A (one view) & 79.7 & 37.8 & 38.6 & 14.4 & 29.2 & 69.3 & -- & -- \\
\quad TENT (one view) & 79.3 & 46.5 & 44.6 & 12.2 & 28.8 & 67.9 & -- & -- \\
\midrule
\multicolumn{9}{@{}l}{\emph{ViT-B/16}} \\
\quad \notta & 84.9 & 63.7 & 59.5 & 50.7 & 46.5 & 75.4 & (75.4) & (75.4) \\
\quad \stdtta & 85.1 & 64.8 & 60.1 & 51.7 & 46.0 & 75.6 & 71.7 & 69.5 \\
\quad \safe & 85.5 & 66.2 & 61.1 & 55.0 & 47.7 & 76.3 & 74.8 & 71.7 \\
\quad \safe mixers on one view ($K{=}1$) & 84.9 & 63.9 & 58.7 & 50.2 & 46.5 & 75.3 & -- & -- \\
\quad Same data: head fine-tuned, \notta & 85.4 & 66.1 & 59.8 & 50.9 & 47.3 & 75.1 & 75.1 & 75.1 \\
\quad Same data: head fine-tuned, \stdtta & 85.5 & 67.4 & 60.6 & 51.9 & 47.2 & 75.5 & 72.2 & 70.2 \\
\quad Same data: head fine-tuned + learned aggregator (best per column) & 85.7 & 67.7 & 60.8 & 52.5 & 47.6 & 75.5 & 72.0 & 74.4 \\
\quad Same data: feature-level Set Transformer & 85.1 & 65.7 & 59.5 & 50.5 & 46.5 & 75.6 & 68.6 & 72.9 \\
\quad SRT, official alignment, fused at block 9$^{\S}$ & 85.0 & 65.2 & 59.9 & 51.5 & 46.9 & 75.2 & -- & -- \\
\quad SRT, official alignment, fused at the last block$^{\S}$ & 85.1 & 65.0 & 60.0 & 51.2 & 46.6 & 75.5 & -- & -- \\
\quad LAME (one view) & 84.8 & 62.6 & 59.0 & 49.8 & 45.9 & 75.1 & -- & -- \\
\quad T3A (one view) & 84.8 & 63.4 & 57.2 & 51.4 & 46.8 & 75.4 & -- & -- \\
\quad TENT (one view) & 84.7 & 64.2 & 61.2 & 51.7 & 46.8 & 75.4 & -- & -- \\
\bottomrule
\end{tabular}

%% file: tables/tab_anchor.tex

\begin{tabular}{@{}llccccc@{}}
\toprule
Backbone & Bundle & Identity view alone & \stdtta & Anchored vote & Anchored weights & \safe \\
\midrule
ResNet-50 & 1/8 wr., identity view clean & 93.4 & 92.0 & 93.4 & 92.9 & 94.1 \\
 & 1/8 wr., any view harmed & 81.3 & 92.1 & 81.3 & 81.6 & 94.2 \\
 & 3/8 wr., identity view clean & 93.1 & 83.1 & 93.1 & 92.8 & 93.8 \\
 & 3/8 wr., any view harmed & 58.5 & 82.7 & 58.5 & 58.9 & 93.4 \\
 & 4/8 wr., identity view clean & 93.0 & 49.1 & 93.0 & 92.8 & 48.5 \\
 & 4/8 wr., any view harmed & 47.3 & 48.8 & 47.3 & 47.7 & 47.6 \\
 & 5/8 wr., identity view clean & 93.0 & 14.5 & 93.0 & 92.2 & 0.4 \\
 & 5/8 wr., any view harmed & 35.4 & 14.4 & 35.4 & 35.6 & 0.5 \\
 & 6/8 dam., identity view clean & 92.7 & 88.1 & 92.7 & 92.1 & 92.2 \\
 & 6/8 dam., any view harmed & 40.9 & 87.5 & 40.9 & 59.2 & 92.2 \\
\midrule
ViT-B/16 & 1/8 wr., identity view clean & 95.7 & 95.3 & 95.7 & 95.7 & 96.4 \\
 & 1/8 wr., any view harmed & 83.4 & 95.2 & 83.4 & 83.4 & 96.4 \\
 & 3/8 wr., identity view clean & 95.8 & 91.5 & 95.8 & 95.7 & 96.0 \\
 & 3/8 wr., any view harmed & 60.2 & 91.5 & 60.2 & 60.2 & 95.9 \\
 & 4/8 wr., identity view clean & 96.0 & 50.4 & 96.0 & 95.9 & 48.1 \\
 & 4/8 wr., any view harmed & 48.8 & 49.6 & 48.8 & 48.8 & 48.6 \\
 & 5/8 wr., identity view clean & 95.8 & 6.1 & 95.8 & 95.7 & 0.3 \\
 & 5/8 wr., any view harmed & 36.5 & 6.4 & 36.5 & 36.5 & 0.4 \\
 & 6/8 dam., identity view clean & 95.4 & 92.3 & 95.4 & 94.9 & 93.7 \\
 & 6/8 dam., any view harmed & 64.1 & 92.7 & 64.1 & 71.2 & 93.9 \\
\bottomrule
\end{tabular}

%% file: tables/tab_donormask_k.tex

\begin{tabular}{@{}llccccc@{}}
\toprule
Backbone & Model & Clean & 2/8 wr. & 3/8 wr. & 6/8 dam. & 8/8 dam. \\
\midrule
ResNet-50 & \stdtta & 79.2 & 75.9 & 67.0 & 74.6 & 36.3 \\
 & per-view loss kept & 80.1 & 78.8 & 76.5 & 78.0 & 39.4 \\
 & masked (\safe) & 80.1 & 79.1 & 76.6 & 77.9 & 38.2 \\
\midrule
ViT-B/16 & \stdtta & 84.1 & 83.6 & 78.6 & 81.1 & 61.2 \\
 & per-view loss kept & 84.3 & 81.8 & 74.1 & 82.2 & 64.6 \\
 & masked (\safe) & 84.6 & 83.5 & 79.7 & 83.3 & 64.3 \\
\bottomrule
\end{tabular}

%% file: tables/tab_theory_beta0.tex

\begin{tabular}{@{}llcccccccc@{}}
\toprule
 & & \multicolumn{2}{c}{mixer 1} & \multicolumn{2}{c}{mixer 2} & \multicolumn{2}{c}{mixer 3} & \multicolumn{2}{c}{mixer 4} \\
\cmidrule(lr){3-4}\cmidrule(lr){5-6}\cmidrule(lr){7-8}\cmidrule(lr){9-10}
Backbone & Bundle & prior & $\beta{=}0$ & prior & $\beta{=}0$ & prior & $\beta{=}0$ & prior & $\beta{=}0$ \\
\midrule
ResNet-50 & wrong-object 1/8 & 0.135 & 0.414 & 0.307 & 0.427 & 0.255 & 0.376 & $<$0.001 & 0.010 \\
 & wrong-object 2/8 & 0.288 & 0.456 & 0.397 & 0.468 & 0.378 & 0.436 & 0.001 & 0.017 \\
 & wrong-object 3/8 & 0.410 & 0.480 & 0.462 & 0.488 & 0.444 & 0.477 & 0.007 & 0.032 \\
 & damaged 2/8 & 0.647 & 0.607 & 0.906 & 0.005 & 0.016 & 0.007 & $<$0.001 & 0.002 \\
 & damaged 3/8 & 0.912 & 0.661 & 0.990 & 0.006 & 0.046 & 0.012 & 0.001 & 0.004 \\
\midrule
ViT-B/16 & wrong-object 1/8 & $<$0.001 & 0.150 & $<$0.001 & 0.208 & 0.002 & 0.373 & $<$0.001 & 0.005 \\
 & wrong-object 2/8 & 0.004 & 0.276 & 0.001 & 0.318 & 0.069 & 0.450 & $<$0.001 & 0.007 \\
 & wrong-object 3/8 & 0.137 & 0.393 & 0.062 & 0.406 & 0.259 & 0.475 & 0.006 & 0.014 \\
 & damaged 2/8 & 0.008 & 0.149 & 0.013 & 0.087 & $<$0.001 & 0.513 & $<$0.001 & 0.035 \\
 & damaged 3/8 & 0.221 & 0.230 & 0.141 & 0.142 & 0.001 & 0.536 & 0.001 & 0.060 \\
\bottomrule
\end{tabular}

%% file: tables/tab_theory.tex

\begin{tabular}{@{}llccccc@{}}
\toprule
Backbone & Bundle & $A$ & $w_o/w_i$ & $\alpha_o/\alpha_i$ & outlier share $\sum_o\alpha_o$ & bound of \cref{eq:prop2} \\
\midrule
ResNet-50 & wrong-object 1/8 & 4.03 & $1.3{\cdot}10^{-6}$ & $1.8{\cdot}10^{-10}$ & $5.5{\cdot}10^{-12}$ & $4.9{\cdot}10^{-5}$ \\
 & wrong-object 2/8 & 4.05 & $1.3{\cdot}10^{-3}$ & $3.8{\cdot}10^{-6}$ & $3.8{\cdot}10^{-7}$ & 0.75 \\
 & wrong-object 3/8 & 3.86 & $7.0{\cdot}10^{-2}$ & $1.6{\cdot}10^{-3}$ & $3.1{\cdot}10^{-4}$ & 1.00 \\
 & damaged 2/8 & 5.17 & $2.7{\cdot}10^{-3}$ & $6.3{\cdot}10^{-7}$ & $5.6{\cdot}10^{-8}$ & 1.00 \\
 & damaged 3/8 & 5.16 & $5.1{\cdot}10^{-2}$ & $9.5{\cdot}10^{-5}$ & $1.1{\cdot}10^{-5}$ & 1.00 \\
\midrule
ViT-B/16 & wrong-object 1/8 & 27.50 & $3.4{\cdot}10^{-8}$ & $3.8{\cdot}10^{-18}$ & $4.2{\cdot}10^{-20}$ & 1.00 \\
 & wrong-object 2/8 & 27.38 & $3.3{\cdot}10^{-4}$ & $2.4{\cdot}10^{-12}$ & $5.0{\cdot}10^{-14}$ & 1.00 \\
 & wrong-object 3/8 & 26.88 & $4.3{\cdot}10^{-2}$ & $4.4{\cdot}10^{-9}$ & $2.4{\cdot}10^{-10}$ & 1.00 \\
 & damaged 2/8 & 27.31 & $1.8{\cdot}10^{-3}$ & $3.0{\cdot}10^{-10}$ & $4.7{\cdot}10^{-12}$ & 1.00 \\
 & damaged 3/8 & 27.00 & $7.5{\cdot}10^{-2}$ & $1.5{\cdot}10^{-6}$ & $5.3{\cdot}10^{-8}$ & 1.00 \\
\bottomrule
\end{tabular}

%% file: tables/tab_clip8.tex

\begin{tabular}{@{}lcccccccc@{}}
\toprule
Method & Val & C$_{30}$ & R & A & Sk & V2 & 6/8 dam. & 3/8 wr. \\
\midrule
CLIP, whole image & 66.6 & 35.6 & 72.7 & 49.1 & 47.0 & 60.4 & (60.4) & (60.4) \\
\stdtta & 66.8 & 35.3 & 72.6 & 49.0 & 46.7 & 60.9 & 56.7 & 52.3 \\
Best training-free rule & 67.1 & 36.3 & 73.6 & 50.8 & 47.4 & 61.2 & 58.4 & 60.5 \\
Same data: head fine-tuned, \stdtta & 74.3 & 41.9 & 73.2 & 49.3 & 48.4 & 65.1 & 62.8 & 56.7 \\
\safe & 70.9 & 40.8 & 75.7 & 51.7 & 50.0 & 64.3 & 62.0 & 59.9 \\
{\scriptsize\quad$p$ vs best other} & {\scriptsize $<$.001} & {\scriptsize $<$.001} & {\scriptsize $<$.001} & {\scriptsize 0.02} & {\scriptsize $<$.001} & {\scriptsize 0.01} & {\scriptsize 0.01} & {\scriptsize 0.08} \\
\bottomrule
\end{tabular}

%% file: tables/tab_clip.tex

\begin{tabular}{@{}lcccccc@{}}
\toprule
Method & ImageNet & A & V2 & R & Sketch & OOD mean \\
\midrule
CLIP, whole image & 66.7 & 49.5 & 60.5 & 72.9 & 47.5 & 57.6 \\
\stdtta (64 views) & 66.4 & 50.1 & 59.8 & 69.7 & 44.1 & 55.9 \\
TPT~\cite{shu2022test} & 68.2 & 52.3 & 61.2 & 74.1 & 47.2 & 58.7 \\
ZERO~\cite{farina2024frustratingly} & 67.0 & 52.9 & 60.7 & 72.0 & 45.2 & 57.7 \\
MTA~\cite{zanella2024testtime} & 67.9 & 52.4 & 61.3 & 73.4 & 47.6 & 58.7 \\
TDA~\cite{karmanov2024efficient} & 66.7 & 53.7 & 59.6 & 72.2 & 44.9 & 57.6 \\
Same data: head fine-tuned, whole image & 74.3 & 49.5 & 64.3 & 73.2 & \textbf{49.5} & 59.1 \\
Same data: head fine-tuned, \stdtta & 74.2 & 50.9 & 63.8 & 70.5 & 46.2 & 57.9 \\
Same data: head fine-tuned, MTA & \textbf{75.3} & 53.2 & \textbf{65.4} & 74.3 & 49.4 & \textbf{60.6} \\
Same data: head fine-tuned, ZERO & 74.8 & \textbf{53.7} & 64.1 & 72.7 & 47.5 & 59.5 \\
\midrule
\safe (ours) & 71.2 & 52.1 & 63.0 & \textbf{74.4} & 48.8 & 59.6 \\
\safe + ZERO vote & 71.7 & 52.3 & 63.3 & 74.3 & 48.5 & 59.6 \\
$\Delta$ to best other row & $-$4.1 & $-$1.6 & $-$2.3 & $+$0.1 & $-$0.7 & -- \\
{\scriptsize\quad$p$ (McNemar)} & {\scriptsize $<$.001} & {\scriptsize 0.001} & {\scriptsize $<$.001} & {\scriptsize 0.88} & {\scriptsize 0.18} & -- \\
\bottomrule
\end{tabular}

%% file: tables/tab_onft.tex

\begin{tabular}{@{}lcccccccc@{}}
\toprule
Method & Val & C$_{30}$ & R & A & Sk & V2 & 6/8 dam. & 3/8 wr. \\
\midrule
\multicolumn{9}{@{}l}{\emph{ResNet-50, 1000 classes}} \\
\quad Fine-tuned (same data), \stdtta & 80.8 & 40.0 & 41.8 & 15.6 & 29.3 & 69.4 & 65.9 & 59.5 \\
\quad \safe on the frozen backbone & 81.1 & 40.3 & 43.8 & 18.7 & 31.1 & 70.0 & 67.7 & 67.6 \\
\quad \safe on the fine-tuned backbone & 81.1 & 40.1 & 43.4 & 17.6 & 30.5 & 69.9 & 66.7 & 68.1 \\
\multicolumn{9}{@{}l}{\emph{ResNet-50, last stage, 1000 classes}} \\
\quad Fine-tuned (same data), \stdtta & 80.3 & 41.9 & 42.6 & 16.8 & 29.9 & 68.1 & 65.1 & 59.2 \\
\quad \safe on the frozen backbone & 81.1 & 40.3 & 43.8 & 18.7 & 31.1 & 70.0 & 67.7 & 67.6 \\
\quad \safe on the fine-tuned backbone & 80.0 & 40.8 & 42.5 & 17.5 & 30.5 & 68.1 & 66.6 & 66.9 \\
\multicolumn{9}{@{}l}{\emph{ViT-B/16, 1000 classes}} \\
\quad Fine-tuned (same data), \stdtta & 85.5 & 67.4 & 60.6 & 51.9 & 47.2 & 75.5 & 72.2 & 70.2 \\
\quad \safe on the frozen backbone & 85.5 & 66.2 & 61.1 & 55.0 & 47.7 & 76.3 & 74.8 & 71.7 \\
\quad \safe on the fine-tuned backbone & 85.7 & 67.1 & 61.0 & 53.5 & 47.6 & 75.5 & 73.4 & 70.8 \\
\multicolumn{9}{@{}l}{\emph{CLIP ViT-B/16, 1000 classes}} \\
\quad Fine-tuned (same data), \stdtta & 74.3 & 41.9 & 73.3 & 49.3 & 48.4 & 65.1 & 62.8 & 56.7 \\
\quad \safe on the frozen backbone & 70.9 & 40.8 & 75.7 & 51.7 & 50.0 & 64.3 & 62.0 & 59.9 \\
\quad \safe on the fine-tuned backbone & 74.8 & 43.5 & 74.0 & 50.1 & 49.3 & 65.8 & 63.6 & 62.8 \\
\multicolumn{9}{@{}l}{\emph{ResNet-50, ImageNet-100 track (Val: IN-100 val)}} \\
\quad Fine-tuned (same data), \stdtta & 93.2 & 61.5 & 55.5 & 35.0 & 50.6 & 86.8 & 90.4 & 85.5 \\
\quad \safe on the frozen backbone & 94.1 & 62.2 & 55.4 & 40.6 & 50.8 & 87.8 & 92.2 & 93.4 \\
\quad \safe on the fine-tuned backbone & 94.0 & 62.6 & 54.8 & 40.6 & 51.0 & 87.0 & 89.6 & 93.3 \\
\multicolumn{9}{@{}l}{\emph{ViT-B/16, ImageNet-100 track (Val: IN-100 val)}} \\
\quad Fine-tuned (same data), \stdtta & 95.9 & 84.7 & 72.7 & 66.0 & 72.3 & 90.2 & 93.9 & 92.4 \\
\quad \safe on the frozen backbone & 96.3 & 84.6 & 71.7 & 66.5 & 70.0 & 90.2 & 93.9 & 95.9 \\
\quad \safe on the fine-tuned backbone & 96.2 & 84.9 & 72.8 & 69.6 & 70.9 & 90.3 & 94.6 & 95.9 \\
\bottomrule
\end{tabular}

%% file: tables/tab_reselect_test.tex

\begin{tabular}{@{}lcccccccccc@{}}
\toprule
 & Clean & C$_{30}$ & Sk & R & A & V2 & MC & 6/8 dam. & 8/8 dam. & 3/8 wr. \\
\midrule
\multicolumn{11}{@{}l}{\emph{ResNet-50}} \\
\quad \stdtta & 92.8 & 60.3 & 50.0 & 55.4 & 33.2 & 87.4 & 89.0 & 87.5 & 48.1 & 82.7 \\
\quad \safe, final recipe & 94.1 & 62.2 & 50.8 & 55.4 & 40.6 & 87.8 & 93.0 & 92.2 & 57.8 & 93.4 \\
\quad \safe, recipe chosen on validation only & 93.9 & 60.9 & 50.0 & 54.2 & 37.9 & 86.6 & 93.2 & 93.0 & 60.4 & 93.3 \\
\midrule
\multicolumn{11}{@{}l}{\emph{ViT-B/16}} \\
\quad \stdtta & 95.6 & 84.3 & 70.3 & 71.8 & 64.4 & 90.5 & 93.7 & 92.7 & 77.5 & 91.5 \\
\quad \safe, final recipe & 96.3 & 84.6 & 70.0 & 71.7 & 66.5 & 90.2 & 95.4 & 93.9 & 78.7 & 95.9 \\
\quad \safe, recipe chosen on validation only & 96.4 & 85.3 & 70.4 & 72.0 & 66.0 & 90.3 & 95.8 & 94.2 & 83.8 & 95.7 \\
\bottomrule
\end{tabular}

%% file: tables/tab_val1k.tex

\begin{tabular}{@{}lcccccccc@{}}
\toprule
Method & Val & C$_{30}$ & R & A & Sk & V2 & 6/8 dam. & 3/8 wr. \\
\midrule
\multicolumn{9}{@{}l}{\emph{ResNet-50}} \\
\quad \notta (whole image) & 80.2 & 38.3 & 41.7 & 16.5 & 29.6 & 69.4 & 69.4 & 69.4 \\
\quad \stdtta, $K{=}8$ & 80.3 & 38.7 & 42.1 & 16.3 & 29.0 & 69.4 & 64.5 & 57.7 \\
\quad \stdtta, $K{=}10$ (latency of \safe) & 80.2 & 38.1 & 41.9 & 17.7 & 28.5 & 69.2 & -- & -- \\
\quad \safe, final recipe & 81.1 & 40.3 & 43.8 & 18.7 & 31.1 & 70.0 & 67.7 & 67.6 \\
\quad \safe, recipe chosen on validation only & 81.2 & 40.7 & 43.4 & 18.5 & 30.7 & 70.2 & 67.4 & 67.6 \\
\midrule
\multicolumn{9}{@{}l}{\emph{ViT-B/16}} \\
\quad \notta (whole image) & 84.9 & 63.7 & 59.5 & 50.7 & 46.5 & 75.4 & 75.4 & 75.4 \\
\quad \stdtta, $K{=}8$ & 85.1 & 64.8 & 60.1 & 51.7 & 46.0 & 75.6 & 71.7 & 69.5 \\
\quad \stdtta, $K{=}9$ (latency of \safe) & 85.0 & 64.7 & 60.0 & 52.1 & 46.1 & 75.6 & -- & -- \\
\quad \safe, final recipe & 85.5 & 66.2 & 61.1 & 55.0 & 47.7 & 76.3 & 74.8 & 71.7 \\
\quad \safe, recipe chosen on validation only & 85.5 & 67.0 & 60.9 & 54.1 & 46.8 & 76.3 & 73.9 & 71.2 \\
\bottomrule
\end{tabular}

%% file: tables/tab_insertion.tex
\begin{tabular}{@{}llllcrrr@{}}
\toprule
Backbone & timm weights & Summary & Mixers after & Widths $d$ & Mixer params & Backbone params & Overhead \\
\midrule
ResNet-18 & \texttt{resnet18.tv\_in1k} & mean & \texttt{layer1}--\texttt{layer4} & 64/128/256/512 & 0.56M & 11.69M & 4.8\% \\
ResNet-50 & \texttt{resnet50.tv2\_in1k} & mean & \texttt{layer1}--\texttt{layer4} & 256/512/1024/2048 & 2.22M & 25.56M & 8.7\% \\
EfficientNet-B0 & \texttt{efficientnet\_b0.ra\_in1k} & mean & \texttt{blocks[1]},\texttt{[3]},\texttt{[5]},\texttt{[6]} & 24/80/192/320 & 0.35M & 5.29M & 6.6\% \\
ConvNeXt-T & \texttt{convnext\_tiny.fb\_in1k} & mean & \texttt{stages[0]}--\texttt{[3]} & 96/192/384/768 & 0.83M & 28.59M & 2.9\% \\
ConvNeXt-S & \texttt{convnext\_small.fb\_in1k} & mean & \texttt{stages[0]}--\texttt{[3]} & 96/192/384/768 & 0.83M & 50.22M & 1.7\% \\
ViT-S/16 & \texttt{vit\_small\_patch16\_224.augreg\_in21k\_ft\_in1k} & CLS & \texttt{blocks[2]},\texttt{[5]},\texttt{[8]},\texttt{[11]} & 384 ($\times$4) & 1.04M & 22.05M & 4.7\% \\
ViT-B/16 & \texttt{vit\_base\_patch16\_224.augreg2\_in21k\_ft\_in1k} & CLS & \texttt{blocks[2]},\texttt{[5]},\texttt{[8]},\texttt{[11]} & 768 ($\times$4) & 2.08M & 86.57M & 2.4\% \\
Swin-T & \texttt{swin\_tiny\_patch4\_window7\_224.ms\_in1k} & mean & \texttt{layers[0]}--\texttt{[3]} & 96/192/384/768 & 0.83M & 28.29M & 3.0\% \\
\bottomrule
\end{tabular}

%% file: tables/tab_efficiency_main.tex
\begin{tabular}{@{}llccccc@{}}
\toprule
Backbone & Method & ms/img & img/s & GFLOPs & Mem.\ (GB) & Params (M) \\
\midrule
ResNet-50 & \notta & 0.322 & 3107 & 8.18 & 0.45 & 25.56 \\
 & \stdtta & 1.711 & 584 & 65.43 & 1.62 & 25.56 \\
 & \safe & 2.047 & 489 & 65.46 & 1.62 & 27.78 \\
 & MEMO & 25.419 & 39 & -- & 1.21 & 25.56 \\
\midrule
ViT-B/16 & \notta & 0.425 & 2350 & 35.13 & 0.67 & 86.57 \\
 & \stdtta & 2.466 & 405 & 281.02 & 1.68 & 86.57 \\
 & \safe & 2.655 & 377 & 281.05 & 1.68 & 88.64 \\
 & MEMO & 23.326 & 43 & -- & 2.35 & 86.57 \\
\bottomrule
\end{tabular}

%% file: main.bib
@String(CVPR   = {CVPR})

@String(ICCV   = {ICCV})

@String(ECCV   = {ECCV})

@String(NeurIPS= {NeurIPS})

@String(ICML   = {ICML})

@String(ICLR   = {ICLR})

@String(BMVC   = {BMVC})

@String(AAAI   = {AAAI})

@String(ICIP   = {ICIP})

@String(COMMACM= {Commun. ACM})

@inproceedings{shanmugam2021better,
  title     = {Better Aggregation in Test-Time Augmentation},
  author    = {Shanmugam, Divya and Blalock, Davis and Balakrishnan, Guha and Guttag, John},
  booktitle = {Proceedings of the IEEE/CVF International Conference on Computer Vision (ICCV)},
  year      = {2021},
  pages     = {1214--1223},
  doi       = {10.1109/ICCV48922.2021.00125}
}

@inproceedings{lyzhov2020greedy,
  title     = {Greedy Policy Search: A Simple Baseline for Learnable Test-Time Augmentation},
  author    = {Lyzhov, Alexander and Molchanova, Yuliya and Ashukha, Arsenii and Molchanov, Dmitry and Vetrov, Dmitry},
  booktitle = {Proceedings of the Conference on Uncertainty in Artificial Intelligence (UAI)},
  series    = {Proceedings of Machine Learning Research},
  volume    = {124},
  pages     = {1308--1317},
  year      = {2020}
}

@inproceedings{kim2020learning,
  title     = {Learning Loss for Test-Time Augmentation},
  author    = {Kim, Ildoo and Kim, Younghoon and Kim, Sungwoong},
  booktitle = {Advances in Neural Information Processing Systems (NeurIPS)},
  year      = {2020}
}

@misc{kimura2024tta,
  title         = {Test-Time Augmentation Meets Variational {B}ayes},
  author        = {Kimura, Masanari and Bondell, Howard},
  year          = {2024},
  howpublished  = {arXiv preprint arXiv:2409.12587},
  eprint        = {2409.12587},
  archivePrefix = {arXiv},
  primaryClass  = {cs.LG}
}

@inproceedings{shanmugam2025,
  title     = {Test-Time Augmentation Improves Efficiency in Conformal Prediction},
  author    = {Shanmugam, Divya and Lu, Helen and Sankaranarayanan, Swami and Guttag, John},
  booktitle = {Proceedings of the IEEE/CVF Conference on Computer Vision and Pattern Recognition (CVPR)},
  year      = {2025},
  pages     = {20622--20631},
  doi       = {10.1109/CVPR52734.2025.01920}
}

@inproceedings{kimura2021understanding,
  title     = {Understanding Test-Time Augmentation},
  author    = {Kimura, Masanari},
  booktitle = {Neural Information Processing (ICONIP 2021)},
  series    = {Lecture Notes in Computer Science},
  publisher = {Springer},
  year      = {2021},
  pages     = {558--569},
  doi       = {10.1007/978-3-030-92185-9_46}
}

@article{tursun2022learning,
  title     = {Learning Test-Time Augmentation for Content-Based Image Retrieval},
  author    = {Tursun, Osman and Denman, Simon and Sridharan, Sridha and Fookes, Clinton},
  journal   = {Computer Vision and Image Understanding},
  volume    = {222},
  pages     = {103494},
  year      = {2022},
  doi       = {10.1016/j.cviu.2022.103494}
}

@misc{sypetkowski2020augmentation,
  title         = {Augmentation Inside the Network},
  author        = {Sypetkowski, Maciej and Jasiulewicz, Jakub and Wojna, Zbigniew},
  year          = {2020},
  howpublished  = {arXiv preprint arXiv:2012.10769},
  eprint        = {2012.10769},
  archivePrefix = {arXiv},
  primaryClass  = {cs.CV}
}

@article{enomoto2024dynamic,
  title     = {Dynamic Test-Time Augmentation via Differentiable Functions},
  author    = {Enomoto, Shohei and Busto, Monikka Roslianna and Eda, Takeharu},
  journal   = {IEEE Access},
  volume    = {12},
  pages     = {149593--149605},
  year      = {2024}
}

@inproceedings{ozturk2024intelligent,
  title     = {Intelligent Multi-View Test Time Augmentation},
  author    = {Ozturk, Efe and Prabhushankar, Mohit and AlRegib, Ghassan},
  booktitle = {IEEE International Conference on Image Processing (ICIP)},
  year      = {2024},
  eprint    = {2406.08593},
  archivePrefix = {arXiv}
}

@inproceedings{yang2024deep,
  title     = {Deep Nets with Subsampling Layers Unwittingly Discard Useful Activations at Test-Time},
  author    = {Yang, Chiao-An and Liu, Ziwei and Yeh, Raymond A.},
  booktitle = {Proceedings of the European Conference on Computer Vision (ECCV)},
  year      = {2024},
  doi       = {10.1007/978-3-031-72664-4_13}
}

@article{wang2019aleatoric,
  title     = {Aleatoric Uncertainty Estimation with Test-Time Augmentation for Medical Image Segmentation with Convolutional Neural Networks},
  author    = {Wang, Guotai and Li, Wenqi and Aertsen, Michael and Deprest, Jan and Ourselin, S{\'e}bastien and Vercauteren, Tom},
  journal   = {Neurocomputing},
  volume    = {338},
  pages     = {34--45},
  year      = {2019},
  doi       = {10.1016/j.neucom.2019.01.103}
}

@article{moshkov2020test,
  title     = {Test-Time Augmentation for Deep Learning-Based Cell Segmentation on Microscopy Images},
  author    = {Moshkov, Nikita and Mathe, Botond and Kertesz-Farkas, Attila and Hollandi, Reka and Horvath, Peter},
  journal   = {Scientific Reports},
  volume    = {10},
  number    = {1},
  pages     = {5068},
  year      = {2020},
  doi       = {10.1038/s41598-020-61808-3}
}

@article{azulay2019deep,
  title     = {Why Do Deep Convolutional Networks Generalize so Poorly to Small Image Transformations?},
  author    = {Azulay, Aharon and Weiss, Yair},
  journal   = {Journal of Machine Learning Research},
  volume    = {20},
  number    = {184},
  pages     = {1--25},
  year      = {2019}
}

@inproceedings{engstrom2019exploring,
  title     = {Exploring the Landscape of Spatial Robustness},
  author    = {Engstrom, Logan and Tran, Brandon and Tsipras, Dimitris and Schmidt, Ludwig and Madry, Aleksander},
  booktitle = {Proceedings of the 36th International Conference on Machine Learning (ICML)},
  series    = {Proceedings of Machine Learning Research},
  volume    = {97},
  pages     = {1802--1811},
  year      = {2019}
}

@inproceedings{yun2021relabeling,
  title     = {Re-Labeling {ImageNet}: From Single to Multi-Labels, from Global to Localized Labels},
  author    = {Yun, Sangdoo and Oh, Seong Joon and Heo, Byeongho and Han, Dongyoon and Choe, Junsuk and Chun, Sanghyuk},
  booktitle = {Proceedings of the IEEE/CVF Conference on Computer Vision and Pattern Recognition (CVPR)},
  year      = {2021},
  pages     = {2340--2350},
  doi       = {10.1109/CVPR46437.2021.00237}
}

@inproceedings{shankar2021image,
  title     = {Do Image Classifiers Generalize Across Time?},
  author    = {Shankar, Vaishaal and Dave, Achal and Roelofs, Rebecca and Ramanan, Deva and Recht, Benjamin and Schmidt, Ludwig},
  booktitle = {Proceedings of the IEEE/CVF International Conference on Computer Vision (ICCV)},
  year      = {2021},
  pages     = {9661--9669},
  doi       = {10.1109/ICCV48922.2021.00952}
}

@inproceedings{yang2017neural,
  title     = {Neural Aggregation Network for Video Face Recognition},
  author    = {Yang, Jiaolong and Ren, Peiran and Zhang, Dongqing and Chen, Dong and Wen, Fang and Li, Hongdong and Hua, Gang},
  booktitle = {Proceedings of the IEEE Conference on Computer Vision and Pattern Recognition (CVPR)},
  year      = {2017},
  doi       = {10.1109/CVPR.2017.554}
}

@inproceedings{liu2017quality,
  title     = {Quality Aware Network for Set to Set Recognition},
  author    = {Liu, Yu and Yan, Junjie and Ouyang, Wanli},
  booktitle = {Proceedings of the IEEE Conference on Computer Vision and Pattern Recognition (CVPR)},
  year      = {2017},
  doi       = {10.1109/CVPR.2017.499}
}

@inproceedings{zhu2017flowguided,
  title     = {Flow-Guided Feature Aggregation for Video Object Detection},
  author    = {Zhu, Xizhou and Wang, Yujie and Dai, Jifeng and Yuan, Lu and Wei, Yichen},
  booktitle = {Proceedings of the IEEE International Conference on Computer Vision (ICCV)},
  year      = {2017},
  doi       = {10.1109/ICCV.2017.52}
}

@article{xie2025robobev,
  title     = {Benchmarking and Improving Bird's Eye View Perception Robustness in Autonomous Driving},
  author    = {Xie, Shaoyuan and Kong, Lingdong and Zhang, Wenwei and Ren, Jiawei and Pan, Liang and Chen, Kai and Liu, Ziwei},
  journal   = {IEEE Transactions on Pattern Analysis and Machine Intelligence},
  volume    = {47},
  number    = {5},
  pages     = {3878--3894},
  year      = {2025},
  doi       = {10.1109/TPAMI.2025.3535960}
}

@inproceedings{ge2023metabev,
  title     = {{MetaBEV}: Solving Sensor Failures for {3D} Detection and Map Segmentation},
  author    = {Ge, Chongjian and Chen, Junsong and Xie, Enze and Wang, Zhongdao and Hong, Lanqing and Lu, Huchuan and Li, Zhenguo and Luo, Ping},
  booktitle = {Proceedings of the IEEE/CVF International Conference on Computer Vision (ICCV)},
  year      = {2023},
  pages     = {8721--8731},
  doi       = {10.1109/ICCV51070.2023.00801}
}

@inproceedings{han2021trusted,
  title     = {Trusted Multi-View Classification},
  author    = {Han, Zongbo and Zhang, Changqing and Fu, Huazhu and Zhou, Joey Tianyi},
  booktitle = {International Conference on Learning Representations (ICLR)},
  year      = {2021}
}

@inproceedings{dodge2016understanding,
  title     = {Understanding How Image Quality Affects Deep Neural Networks},
  author    = {Dodge, Samuel and Karam, Lina},
  booktitle = {Eighth International Conference on Quality of Multimedia Experience (QoMEX)},
  year      = {2016},
  pages     = {1--6},
  doi       = {10.1109/QoMEX.2016.7498955}
}

@inproceedings{hendrycks2019benchmarking,
  title     = {Benchmarking Neural Network Robustness to Common Corruptions and Perturbations},
  author    = {Hendrycks, Dan and Dietterich, Thomas},
  booktitle = {International Conference on Learning Representations (ICLR)},
  year      = {2019}
}

@inproceedings{hendrycks2021many,
  title     = {The Many Faces of Robustness: A Critical Analysis of Out-of-Distribution Generalization},
  author    = {Hendrycks, Dan and Basart, Steven and Mu, Norman and Kadavath, Saurav and Wang, Frank and Dorundo, Evan and Desai, Rahul and Zhu, Tyler and Parajuli, Samyak and Guo, Mike and Song, Dawn and Steinhardt, Jacob and Gilmer, Justin},
  booktitle = {Proceedings of the IEEE/CVF International Conference on Computer Vision (ICCV)},
  year      = {2021},
  pages     = {8340--8349},
  doi       = {10.1109/ICCV48922.2021.00823}
}

@inproceedings{hendrycks2021natural,
  title     = {Natural Adversarial Examples},
  author    = {Hendrycks, Dan and Zhao, Kevin and Basart, Steven and Steinhardt, Jacob and Song, Dawn},
  booktitle = {Proceedings of the IEEE/CVF Conference on Computer Vision and Pattern Recognition (CVPR)},
  year      = {2021},
  pages     = {15262--15271},
  doi       = {10.1109/CVPR46437.2021.01501}
}

@inproceedings{wang2019learning,
  title     = {Learning Robust Global Representations by Penalizing Local Predictive Power},
  author    = {Wang, Haohan and Ge, Songwei and Lipton, Zachary and Xing, Eric P.},
  booktitle = {Advances in Neural Information Processing Systems (NeurIPS)},
  year      = {2019},
  pages     = {10506--10518}
}

@inproceedings{recht2019imagenet,
  title     = {Do {ImageNet} Classifiers Generalize to {ImageNet}?},
  author    = {Recht, Benjamin and Roelofs, Rebecca and Schmidt, Ludwig and Shankar, Vaishaal},
  booktitle = {Proceedings of the 36th International Conference on Machine Learning (ICML)},
  series    = {Proceedings of Machine Learning Research},
  volume    = {97},
  pages     = {5389--5400},
  year      = {2019}
}

@inproceedings{mintun2021interaction,
  title     = {On Interaction Between Augmentations and Corruptions in Natural Corruption Robustness},
  author    = {Mintun, Eric and Kirillov, Alexander and Xie, Saining},
  booktitle = {Advances in Neural Information Processing Systems (NeurIPS)},
  year      = {2021}
}

@inproceedings{geisler2020reliable,
  title     = {Reliable Graph Neural Networks via Robust Aggregation},
  author    = {Geisler, Simon and Z{\"u}gner, Daniel and G{\"u}nnemann, Stephan},
  booktitle = {Advances in Neural Information Processing Systems (NeurIPS)},
  year      = {2020}
}

@article{hampel1974influence,
  title     = {The Influence Curve and its Role in Robust Estimation},
  author    = {Hampel, Frank R.},
  journal   = {Journal of the American Statistical Association},
  volume    = {69},
  number    = {346},
  pages     = {383--393},
  year      = {1974},
  doi       = {10.1080/01621459.1974.10482962}
}

@book{hampel1986robust,
  title     = {Robust Statistics: The Approach Based on Influence Functions},
  author    = {Hampel, Frank R. and Ronchetti, Elvezio M. and Rousseeuw, Peter J. and Stahel, Werner A.},
  publisher = {Wiley},
  year      = {1986}
}

@article{huber1964robust,
  title     = {Robust Estimation of a Location Parameter},
  author    = {Huber, Peter J.},
  journal   = {The Annals of Mathematical Statistics},
  volume    = {35},
  number    = {1},
  pages     = {73--101},
  year      = {1964},
  doi       = {10.1214/aoms/1177703732}
}

@incollection{donoho1983notion,
  title     = {The Notion of Breakdown Point},
  author    = {Donoho, David L. and Huber, Peter J.},
  booktitle = {A Festschrift for {E}rich {L}. {L}ehmann},
  editor    = {Bickel, Peter J. and Doksum, Kjell A. and Hodges, Joseph L.},
  publisher = {Wadsworth},
  address   = {Belmont, CA},
  pages     = {157--184},
  year      = {1983}
}

@article{lopuhaa1991breakdown,
  title     = {Breakdown Points of Affine Equivariant Estimators of Multivariate Location and Covariance Matrices},
  author    = {Lopuha{\"a}, Hendrik P. and Rousseeuw, Peter J.},
  journal   = {The Annals of Statistics},
  volume    = {19},
  number    = {1},
  pages     = {229--248},
  year      = {1991},
  doi       = {10.1214/aos/1176347978}
}

@article{minsker2015geometric,
  title     = {Geometric Median and Robust Estimation in {B}anach Spaces},
  author    = {Minsker, Stanislav},
  journal   = {Bernoulli},
  volume    = {21},
  number    = {4},
  pages     = {2308--2335},
  year      = {2015},
  doi       = {10.3150/14-BEJ645}
}

@article{pillutla2022robust,
  title     = {Robust Aggregation for Federated Learning},
  author    = {Pillutla, Krishna and Kakade, Sham M. and Harchaoui, Zaid},
  journal   = {IEEE Transactions on Signal Processing},
  volume    = {70},
  pages     = {1142--1154},
  year      = {2022},
  doi       = {10.1109/TSP.2022.3153135}
}

@inproceedings{blanchard2017machine,
  title     = {Machine Learning with Adversaries: {B}yzantine Tolerant Gradient Descent},
  author    = {Blanchard, Peva and El Mhamdi, El Mahdi and Guerraoui, Rachid and Stainer, Julien},
  booktitle = {Advances in Neural Information Processing Systems (NeurIPS)},
  year      = {2017},
  pages     = {119--129}
}

@inproceedings{yin2018byzantine,
  title     = {{B}yzantine-Robust Distributed Learning: Towards Optimal Statistical Rates},
  author    = {Yin, Dong and Chen, Yudong and Ramchandran, Kannan and Bartlett, Peter},
  booktitle = {Proceedings of the 35th International Conference on Machine Learning (ICML)},
  series    = {Proceedings of Machine Learning Research},
  volume    = {80},
  pages     = {5650--5659},
  year      = {2018}
}

@inproceedings{tsai2019transformer,
  title     = {Transformer Dissection: An Unified Understanding for Transformer's Attention via the Lens of Kernel},
  author    = {Tsai, Yao-Hung Hubert and Bai, Shaojie and Yamada, Makoto and Morency, Louis-Philippe and Salakhutdinov, Ruslan},
  booktitle = {Proceedings of the 2019 Conference on Empirical Methods in Natural Language Processing and the 9th International Joint Conference on Natural Language Processing (EMNLP-IJCNLP)},
  publisher = {Association for Computational Linguistics},
  pages     = {4343--4352},
  year      = {2019},
  doi       = {10.18653/v1/D19-1443}
}

@inproceedings{han2023designing,
  title     = {Designing Robust Transformers Using Robust Kernel Density Estimation},
  author    = {Han, Xing and Ren, Tongzheng and Nguyen, Tan and Nguyen, Khai and Ghosh, Joydeep and Ho, Nhat},
  booktitle = {Advances in Neural Information Processing Systems (NeurIPS)},
  year      = {2023}
}

@inproceedings{guo2023robustifying,
  title     = {Robustifying Token Attention for Vision Transformers},
  author    = {Guo, Yong and Stutz, David and Schiele, Bernt},
  booktitle = {Proceedings of the IEEE/CVF International Conference on Computer Vision (ICCV)},
  year      = {2023},
  pages     = {17557--17568},
  doi       = {10.1109/ICCV51070.2023.01610}
}

@inproceedings{nielsen2024elliptical,
  title     = {Elliptical Attention},
  author    = {Nielsen, Stefan K. and Abdullaev, Laziz U. and Teo, Rachel S. Y. and Nguyen, Tan M.},
  booktitle = {Advances in Neural Information Processing Systems (NeurIPS)},
  year      = {2024},
  doi       = {10.52202/079017-3482}
}

@inproceedings{su2015multiview,
  title     = {Multi-View Convolutional Neural Networks for {3D} Shape Recognition},
  author    = {Su, Hang and Maji, Subhransu and Kalogerakis, Evangelos and Learned-Miller, Erik},
  booktitle = {Proceedings of the IEEE International Conference on Computer Vision (ICCV)},
  year      = {2015},
  doi       = {10.1109/ICCV.2015.114}
}

@inproceedings{chen2021mvt,
  title     = {{MVT}: Multi-view Vision Transformer for {3D} Object Recognition},
  author    = {Chen, Shuo and Yu, Tan and Li, Ping},
  booktitle = {Proceedings of the British Machine Vision Conference (BMVC)},
  year      = {2021},
  eprint    = {2110.13083},
  archivePrefix = {arXiv}
}

@article{yang2019robust,
  title     = {Robust Attentional Aggregation of Deep Feature Sets for Multi-view {3D} Reconstruction},
  author    = {Yang, Bo and Wang, Sen and Markham, Andrew and Trigoni, Niki},
  journal   = {International Journal of Computer Vision},
  volume    = {128},
  number    = {1},
  pages     = {53--73},
  year      = {2020},
  doi       = {10.1007/s11263-019-01217-w}
}

@inproceedings{lee2019set,
  title     = {Set Transformer: A Framework for Attention-Based Permutation-Invariant Neural Networks},
  author    = {Lee, Juho and Lee, Yoonho and Kim, Jungtaek and Kosiorek, Adam and Choi, Seungjin and Teh, Yee Whye},
  booktitle = {Proceedings of the 36th International Conference on Machine Learning (ICML)},
  series    = {Proceedings of Machine Learning Research},
  volume    = {97},
  pages     = {3744--3753},
  year      = {2019}
}

@inproceedings{zaheer2017deep,
  title     = {Deep Sets},
  author    = {Zaheer, Manzil and Kottur, Satwik and Ravanbakhsh, Siamak and Poczos, Barnabas and Salakhutdinov, Ruslan and Smola, Alexander J.},
  booktitle = {Advances in Neural Information Processing Systems (NeurIPS)},
  year      = {2017},
  pages     = {3391--3401}
}

@inproceedings{ilse2018attention,
  title     = {Attention-Based Deep Multiple Instance Learning},
  author    = {Ilse, Maximilian and Tomczak, Jakub and Welling, Max},
  booktitle = {Proceedings of the 35th International Conference on Machine Learning (ICML)},
  series    = {Proceedings of Machine Learning Research},
  volume    = {80},
  pages     = {2127--2136},
  year      = {2018}
}

@inproceedings{locatello2020object,
  title     = {Object-Centric Learning with Slot Attention},
  author    = {Locatello, Francesco and Weissenborn, Dirk and Unterthiner, Thomas and Mahendran, Aravindh and Heigold, Georg and Uszkoreit, Jakob and Dosovitskiy, Alexey and Kipf, Thomas},
  booktitle = {Advances in Neural Information Processing Systems (NeurIPS)},
  year      = {2020}
}

@inproceedings{wang2021tent,
  title     = {Tent: Fully Test-Time Adaptation by Entropy Minimization},
  author    = {Wang, Dequan and Shelhamer, Evan and Liu, Shaoteng and Olshausen, Bruno and Darrell, Trevor},
  booktitle = {International Conference on Learning Representations (ICLR)},
  year      = {2021}
}

@inproceedings{niu2022efficient,
  title     = {Efficient Test-Time Model Adaptation Without Forgetting},
  author    = {Niu, Shuaicheng and Wu, Jiaxiang and Zhang, Yifan and Chen, Yaofo and Zheng, Shijian and Zhao, Peilin and Tan, Mingkui},
  booktitle = {Proceedings of the 39th International Conference on Machine Learning (ICML)},
  series    = {Proceedings of Machine Learning Research},
  volume    = {162},
  pages     = {16888--16905},
  year      = {2022}
}

@inproceedings{niu2023towards,
  title     = {Towards Stable Test-Time Adaptation in Dynamic Wild World},
  author    = {Niu, Shuaicheng and Wu, Jiaxiang and Zhang, Yifan and Wen, Zhiquan and Chen, Yaofo and Zhao, Peilin and Tan, Mingkui},
  booktitle = {International Conference on Learning Representations (ICLR)},
  year      = {2023}
}

@inproceedings{zhang2022memo,
  title     = {{MEMO}: Test Time Robustness via Adaptation and Augmentation},
  author    = {Zhang, Marvin and Levine, Sergey and Finn, Chelsea},
  booktitle = {Advances in Neural Information Processing Systems (NeurIPS)},
  year      = {2022}
}

@inproceedings{wang2022continual,
  title     = {Continual Test-Time Domain Adaptation},
  author    = {Wang, Qin and Fink, Olga and Van Gool, Luc and Dai, Dengxin},
  booktitle = {Proceedings of the IEEE/CVF Conference on Computer Vision and Pattern Recognition (CVPR)},
  year      = {2022},
  pages     = {7201--7211},
  doi       = {10.1109/CVPR52688.2022.00706}
}

@inproceedings{yuan2023robust,
  title     = {Robust Test-Time Adaptation in Dynamic Scenarios},
  author    = {Yuan, Longhui and Xie, Binhui and Li, Shuang},
  booktitle = {Proceedings of the IEEE/CVF Conference on Computer Vision and Pattern Recognition (CVPR)},
  year      = {2023},
  pages     = {15922--15932},
  doi       = {10.1109/CVPR52729.2023.01528}
}

@inproceedings{lee2024entropy,
  title     = {Entropy Is Not Enough for Test-Time Adaptation: From the Perspective of Disentangled Factors},
  author    = {Lee, Jonghyun and Jung, Dahuin and Lee, Saehyung and Park, Junsung and Shin, Juhyeon and Hwang, Uiwon and Yoon, Sungroh},
  booktitle = {International Conference on Learning Representations (ICLR)},
  year      = {2024}
}

@inproceedings{shu2022test,
  title     = {Test-Time Prompt Tuning for Zero-Shot Generalization in Vision-Language Models},
  author    = {Shu, Manli and Nie, Weili and Huang, De-An and Yu, Zhiding and Goldstein, Tom and Anandkumar, Anima and Xiao, Chaowei},
  booktitle = {Advances in Neural Information Processing Systems (NeurIPS)},
  year      = {2022}
}

@inproceedings{farina2024frustratingly,
  title     = {Frustratingly Easy Test-Time Adaptation of Vision-Language Models},
  author    = {Farina, Matteo and Franchi, Gianni and Iacca, Giovanni and Mancini, Massimiliano and Ricci, Elisa},
  booktitle = {Advances in Neural Information Processing Systems (NeurIPS)},
  year      = {2024},
  doi       = {10.52202/079017-4099}
}

@inproceedings{karmanov2024efficient,
  title     = {Efficient Test-Time Adaptation of Vision-Language Models},
  author    = {Karmanov, Adilbek and Guan, Dayan and Lu, Shijian and El Saddik, Abdulmotaleb and Xing, Eric},
  booktitle = {Proceedings of the IEEE/CVF Conference on Computer Vision and Pattern Recognition (CVPR)},
  year      = {2024},
  pages     = {14162--14171},
  doi       = {10.1109/CVPR52733.2024.01343}
}

@inproceedings{zanella2024testtime,
  title     = {On the Test-Time Zero-Shot Generalization of Vision-Language Models: Do We Really Need Prompt Learning?},
  author    = {Zanella, Maxime and Ben Ayed, Ismail},
  booktitle = {Proceedings of the IEEE/CVF Conference on Computer Vision and Pattern Recognition (CVPR)},
  year      = {2024},
  pages     = {23783--23793},
  doi       = {10.1109/CVPR52733.2024.02245}
}

@inproceedings{zhang2024boostadapter,
  title     = {{BoostAdapter}: Improving Vision-Language Test-Time Adaptation via Regional Bootstrapping},
  author    = {Zhang, Taolin and Wang, Jinpeng and Guo, Hang and Dai, Tao and Chen, Bin and Xia, Shu-Tao},
  booktitle = {Advances in Neural Information Processing Systems (NeurIPS)},
  year      = {2024},
  doi       = {10.52202/079017-2165}
}

@inproceedings{li2025pataug,
  author    = {Li, Xinyao and Zhang, Dan and Du, Zhekai and Zhu, Lei and Chen, Zhi and Li, Jingjing},
  title     = {{PatAug}: Augmentation of Augmentation for Test-Time Adaptation},
  booktitle = {Proceedings of the 33rd ACM International Conference on Multimedia},
  series    = {MM '25},
  pages     = {5080--5089},
  publisher = {ACM},
  year      = {2025},
  doi       = {10.1145/3746027.3755740}
}

@inproceedings{lao2024subtoken,
  title     = {Sub-Token {ViT} Embedding via Stochastic Resonance Transformers},
  author    = {Lao, Dong and Wu, Yangchao and Liu, Tian Yu and Wong, Alex and Soatto, Stefano},
  booktitle = {Proceedings of the 41st International Conference on Machine Learning (ICML)},
  series    = {Proceedings of Machine Learning Research},
  volume    = {235},
  pages     = {25995--26006},
  year      = {2024},
  eprint    = {2310.03967},
  archivePrefix = {arXiv}
}

@misc{kim2022exploring,
  title         = {Exploring Train and Test-Time Augmentations for Audio-Language Learning},
  author        = {Kim, Eungbeom and Kim, Jinhee and Oh, Yoori and Kim, Kyungsu and Park, Minju and Sim, Jaeheon and Lee, Jinwoo and Lee, Kyogu},
  year          = {2022},
  howpublished  = {arXiv preprint arXiv:2210.17143},
  eprint        = {2210.17143},
  archivePrefix = {arXiv}
}

@inproceedings{10.5555/3495724.3496692,
  title     = {Improving Robustness against Common Corruptions by
               Covariate Shift Adaptation},
  author    = {Schneider, Steffen and Rusak, Evgenia and Eck, Luisa and
               Bringmann, Oliver and Brendel, Wieland and Bethge, Matthias},
  booktitle = {Advances in Neural Information Processing Systems (NeurIPS)},
  volume    = {33},
  pages     = {11539--11551},
  year      = {2020}
}

@inproceedings{10.5555/3524938.3525794,
  title      = {Test-Time Training with Self-Supervision for
                Generalization under Distribution Shifts},
  author     = {Sun, Yu and Wang, Xiaolong and Liu, Zhuang and
                Miller, John and Efros, Alexei A. and Hardt, Moritz},
  booktitle  = {Proceedings of the 37th International Conference on Machine Learning (ICML)},
  series     = {Proceedings of Machine Learning Research},
  volume     = {119},
  pages      = {9229--9239},
  year       = {2020}
}

@article{Liang_2024,
  title={A comprehensive survey on test-time adaptation under distribution shifts},
  author={Liang, Jian and He, Ran and Tan, Tieniu},
  journal={International Journal of Computer Vision},
  volume={133},
  number={1},
  pages={31--64},
  year={2025},
  publisher={Springer}
}

@inproceedings{Tomar2023TeSLATS,
  title={{TeSLA}: Test-Time Self-Learning With Automatic Adversarial Augmentation},
  author={Tomar, Devavrat and Vray, Guillaume and Bozorgtabar, Behzad and Thiran, Jean-Philippe},
  booktitle={Proceedings of the IEEE/CVF Conference on Computer Vision and Pattern Recognition (CVPR)},
  pages={20341--20350},
  year={2023}
}

@article{10.1145/3065386,
  title        = {{ImageNet} Classification with Deep Convolutional
                  Neural Networks},
  author       = {Krizhevsky, Alex and Sutskever, Ilya and
                  Hinton, Geoffrey E.},
  journal      = COMMACM,
  volume       = {60},
  number       = {6},
  pages        = {84--90},
  year         = {2017},
  month        = may,
  doi          = {10.1145/3065386},
  publisher    = {Association for Computing Machinery}
}

@inproceedings{Simonyan2014VeryDC,
  title     = {Very Deep Convolutional Networks for Large-Scale
               Image Recognition},
  author    = {Karen Simonyan and Andrew Zisserman},
  booktitle = {International Conference on Learning Representations (ICLR)},
  year      = {2015}
}

@inproceedings{He2015DeepRL,
  title={Deep residual learning for image recognition},
  author={He, Kaiming and Zhang, Xiangyu and Ren, Shaoqing and Sun, Jian},
  booktitle={Proceedings of the IEEE Conference on Computer Vision and Pattern Recognition (CVPR)},
  pages={770--778},
  year={2016}
}

@inproceedings{Szegedy2014GoingDW,
  title={Going deeper with convolutions},
  author={Szegedy, Christian and Liu, Wei and Jia, Yangqing and Sermanet, Pierre and Reed, Scott and Anguelov, Dragomir and Erhan, Dumitru and Vanhoucke, Vincent and Rabinovich, Andrew},
  booktitle={Proceedings of the IEEE Conference on Computer Vision and Pattern Recognition (CVPR)},
  pages={1--9},
  year={2015}
}

@inproceedings{tian2020contrastive,
  title     = {Contrastive Multiview Coding},
  author    = {Tian, Yonglong and Krishnan, Dilip and Isola, Phillip},
  booktitle = {Computer Vision -- ECCV 2020},
  series    = {Lecture Notes in Computer Science},
  pages     = {776--794},
  year      = {2020},
  doi       = {10.1007/978-3-030-58621-8_45}
}

@inproceedings{dosovitskiy2021image,
  title     = {An Image is Worth 16x16 Words: Transformers for Image Recognition at Scale},
  author    = {Dosovitskiy, Alexey and Beyer, Lucas and Kolesnikov, Alexander and Weissenborn, Dirk and Zhai, Xiaohua and Unterthiner, Thomas and Dehghani, Mostafa and Minderer, Matthias and Heigold, Georg and Gelly, Sylvain and Uszkoreit, Jakob and Houlsby, Neil},
  booktitle = {International Conference on Learning Representations (ICLR)},
  year      = {2021}
}

@inproceedings{tan2019efficientnet,
  title     = {{EfficientNet}: Rethinking Model Scaling for Convolutional Neural Networks},
  author    = {Tan, Mingxing and Le, Quoc V.},
  booktitle = {Proceedings of the 36th International Conference on Machine Learning (ICML)},
  year      = {2019}
}

@inproceedings{liu2022convnet,
  title     = {A {ConvNet} for the 2020s},
  author    = {Liu, Zhuang and Mao, Hanzi and Wu, Chao-Yuan and Feichtenhofer, Christoph and Darrell, Trevor and Xie, Saining},
  booktitle = {Proceedings of the IEEE/CVF Conference on Computer Vision and Pattern Recognition (CVPR)},
  pages     = {11966--11976},
  year      = {2022},
  doi       = {10.1109/CVPR52688.2022.01167}
}

@inproceedings{liu2021swin,
  title     = {Swin Transformer: Hierarchical Vision Transformer using Shifted Windows},
  author    = {Liu, Ze and Lin, Yutong and Cao, Yue and Hu, Han and Wei, Yixuan and Zhang, Zheng and Lin, Stephen and Guo, Baining},
  booktitle = {Proceedings of the IEEE/CVF International Conference on Computer Vision (ICCV)},
  pages     = {9992--10002},
  year      = {2021},
  doi       = {10.1109/ICCV48922.2021.00986}
}

@inproceedings{cubuk2020randaugment,
  title     = {{RandAugment}: Practical Automated Data Augmentation with a Reduced Search Space},
  author    = {Cubuk, Ekin Dogus and Zoph, Barret and Shlens, Jonathon and Le, Quoc V.},
  booktitle = {Advances in Neural Information Processing Systems (NeurIPS)},
  volume    = {33},
  year      = {2020}
}

@misc{rw2019timm,
  title        = {{PyTorch} Image Models},
  author       = {Wightman, Ross},
  year         = {2019},
  howpublished = {GitHub repository},
  doi          = {10.5281/zenodo.4414861}
}

@inproceedings{chen2020simple,
  title     = {A Simple Framework for Contrastive Learning of Visual Representations},
  author    = {Chen, Ting and Kornblith, Simon and Norouzi, Mohammad and Hinton, Geoffrey},
  booktitle = {International Conference on Machine Learning (ICML)},
  year      = {2020}
}

@inproceedings{grill2020bootstrap,
  title     = {Bootstrap Your Own Latent: A New Approach to Self-Supervised Learning},
  author    = {Grill, Jean-Bastien and Strub, Florian and Altch{\'e}, Florent and Tallec, Corentin and Richemond, Pierre H. and Buchatskaya, Elena and Doersch, Carl and Pires, Bernardo Avila and Guo, Zhaohan Daniel and Azar, Mohammad Gheshlaghi and Piot, Bilal and Kavukcuoglu, Koray and Munos, R{\'e}mi and Valko, Michal},
  booktitle = {Advances in Neural Information Processing Systems (NeurIPS)},
  year      = {2020}
}

@inproceedings{caron2020unsupervised,
  title     = {Unsupervised Learning of Visual Features by Contrasting Cluster Assignments},
  author    = {Caron, Mathilde and Misra, Ishan and Mairal, Julien and Goyal, Priya and Bojanowski, Piotr and Joulin, Armand},
  booktitle = {Advances in Neural Information Processing Systems (NeurIPS)},
  year      = {2020}
}

@article{beyer2020done,
  title   = {Are we done with {ImageNet}?},
  author  = {Beyer, Lucas and H{\'e}naff, Olivier J. and Kolesnikov, Alexander and Zhai, Xiaohua and van den Oord, A{\"a}ron},
  journal = {arXiv preprint arXiv:2006.07159},
  year    = {2020}
}

@inproceedings{tsipras2020imagenet,
  title     = {From {ImageNet} to Image Classification: Contextualizing Progress on Benchmarks},
  author    = {Tsipras, Dimitris and Santurkar, Shibani and Engstrom, Logan and Ilyas, Andrew and Madry, Aleksander},
  booktitle = {International Conference on Machine Learning (ICML)},
  year      = {2020}
}

@inproceedings{wu2023uncovering,
  title     = {Uncovering Adversarial Risks of Test-Time Adaptation},
  author    = {Wu, Tong and Jia, Feiran and Qi, Xiangyu and Wang, Jiachen T. and Sehwag, Vikash and Mahloujifar, Saeed and Mittal, Prateek},
  booktitle = {International Conference on Machine Learning (ICML)},
  pages     = {37456--37495},
  year      = {2023}
}

@inproceedings{park2024medbn,
  title     = {{MedBN}: Robust Test-Time Adaptation against Malicious Test Samples},
  author    = {Park, Hyejin and Hwang, Jeongyeon and Mun, Sunung and Park, Sangdon and Ok, Jungseul},
  booktitle = {Proceedings of the IEEE/CVF Conference on Computer Vision and Pattern Recognition (CVPR)},
  pages     = {5997--6007},
  year      = {2024}
}

@inproceedings{choe2020evaluating,
  title     = {Evaluating Weakly Supervised Object Localization Methods Right},
  author    = {Choe, Junsuk and Oh, Seong Joon and Lee, Seungho and Chun, Sanghyuk and Akata, Zeynep and Shim, Hyunjung},
  booktitle = {Proceedings of the IEEE/CVF Conference on Computer Vision and Pattern Recognition (CVPR)},
  year      = {2020}
}

@article{russakovsky2015imagenet,
  title   = {{ImageNet} Large Scale Visual Recognition Challenge},
  author  = {Russakovsky, Olga and Deng, Jia and Su, Hao and Krause, Jonathan and Satheesh, Sanjeev and Ma, Sean and Huang, Zhiheng and Karpathy, Andrej and Khosla, Aditya and Bernstein, Michael and Berg, Alexander C. and Fei-Fei, Li},
  journal = {International Journal of Computer Vision},
  volume  = {115},
  number  = {3},
  pages   = {211--252},
  year    = {2015}
}

@inproceedings{boudiaf2022parameter,
  title     = {Parameter-free Online Test-time Adaptation},
  author    = {Boudiaf, Malik and Mueller, Romain and Ben Ayed, Ismail and Bertinetto, Luca},
  booktitle = {IEEE/CVF Conference on Computer Vision and Pattern Recognition (CVPR)},
  year      = {2022}
}

@inproceedings{iwasawa2021test,
  title     = {Test-Time Classifier Adjustment Module for Model-Agnostic Domain Generalization},
  author    = {Iwasawa, Yusuke and Matsuo, Yutaka},
  booktitle = {Advances in Neural Information Processing Systems (NeurIPS)},
  year      = {2021}
}

@article{khurana2021sita,
  title   = {{SITA}: Single Image Test-time Adaptation},
  author  = {Khurana, Ansh and Paul, Sujoy and Rai, Piyush and Biswas, Soma and Aggarwal, Gaurav},
  journal = {arXiv preprint arXiv:2112.02355},
  year    = {2021}
}

@article{you2021test,
  title   = {Test-time Batch Statistics Calibration for Covariate Shift},
  author  = {You, Fuming and Li, Jingjing and Zhao, Zhou},
  journal = {arXiv preprint arXiv:2110.04065},
  year    = {2021}
}

@inproceedings{Aryashad_2026_WACV,
  title={From filters to vlms: Benchmarking defogging methods through object detection and segmentation performance},
  author={Aryashad, Ardalan and Razmara, Parsa and Mahjoub, Amin and Azizi, Seyedarmin and Salmani, Mahdi and Firouzkouhi, Arad},
  booktitle={Proceedings of the IEEE/CVF Winter Conference on Applications of Computer Vision},
  pages={1106--1115},
  year={2026}
}

@inproceedings{Perez_2018,
  title={Film: Visual reasoning with a general conditioning layer},
  author={Perez, Ethan and Strub, Florian and De Vries, Harm and Dumoulin, Vincent and Courville, Aaron},
  booktitle={Proceedings of the AAAI conference on artificial intelligence},
  volume={32},
  number={1},
  year={2018}
}

@inproceedings{Hajisafi_2025,
  title={WaveGNN: Integrating Graph Neural Networks and Transformers for Decay-Aware Classification of Irregular Clinical Time-Series},
  author={Hajisafi, Arash and Siampou, Maria Despoina and Azarijoo, Bita and Xiong, Zhen and Shahabi, Cyrus},
  booktitle={2025 IEEE International Conference on Big Data (BigData)},
  pages={1934--1943},
  year={2025},
  organization={IEEE}
}

@article{asadi2026glancegloballocalalignmentneural,
  title={GLANCE: Global-Local Alignment of Neural and Contextual Embeddings for Brain-Language Sentence Retrieval},
  author={Asadi, Mehrnaz and Razmara, Parsa and Farahani, Saba A and Mousavi, S and Cao, Hung and Rahmani, Amir M and Sanger, Terence D},
  journal={arXiv preprint arXiv:2612.06225},
  year={2026}
}

@inproceedings{asadi2026bace,
  title={BACE: Behavior-Adaptive Connectivity Estimation from Multi-Region Neural Recordings},
  author={Asadi, Mehrnaz and Javadzadeh, Sina and Soroushmojdehi, Rahil and Mousavi, S Alireza Seyyed and Sanger, Terence},
  booktitle={The Fortieth Annual Conference on Neural Information Processing Systems}
}

@article{javadzadeh2025functional,
  title={Functional embeddings enable Aggregation of multi-area SEEG recordings over subjects and sessions},
  author={Javadzadeh, Sina and Soroushmojdehi, Rahil and Mousavi, S and Asadi, Mehrnaz and Abe, Sumiko and Sanger, Terence D},
  journal={arXiv preprint arXiv:2510.27090},
  year={2025}
}

@article{soroushmojdehi2026spire,
  title={Disentangling shared and private neural dynamics with SPIRE: a latent modeling framework for deep brain stimulation},
  author={Soroushmojdehi, Rahil and Javadzadeh, Sina and Asadi, Mehrnaz and Sanger, Terence D},
  journal={arXiv preprint arXiv:2510.25023},
  year={2025}
}

@article{woelker2025smallgraph,
  title={Small Graph Is All You Need: DeepStateGNN for Scalable Traffic Forecasting},
  author={W{\"o}lker, Yannick and Hajisafi, Arash and Shahabi, Cyrus and Renz, Matthias},
  journal={arXiv preprint arXiv:2502.14525},
  year={2025}
}

@article{son2023selective,
  title={Efficient improvement of classification accuracy via selective test-time augmentation},
  author={Son, Jongwook and Kang, Seokho},
  journal={Information Sciences},
  volume={642},
  pages={119148},
  year={2023},
  publisher={Elsevier}
}

@article{abdollahi2026prism,
  title={PRISM: Preference-based Reward and Uncertainty-Integrated Synthesis Minimization for RTL PPA Optimization},
  author={Abdollahi, Armin and Ashrafi, Negin and Kamal, Mehdi and Pedram, Massoud},
  journal={arXiv preprint arXiv:2611.11051},
  year={2026}
}

@article{shokoufa2026multilevelmodelinglargelanguage,
  title={Multi-Level Modeling of Large Language Model Inference Latency and Energy via Hybrid Analytical--Machine-Learning Predictors},
  author={Shokoufa, Saeid and Sadeghi, Mohammad Erfan and Kamal, Mehdi and Pedram, Massoud},
  journal={arXiv preprint arXiv:2608.06723},
  year={2026}
}
